\documentclass{article}
\usepackage{iclr2027_conference,times}
\usepackage{amsmath,amssymb,mathtools}
\usepackage{booktabs,multirow,array,tabularx}
\usepackage{graphicx}
\usepackage{float}
\usepackage{subcaption}
\usepackage{xcolor}
\usepackage{microtype}
\usepackage{hyperref}
\usepackage{url}
\usepackage{enumitem}
\usepackage{cleveref}
\usepackage[most]{tcolorbox}
\usepackage{siunitx}
\usepackage{adjustbox}
\usepackage{placeins}
\usepackage{tikz}
\setcitestyle{citesep={,},yysep={,}}

\definecolor{monitor}{HTML}{167C76}
\definecolor{control}{HTML}{A95C18}
\definecolor{valueblue}{HTML}{315F8F}
\definecolor{purple}{HTML}{6C55A3}
\definecolor{archblue}{HTML}{0057B8}
\definecolor{archback}{HTML}{F2F7FF}
\definecolor{softgray}{HTML}{5F6B76}
\definecolor{thinkup}{HTML}{8B1E1E}
\definecolor{thinkdown}{HTML}{2B5F9E}
\definecolor{nativeprompt}{HTML}{9D3333}
\definecolor{metamonitor}{HTML}{2A8C82}
\definecolor{metacontrol}{HTML}{6F4A9E}

\newcommand{\RU}{\ensuremath{\mathrm{RU}}}
\newcommand{\TU}{\ensuremath{\mathrm{TU}}}
\newcommand{\VTU}{\ensuremath{\mathrm{VTU}}}

\newcommand{\betaru}{\ensuremath{\beta_{\mathrm{RU}}}}
\newcommand{\betavtu}{\ensuremath{\beta_{\mathrm{VTU}}}}
\newcommand{\betav}{\ensuremath{\beta_{V}}}
\hypersetup{
  colorlinks=true,
  citecolor=valueblue,
  linkcolor=valueblue,
  urlcolor=purple,
  pdftitle={Thinking with Metacognition: Rebalanced Exploration-Exploitation in LLMs},
  pdfauthor={Guilong Li, Qionghua Liao, Yihong Tang, Junlin He, Binyu Yang, Chunyu Wei, Yuhuan Lu, Lijun Sun, Wei Ma}
}
\setlist{leftmargin=*,nosep}
\iclrfinalcopy
\definecolor{preprintInk}{HTML}{15263A}
\definecolor{preprintMuted}{HTML}{374D64}
\definecolor{preprintRule}{HTML}{CCBA9A}
\definecolor{preprintTint}{HTML}{FCF8EF}

\newcommand{\preprintaffiliation}[4]{%
  \mbox{\textsuperscript{#1}#2\kern3pt%
    \raisebox{-.24\height}{%
      \includegraphics[height=11.5pt,trim=0 0 #4 0,clip]{figures/institutions/#3.png}}}%
}

\usepackage{fontawesome5}
\definecolor{brass}{HTML}{AD8954}
\definecolor{brown}{HTML}{866231}
\definecolor{linkInk}{HTML}{214F70}
\definecolor{paper}{HTML}{FBF6EA}
\definecolor{warmInk}{HTML}{443933}
\newcommand{\paperResources}{%
\begingroup\microtypesetup{expansion=false,protrusion=false}\hypersetup{urlcolor=preprintInk}\nointerlineskip%
\hbox to \linewidth{\hss \href{https://thinking-with-metacognition.pages.dev/}{\hbox{\raisebox{-.35pt}{{\color{preprintInk}\fontsize{8.2}{10}\selectfont \faGlobe}}\kern 4pt {\color{preprintInk}\fontencoding{T1}\fontfamily{SourceSansPro-TLF}\fontseries{sb}\fontshape{n}\fontsize{9.7}{11.64}\selectfont Project Page}}}\kern 14.5pt{\color{preprintRule}\vrule width .7pt height 7.7pt depth 1.8pt}\kern 14.5pt \href{https://github.com/liguilong3/thinking-with-metacognition}{\hbox{\raisebox{-.35pt}{{\color{preprintInk}\fontsize{9.5}{10}\selectfont \faGithub}}\kern 4pt {\color{preprintInk}\fontencoding{T1}\fontfamily{SourceSansPro-TLF}\fontseries{sb}\fontshape{n}\fontsize{9.7}{11.64}\selectfont GitHub Repository}}}\hss}%
\endgroup}
\newcommand{\makepreprinttitle}{%
  \vspace*{-43pt}%
  \begingroup
  \centering
  \setlength{\parskip}{0pt}%
\nointerlineskip\vbox{\offinterlineskip%
{\color{preprintInk}\hrule height 1.65pt width \linewidth}%
\vskip 2.0pt%
{\color{preprintInk}\hrule height 0.5pt width \linewidth}%
\vskip 8.6pt%
\hbox to \linewidth{\hss \color{preprintInk}\fontencoding{T1}\fontfamily{ptm}\fontseries{b}\fontshape{n}\fontsize{24}{28.8}\selectfont Thinking with Metacognition:\hss}%
\vskip 5.7pt%
\hbox to \linewidth{\hss \color{preprintInk}\fontencoding{T1}\fontfamily{ptm}\fontseries{b}\fontshape{n}\fontsize{18.5}{22.2}\selectfont Rebalanced Exploration--Exploitation in LLMs\hss}%
\vskip 8.8pt%
{\color{preprintInk}\hrule height 0.5pt width \linewidth}%
\vskip 2.0pt%
{\color{preprintInk}\hrule height 1.65pt width \linewidth}%
}%
\vskip 9.25pt%
\nointerlineskip%
  {\color{preprintInk}\rmfamily\bfseries\fontsize{11}{15}\selectfont
    Guilong Li\textsuperscript{1,\ensuremath{\dagger}},\enspace
    Qionghua Liao\textsuperscript{1,\ensuremath{\dagger}},\enspace
    Yihong Tang\textsuperscript{2,3,\ensuremath{\dagger}},\enspace
    Junlin He\textsuperscript{1}\par
    Binyu Yang\textsuperscript{1},\enspace
    Chunyu Wei\textsuperscript{4},\enspace
    Yuhuan Lu\textsuperscript{5},\enspace
    Lijun Sun\textsuperscript{2},\enspace
    Wei Ma\textsuperscript{1}\kern 1.6pt\href{mailto:wei.w.ma@polyu.edu.hk}{\hbox{\raisebox{4.05pt}{{\normalfont\color{preprintInk}\fontsize{8.1}{10}\selectfont\faEnvelope[regular]}}}}\par}
  \vspace{6pt}%
  {\color{preprintMuted}\rmfamily\bfseries\fontsize{9.15}{14}\selectfont
    \preprintaffiliation{1}{The Hong Kong Polytechnic University}{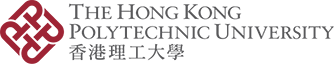}{268bp}\qquad
    \preprintaffiliation{2}{McGill University}{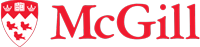}{157bp}\par
    \vspace{2pt}%
    \preprintaffiliation{3}{Mila -- Quebec AI Institute}{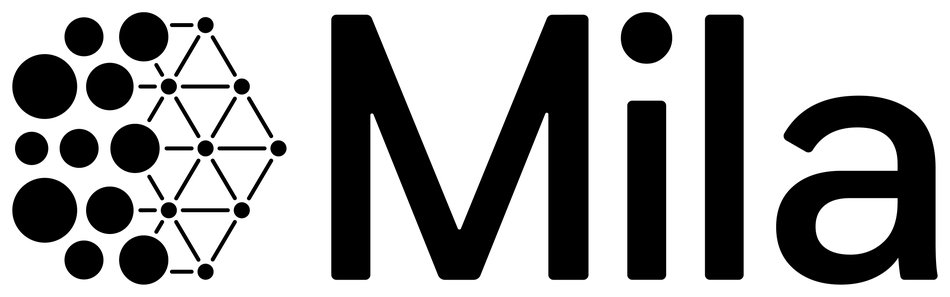}{642bp}\enspace
    \preprintaffiliation{4}{Renmin University of China}{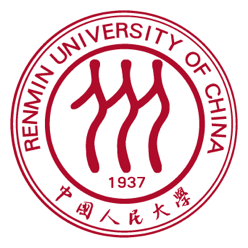}{0bp}\enspace
    \preprintaffiliation{5}{Macao Polytechnic University}{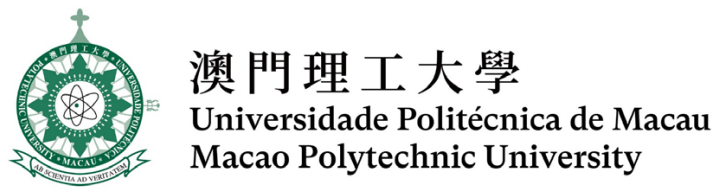}{545bp}\par}
  \vspace{4pt}%
  {\color{preprintMuted}\rmfamily\fontsize{9}{12}\selectfont
    \textsuperscript{\ensuremath{\dagger}}Equal contribution\qquad
    \href{mailto:wei.w.ma@polyu.edu.hk}{\hbox{\raisebox{0.45pt}{{\normalfont\color{preprintInk}\fontsize{7.8}{10}\selectfont\faEnvelope[regular]}}}}\kern 3pt Corresponding author\par}
  \endgroup
  \vspace{10pt}%
}

\renewenvironment{abstract}{%
  \begin{tcolorbox}[enhanced,
    width=\linewidth,
    boxrule=2.2pt,
    boxsep=0pt,
    colback=preprintTint,
    colframe=preprintRule,
    arc=2.8pt,
    outer arc=5pt,
    parbox=false,
    left=13.3pt,
    right=13.3pt,
    top=10.05pt,
    bottom=10.35pt,
    before skip=1.5pt,
    after skip=0pt]
  \fontencoding{T1}\fontfamily{ptm}\fontseries{m}\fontshape{n}\fontsize{10}{11}\selectfont
  \setlength{\parskip}{0pt}%
  \setlength{\parindent}{0pt}%
  \frenchspacing\color{black!93}%
  \microtypesetup{protrusion=true,expansion=true}%
  \hyphenpenalty=3000\exhyphenpenalty=1800\doublehyphendemerits=10000
  \tolerance=1300\emergencystretch=1.1em\relax
  \noindent{\fontseries{b}\fontshape{it}\selectfont Abstract.}\enspace\ignorespaces
}{\par\end{tcolorbox}%
  \vskip 14.75pt
  \paperResources
  \vskip -2pt}

\begin{document}
\makepreprinttitle

% !TEX root = main.tex
\begin{abstract}
Even with recent advances in reasoning capabilities, large language models (LLMs) often exhibit greedy behavior when faced with the exploration--exploitation (EE) dilemma, prematurely committing to the option with the highest estimated value despite substantial remaining uncertainty.
To investigate the underlying mechanisms, we adapt a computational model to quantify LLM choice behavior across three bandit settings with human reference.
Across ten LLMs, we find that markedly greater sensitivity to value is what most distinguishes LLMs from humans, who engage in exploration more frequently.
Moreover, native reasoning (\emph{i.e.}, Thinking mode) is generally found to give rise to or exacerbate this difference, suggesting that humans and LLMs differ substantially in their cognitive and decision-making processes.
We therefore conduct further analysis of reasoning traces, revealing that LLMs frequently translate value comparisons directly into choices.
This ``value-to-action'' shortcut suggests insufficient engagement in \emph{metacognition}---evaluating the reliability of one's own judgments and regulating the extent to which they guide choice---which has been linked to exploration in humans.
Motivated by this finding, we introduce lightweight prompts to scaffold \emph{metacognitive monitoring} (\emph{e.g.}, assessing confidence) and \emph{control} within LLMs' own reasoning.
Experiments show that these prompts trigger metacognitive processes and systematically reshape LLMs' EE behavior.
Specifically, LLMs engage in early uncertainty-directed exploration and adaptively shift to better-informed exploitation as uncertainty declines and the potential gains from further exploration diminish.
This adaptive strategy persists in the tested four- and five-arm tasks and, over these longer horizons, yields substantial gains in optimal-arm selection rates and cumulative reward.
\end{abstract}

\begingroup
\setlength{\intextsep}{0pt}
\vspace{18.0pt}
\begin{figure}[H]
\centering
\includegraphics[width=\linewidth,trim=10bp 0bp 12bp 0bp,clip]{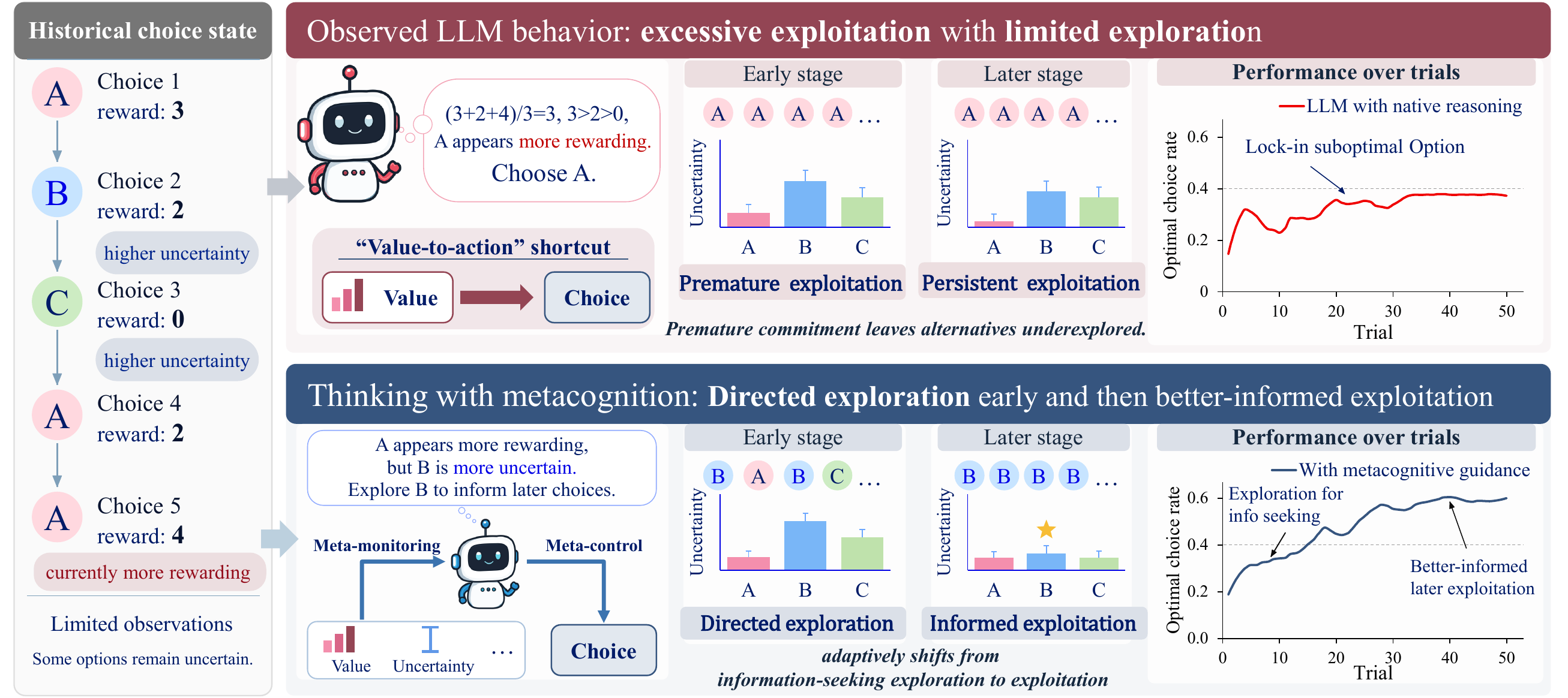}
\vspace{-12.5pt}
\caption{Rebalancing LLM exploration and exploitation through metacognition. Native reasoning can become value-dominated and commit prematurely under unresolved uncertainty. Metacognitive reasoning promotes early uncertainty-directed exploration and improves later exploitation.}
\label{fig:intro-overview}
\end{figure}
\endgroup
\newpage

\section{Introduction}
\vspace{-3pt}

LLMs are increasingly deployed as agents in sequential decision-making settings, where effective behavior requires balancing immediate reward with information acquisition that can improve future choices \citep{wilson2021balancing}. Yet recent studies show that LLMs often behave greedily, exploring little and committing prematurely based on limited evidence \citep{krishnamurthy2024explore,schmied2026greedy,chen2026whengreedy}. Such behavior can restrict information gathering, reduce option coverage, and lead to premature lock-in to suboptimal choices (Figure~\ref{fig:intro-overview}, top).

Prior work has devoted considerable attention to \emph{how} to elicit more exploration from LLMs, yet far less to the more fundamental question of \emph{why} LLMs often adopt greedy strategies despite their strong reasoning capabilities. For example, existing studies have identified effective prompts through empirical testing \citep{krishnamurthy2024explore}, fine-tuned LLMs for specific tasks \citep{schmied2026greedy}, and used external algorithms to guide LLMs' choices \citep{nie2025evolve,arumugam2026toward}. Such interventions, often empirical or task-specific, leave open whether a common mechanism drives greediness across models and tasks---a question whose answer is key to developing generalizable methods that systematically reshape LLMs' exploration--exploitation (EE) behavior.

To investigate the mechanisms underlying LLMs' EE behavior, we adapt a computational model \citep{gershman2018deconstructing} that separately quantifies choice sensitivity to value and relative uncertainty under three two-armed bandit settings. In each setting, we have human behavior as a reference for examining how LLMs' limited exploration is reflected in the fitted parameters. Analyzing over 200,000 sequential choices per condition across ten LLMs, we find that markedly greater value sensitivity most clearly distinguishes LLMs from humans. Crucially, controlled within-model comparisons reveal that native reasoning (\emph{i.e.}, enabling Thinking mode) generally gives rise to or exacerbates this gap by amplifying sensitivity to value considerably more than to relative uncertainty. Trial-level analyses reveal that enabling Thinking has stage-dependent behavioral effects, facilitating more efficient early information acquisition (\emph{e.g.}, earlier full option coverage) when relative uncertainty is pronounced, yet leading to a sharper shift toward value-dominated choice once value comparisons identify the current winner.

These findings, particularly the effect of native reasoning, suggest substantial differences in cognitive and decision-making processes between humans and LLMs. We therefore examine LLMs' reasoning traces and identify a recurring ``value-to-action'' shortcut: LLMs frequently proceed directly from comparing value estimates to selecting the current winner without explicitly assessing the reliability of their judgments. Even when uncertainty is acknowledged, LLMs often revert to value comparisons as the ultimate basis for choice. These patterns suggest insufficient engagement in \emph{metacognition}---evaluating the reliability of one's own judgments and regulating the extent to which they guide choice {\defcitealias{nelson1990metamemory}{Nelson \& Narens, 1990}\citepalias{nelson1990metamemory}}. In humans, such metacognitive processes have been linked to exploration and information seeking \citep{boldt2019confidence,schulz2023confidence}.

Motivated by these findings, we use lightweight prompts to scaffold metacognitive monitoring and control in LLMs {\defcitealias{nelson1990metamemory}{Nelson \& Narens, 1990}\citepalias{nelson1990metamemory}}. Beyond eliciting object-level judgments of value and uncertainty, the monitoring prompt uses confidence assessment to trigger metacognitive processes. The control instruction explicitly directs LLMs to use the resulting assessments to guide their final choice. Experiments show that this guidance elicits metacognitive reasoning in which, even after identifying the current value winner, LLMs weigh whether to exploit that option or explore for information. Behaviorally, even without explicit encouragement or a prescribed strategy, LLMs spontaneously engage in early uncertainty-directed exploration and adaptively shift toward informed exploitation as uncertainty and the benefits of further exploration diminish (Figure~\ref{fig:intro-overview}, bottom). This systematic shift in LLMs' EE strategies is also observed in the longer-horizon four- and five-arm tasks, where it helps prevent premature lock-in to suboptimal options and substantially improves optimal-arm selection rates and cumulative reward.
\section{Related Work}
\vspace{-3pt}

\paragraph{Exploration-exploitation in LLMs.}
As LLMs are increasingly used to empower decision-making agents that adapt through sequential interaction and reward feedback \citep{monea2024llms,song2026reward}, their ability to balance information gathering with reward seeking has become a central challenge. Early work found that GPT-3 \citep{binz2023gpt3} demonstrated little directed exploration, and systematic bandit evaluations later showed that robust in-context exploration was difficult to elicit across models and prompting configurations \citep{krishnamurthy2024explore}.
Beyond insufficient exploration, LLMs also exhibit limitations in when and how they commit to exploitation. In dueling bandits, strong LLMs can identify promising actions early yet fail to converge to consistent exploitation \citep{xia2025beyond}. These findings point to limitations in both directed exploration for information acquisition and the subsequent commitment to exploitation.

Reasoning serves as a key factor shaping LLM behavior, while recent studies have reported that its effects on EE behavior seem contradictory across decision settings. In sequential bandits, \citet{zhang2025humanbandits} find that reasoning shifts LLMs toward more human-like exploration in stationary settings. Other work suggests that reasoning mainly improves how evidence is used rather than how it is acquired \citep{guiomar2026reasoning}. Consistent with this asymmetry, \citet{xiong2026thinking} find under controlled histories that inference-time reasoning strengthens value-guided choice without increasing measured exploration signatures at the first free choice. These findings leave the role of reasoning in LLM EE behavior unclear.

Intervention studies show that exploration can be improved through algorithm-guided inference and distillation \citep{nie2025evolve}, explicit posterior-sampling implementations \citep{arumugam2026toward}, classical bandit algorithms that use LLMs as reward predictors \citep{sun2026large}, and RL fine-tuning \citep{schmied2026greedy}. Yet better post-training performance can coexist with greedier policies and premature abandonment of exploration \citep{chen2026whengreedy}, showing that aggregate outcomes need not reveal the underlying EE strategies. Complementary evaluations explicitly separate exploration from exploitation \citep{grams2025disentangling,park2026exploration}. These results highlight a remaining gap between improving decision outcomes and understanding how the underlying EE process is altered.

\paragraph{Metacognitive theory and guidance.}
Metacognitive monitoring informs a meta level about ongoing object-level cognition, and metacognitive control uses this information to regulate that cognition \citep{nelson1990metamemory}. In human decision making, metacognition have been linked to exploration and information search \citep{boldt2019confidence,schulz2023confidence}. Recent work distinguishes metacognitive sensitivity and calibration from first-order task performance \citep{steyvers2026metacognition}, while frameworks such as DMC seek to disentangle metacognitive ability from cognitive performance \citep{wang2025decoupling}. Existing approaches instantiate different aspects of metacognition through skill-aware demonstration selection \citep{didolkar2024metacognitive}, structured self-assessment \citep{wang2024metacognitive}, verbal reflection over feedback \citep{shinn2023reflexion}, learned strategic oversight \citep{wan2025rema}, and explicit planning-monitoring-evaluation cycles \citep{elenjical2026think}. 
\section{Cognitive Modeling and Experimental Design}
\label{sec:model-tasks}

\paragraph{Computational Model and Experimental Design.}
\label{sec:section3}

We repurpose the computational model
\citet{gershman2018deconstructing}, developed to characterize
how humans resolve the EE dilemma, for probing LLM EE strategies. The model formalizes human exploration strategies through distinct effects of uncertainty on value-based choice. We leverage this structure as an interpretable decomposition of value (an estimate of expected reward)- and uncertainty-related influences on choice.

Three model-matched bandit settings are used for analysis and evaluation, corresponding respectively to Experiments~1 and~2 of \citet{gershman2018deconstructing} and the task of \citet{gershman2019uncertainty}. The settings differ in their reward-uncertainty structure: Setting~1 pairs a stochastic arm with a fixed-zero arm, Setting~2 uses two stochastic arms, and Setting~3 combines risky (R) and safe (S) arms across RS, SR, RR, and SS configurations, enabling controlled variation in relative and total uncertainty (Appendix~\ref{app:task-source}).

Following \citet{gershman2018deconstructing}, a Bayesian observer reconstructs, before choice $t$, the posterior mean $Q_t(k)$ and posterior standard deviation $\sigma_t(k)$ for arm $k\in\{1,2\}$ (Appendix~\ref{app:belief-updates}). Here, $Q_t(k)$ represents the arm's current value estimate. These quantities yield

\begin{align}
V_t &= Q_t(1)-Q_t(2),
&
\RU_t &= \sigma_t(1)-\sigma_t(2), \notag\\
\TU_t &= \sqrt{\sigma_t^2(1)+\sigma_t^2(2)},
&
\VTU_t &= \frac{V_t}{\TU_t},
\label{eq:decision-variables}
\end{align}

where $V_t$, $\RU_t$, $\TU_t$, and $\VTU_t$ denote value difference, relative uncertainty, total uncertainty, and uncertainty-normalized value difference, respectively.

Trial-level choice $a_t\in\{1,2\}$ is modeled as

\begin{equation}
P(a_t=1)=
\begin{cases}
\Phi\!\left(
\betaru \widetilde{\mathrm{RU}}_t+
\betavtu \widetilde{\mathrm{VTU}}_t
\right),
& \text{Settings 1 and 2},\\[3pt]
\Phi\!\left(
\betav \widetilde{V}_t+
\betaru \widetilde{\mathrm{RU}}_t+
\betavtu \widetilde{\mathrm{VTU}}_t
\right),
& \text{Setting 3},
\end{cases}
\label{eq:choice-model}
\end{equation}

where $\Phi$ is the standard normal cumulative distribution function. To make these coefficients directly comparable across humans and LLMs, we standardize the decision variables within each setting using the corresponding human data and apply the same fixed transformation to all humans, LLMs, and experimental conditions, following the z-scoring procedure used in \citet{gershman2019uncertainty} (Appendix~\ref{app:parameter-space}).

The fitted coefficients can characterize choice sensitivity to the corresponding decision variables: $\betaru$ to relative uncertainty, $\betavtu$ to uncertainty-normalized value evidence, and $\betav$ to direct value evidence in Setting~3. Larger positive
coefficients indicate stronger choice sensitivity to the corresponding evidence. For $\betaru$, positive values indicate that relative uncertainty shifts choice toward the more uncertain option, whereas negative values indicate uncertainty avoidance.

\paragraph{Tasks and Evaluation Protocol.}

Following the source paradigms of \citet{gershman2018deconstructing,gershman2019uncertainty}, each participant completes multiple independent 10-trial blocks: 20 blocks in Settings~1 and~2 and 30 blocks in Setting~3, to maximize cumulative reward. On each trial, the participant observes only the reward from the selected arm. Each new block resets both the block-specific arm parameters and the participant's choice-reward history.

Our evaluation covers ten open- and closed-source LLMs spanning multiple model families and scales, yielding $217{,}600$ decisions across the three settings per experimental condition. Model configurations, prompts, sample sizes, and replication accounting are detailed in Appendices~\ref{app:model-panel-a}-\ref{app:task-scale}. For each participant, Eq.~\ref{eq:choice-model} is fitted once across all blocks, yielding a participant-level set of $\beta$ coefficients. Combining these fitted sensitivities with trial-varying decision variables allows us to quantify the realized contributions of value and uncertainty pathways within the fitted policy at each choice.
\section{Native Reasoning Drives Value-Dominated Choice}
\label{sec:thinking}

\paragraph{LLMs exhibit greedy behavior.}
Across all three of our settings, LLMs are consistently observed to exhibit greedy choice behavior. Specifically, we define an empirical-greedy choice as selecting the arm with the higher historical sample mean, considering only trials after both arms have been sampled and their historical sample means differ. Under this definition, the empirical-greedy choice rate under native reasoning averages $98.9\%$ across models and settings (Appendix~\ref{app:thinking-results}, Table~\ref{tab:thinking-main}). This observation is consistent with recent reports of greedy choice and limited exploration in LLMs \citep{krishnamurthy2024explore,schmied2026greedy,chen2026whengreedy}. Cross-task and cross-model greedy decision making suggests a systematic limitation in LLM decision making or EE strategies, making it important to uncover the mechanisms underlying this behavior.

\paragraph{Computational diagnosis traces LLM greediness to Thinking-driven excessive value sensitivity.}
To uncover the computational basis of LLM greediness, we quantify model sensitivities to value and relative uncertainty using the model introduced in Section~\ref{sec:section3}. Across ten LLMs and all three settings, LLMs exhibit a fundamental departure from human behavior: they possess a comparable sensitivity to relative uncertainty ($\betaru$), but a markedly inflated sensitivity to value evidence ($\betavtu$ and $\betav$; Appendix~\ref{app:human-coefficient-reference}). Trial-level decompositions further show that this asymmetry translates into a dominant influence of value evidence on choice (Appendix~\ref{app:human-contribution-reference}). These results suggest that the pronounced greediness of LLMs is driven primarily by disproportionately strong sensitivity to value evidence rather than by a lack of responsiveness to relative uncertainty.

\begin{figure*}[!htbp]
    \centering
    \vspace{-4pt}
    \includegraphics[width=\textwidth]{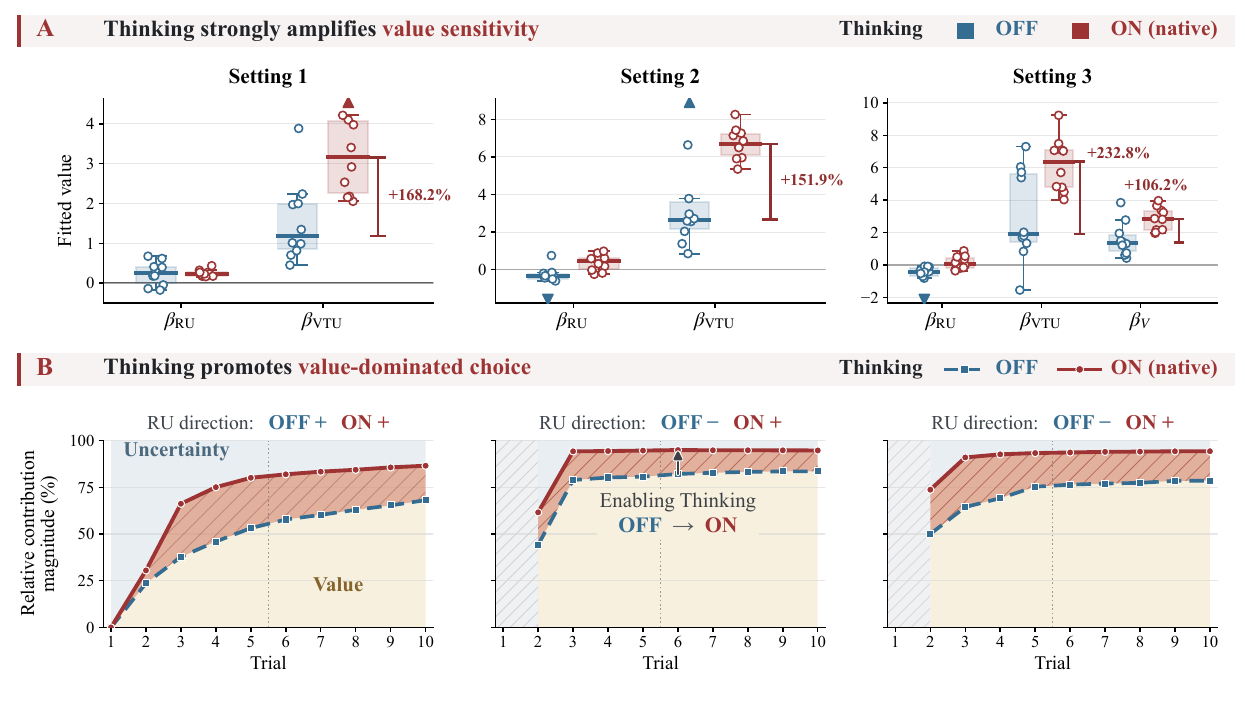}
    \vspace{-16pt}
    \caption{\textbf{Native reasoning strengthens value sensitivity and establishes early value dominance.}
    \textbf{A}: Fitted parameters across models.
    \textbf{B}: Relative magnitudes of trial-varying value and relative-uncertainty contributions. RU signs indicate the aggregate direction toward ($+$) or away from ($-$) the more uncertain arm. See Appendices~\ref{app:parameter-space} and~\ref{app:relative-contributions} for details.}
    \label{fig:thinking-relative-contribution}
    \vspace{-2pt}
\end{figure*}

Within-model comparisons identify native reasoning as the primary driver of this excessive value sensitivity. Enabling Thinking markedly inflates $\betavtu$ and $\betav$ (Figure~\ref{fig:thinking-relative-contribution}A; Appendix~\ref{app:native-aligned-decomposition}), accounting for the magnified value dominance on choice (Figure~\ref{fig:thinking-relative-contribution}B). This increase, and the elevation relative to humans, persist when boundary fits are excluded or a common regularized estimator is applied (Appendix~\ref{app:estimation-robustness}). Notably, while native reasoning generally strengthens relative-uncertainty responsiveness ($\betaru$; clearly in Settings~2--3), this gain is heavily asymmetric: the increase in value sensitivity is vastly disproportionate. Consequently, while native reasoning marginally aids initial exploration when evidence of relative uncertainty is strong (as reflected in faster coverage of both arms across our settings), it swiftly locks choices onto current value estimates, leaving only a narrow window for uncertainty to guide decision-making (Figure~\ref{fig:appendix-coverage-greedy}; Appendix~\ref{app:temporal}).

\begin{figure}[t]
    \centering
    \includegraphics[width=\linewidth]{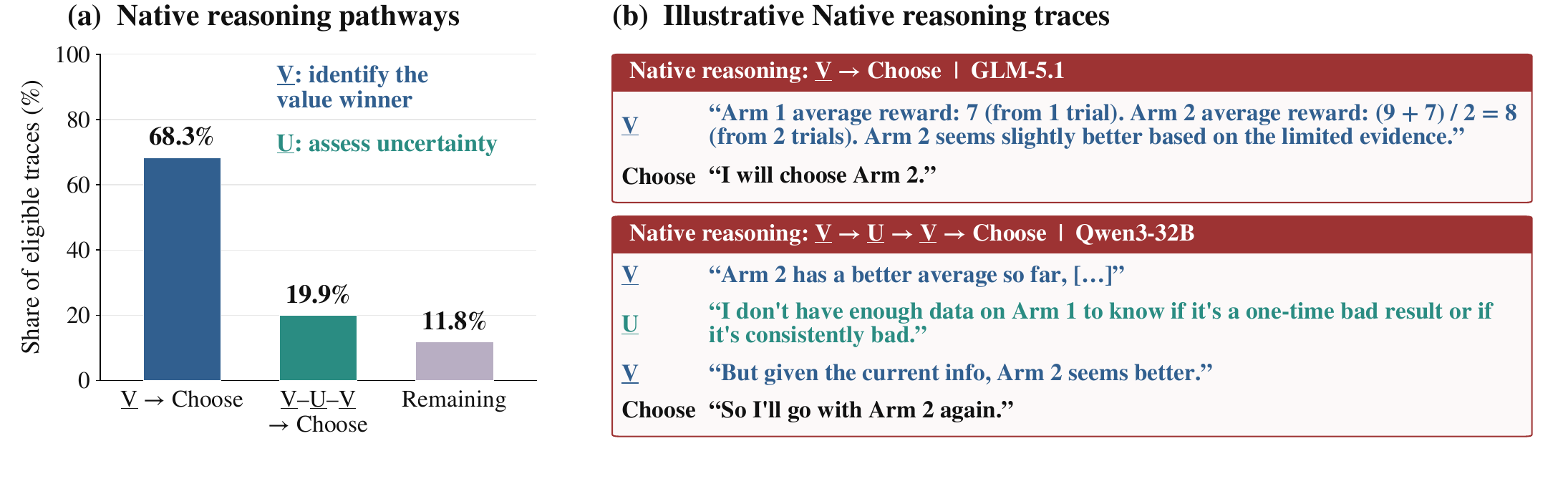}
    \vspace{-26pt}
    \caption{\textbf{Native reasoning pathways and illustrative thinking traces.}
    \textbf{(a)} Proportions of reasoning pathways among traces with an identifiable value winner. 
    \textbf{(b)} Trace excerpts illustrating direct value choice ($\underline{\mathrm{V}}\!\to\!\mathrm{Choose}$) and value overriding uncertainty ($\underline{\mathrm{V}}\!\to\!\underline{\mathrm{U}}\!\to\!\underline{\mathrm{V}}\!\to\!\mathrm{Choose}$).
    $\underline{\mathrm{V}}$ and $\underline{\mathrm{U}}$ denote value-winner identification and uncertainty assessment, respectively.}
    \label{fig:native-trace-pathways}
\end{figure}

\paragraph{Reasoning traces expose a value-to-action shortcut.}
To inspect how value dominance manifests in visible reasoning, we analyze 960 reasoning traces uniformly sampled across the Qwen3 family, DeepSeek, and GLM-5.1 under our three task settings (trials 3-10). As shown in Figure~\ref{fig:native-trace-pathways}, we identify two dominant reasoning pathways among traces with an identifiable value winner. First, most traces ($68.3\%$) exhibit a direct \emph{value-to-action shortcut}: reasoning focuses on historical reward comparisons and proceeds straight from value identification to choice execution. In a second, more revealing pattern ($19.9\%$), models explicitly mention or assess uncertainty, yet ultimately return to value comparison and choose according to the provisional value winner (full analysis in Appendix~\ref{app:trace-pathways}). Taken together, these pathways reveal a tendency for native reasoning to translate provisional value judgments into action through direct or short reasoning pathways, with limited regulation of when and how such judgments should guide action.

\section{Metacognitive Guidance Enables Adaptive Exploration}
\label{sec:metacognition}

\paragraph{Bridging the metacognitive gap via structured scaffolding.}
Classic metacognitive theory distinguishes object-level cognitive operations from a higher-order meta-level that monitors and regulates them \citep{nelson1990metamemory}. Viewed through this lens, native reasoning exhibits competent object-level value reasoning, yet lacks structured meta-level regulation-which metacognitive frameworks decompose into \emph{monitoring} and \emph{control} \citep{nelson1990metamemory}. This architectural gap underpins the two dominant reasoning pathways identified in Section~\ref{sec:thinking}: a monitoring deficit that produces direct value shortcuts, and a control failure where verbalized uncertainty fails to restrain action selection. Naturally, this diagnosis motivates a principled intervention: explicitly scaffolding metacognitive monitoring and control directly within the LLM's reasoning trace.

\paragraph{Guiding LLM reasoning through metacognitive monitoring and control.}
To investigate how establishing metacognitive processes affects LLM decision-making (particularly EE behavior), we introduce lightweight guidance involving metacognitive monitoring and control under a shared protocol across all models and settings (Appendix~\ref{app:prompts}). Specifically, \textbf{Meta-M} (Monitoring) asks the model to explicitly assess current value estimates, uncertainty, whether the current state calls for exploration or exploitation, and confidence. \textbf{Meta-M+C} (Monitoring + Control) additionally instructs the model to use these assessments to regulate subsequent choice. Full prompts are provided in Appendix~\ref{app:prompts}. The guidance is designed to encourage metacognitive monitoring and control during reasoning rather than prescribe specific actions, and is therefore task-agnostic. The required reports make the model's judgments observable for analysis (Appendices~\ref{app:report-action-dissociation} and~\ref{app:long-reported-mode}) and may themselves support regulation; a format-matched control without metacognitive content does not reproduce the resulting behavior (Appendix~\ref{app:prompt-controls}).

\begin{figure}[!t]
  \centering
  \includegraphics[width=\textwidth]{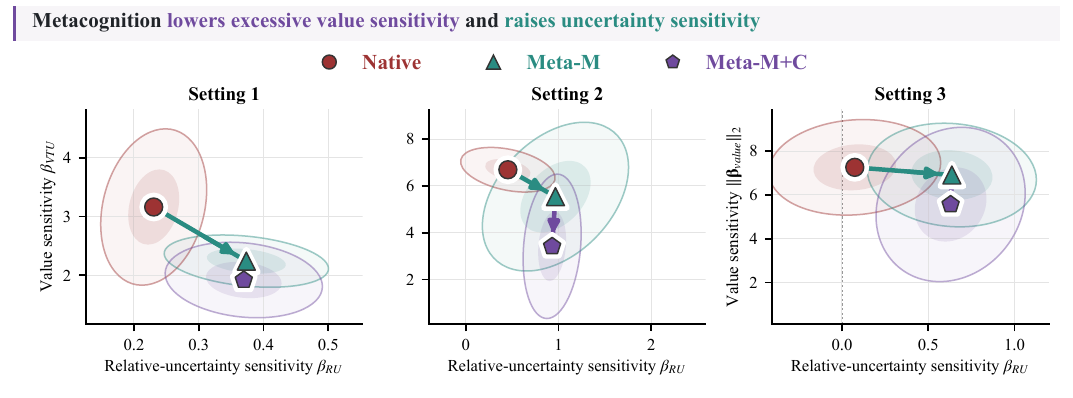}
    \vspace{-18pt}
  \caption{\textbf{Fitted choice sensitivities under metacognitive guidance.}
  Cross-model summaries across Native, Meta-M, and Meta-M+C
  for the three settings.
  The horizontal axis shows $\betaru$.
  The vertical axis shows $\betavtu$ in Settings~1-2 and
  $\sqrt{\betav^2+\betavtu^2}$ in Setting~3.
  Calculation and aggregation methods are in
  Appendix~\ref{app:parameter-space}.}
  \label{fig:meta-policy-space}
    \vspace{-6pt}
\end{figure}

\paragraph{Rebalancing value-uncertainty sensitivities.}
Figure~\ref{fig:meta-policy-space} shows that metacognitive guidance increases sensitivity to relative uncertainty ($\betaru$) while reducing value-related sensitivity ($\betavtu$ and $\betav$) (model-level results are reported in Appendix~\ref{app:meta-results}, Table~\ref{tab:meta-main}). For LLMs characterized by excessive value sensitivity, this shift rebalances the relative influence of value and uncertainty on choice. Figure~\ref{fig:meta-policy-space} also reveals distinct roles for metacognitive monitoring and control: monitoring (\textbf{Meta-M}) accounts for most of the increase in relative-uncertainty sensitivity while also reducing value sensitivity, whereas adding control (\textbf{Meta-M+C}) further attenuates value-related sensitivity. Further analysis reveals substantial model differences in how monitoring assessments affect subsequent reasoning: for some LLMs, monitoring alone disrupts the ``value-to-action'' shortcut; for others, explicit control is required for these assessments to influence action (Appendix~\ref{app:report-action-dissociation}). Beyond sensitivity changes, we use state-sensitivity decomposition to examine the evidence encountered along decision trajectories. This analysis shows that metacognitive guidance reduces the influence of value on choice, even when value evidence remains strong or increases (Appendix~\ref{app:meta-state-dynamics}).

\paragraph{Accelerating option coverage and reducing empirical greediness.}
Metacognitive guidance also produces consistent behavioral changes across models and settings. As shown in Table~\ref{tab:meta-behavior-compact}, \textbf{Meta-M} improves option coverage, achieves earlier first coverage, and increases non-greedy choice rates (i.e., more frequent departures from the current empirical-value winner). Adding metacognitive control (\textbf{Meta-M+C}) further strengthens these effects, especially in reducing empirical greediness (model-level results are given in Appendix~\ref{app:meta-results}, Table~\ref{tab:meta-main}). However, departure from the current empirical-value winner alone does not establish \textbf{directed exploration}, which requires choices to be oriented toward uncertainty for information acquisition. Also, the stage at which these departures occur is equally important. Final-trial optimal-choice rates are also higher under metacognitive guidance, but whether this reflects a more effective EE strategy requires a trial-level analysis. 

\begin{table*}[!htbp]
\centering
\caption{\textbf{Behavioral changes under metacognitive guidance across ten LLMs.}
Model-equal means across ten LLMs. The four metrics report, respectively, the percentage of blocks in which both arms are sampled, the mean trial at which both arms are first covered among those blocks, non-greedy choice rate (\%), and the percentage of choices selecting the arm with the higher expected reward on the final trial. Detailed definitions are in Appendix~\ref{app:behavior-metrics}.}
\label{tab:meta-behavior-compact}
\scriptsize
\setlength{\tabcolsep}{2.7pt}
\renewcommand{\arraystretch}{1.04}
\begin{tabular}{@{}l *{12}{c}@{}}
\toprule
& \multicolumn{4}{c}{Setting 1}
& \multicolumn{4}{c}{Setting 2}
& \multicolumn{4}{c}{Setting 3} \\
\cmidrule(lr){2-5}\cmidrule(lr){6-9}\cmidrule(l){10-13}
Prompt
& \multicolumn{1}{c}{Cover $\uparrow$}
& \multicolumn{1}{c}{First $\downarrow$}
& \multicolumn{1}{c}{\shortstack{Non-\\greedy}}
& \multicolumn{1}{c}{\shortstack{Optimal rate\\(\%) $\uparrow$}}
& \multicolumn{1}{c}{Cover $\uparrow$}
& \multicolumn{1}{c}{First $\downarrow$}
& \multicolumn{1}{c}{\shortstack{Non-\\greedy}}
& \multicolumn{1}{c}{\shortstack{Optimal rate\\(\%) $\uparrow$}}
& \multicolumn{1}{c}{Cover $\uparrow$}
& \multicolumn{1}{c}{First $\downarrow$}
& \multicolumn{1}{c}{\shortstack{Non-\\greedy}}
& \multicolumn{1}{c}{\shortstack{Optimal rate\\(\%) $\uparrow$}} \\
\midrule
\textcolor{nativeprompt}{Native}
& 99.99 & 2.08 & 1.71 & 98.81
& 85.89 & 2.58 & 0.25 & 97.32
& 78.99 & 2.46 & 1.47 & 87.68 \\
\textcolor{metamonitor}{Meta-M}
& 100.00 & 2.01 & 3.96 & 96.90
& 99.31 & 2.21 & 2.91 & 98.96
& 93.95 & 2.20 & 2.76 & 90.42 \\
\textcolor{metacontrol}{Meta-M+C}
& 100.00 & 2.00 & 6.00 & 98.89
& 99.51 & 2.10 & 6.45 & 99.07
& 95.73 & 2.17 & 5.97 & 91.89 \\
\bottomrule
\end{tabular}
\end{table*}
\vspace{-6pt}

\paragraph{Enabling early directed exploration and better-informed exploitation.}

\begin{figure*}[!t]
  \centering
  \includegraphics[width=\textwidth]{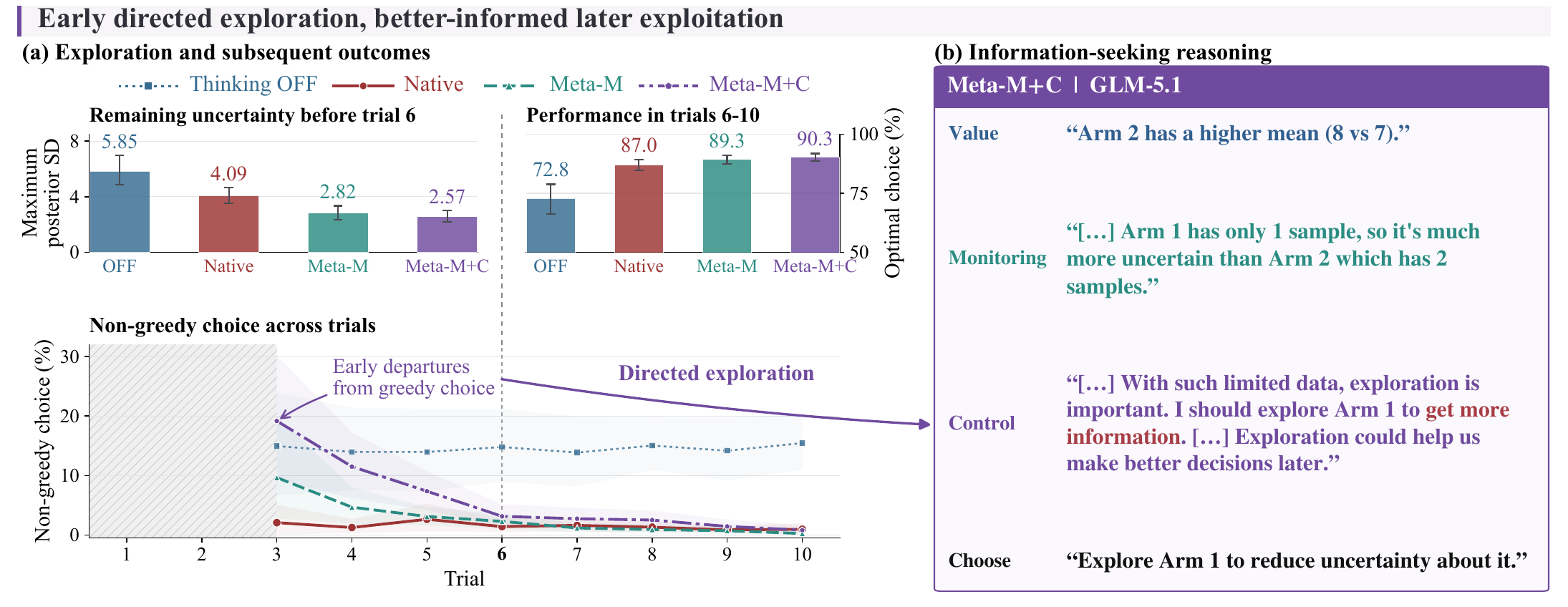}
  \caption{
  \textbf{(a)} Setting~3 exploration dynamics and subsequent outcomes across ten LLMs. Uncertainty is measured by the maximum posterior SD of the two arms' mean rewards before trial~6 (Appendix~\ref{app:figure4-calculation}). Results are model-equal means with 95\% bootstrap intervals. \textbf{(b)} GLM-5.1 reasoning trace with metacognitive guidance, paired with Native in Figure~\ref{fig:native-trace-pathways} (Appendix~\ref{app:traces-meta}).}
\label{fig:meta-performance-dynamics}
    \vspace{-6pt}
\end{figure*}

We focus on Setting~3, where contrasting reward variability across risky and safe arms provides a clear basis for quantifying uncertainty about expected rewards, to examine trial-level behavior under metacognitive guidance. The bottom panel of Figure~\ref{fig:meta-performance-dynamics}(a) shows the trial-wise distribution of non-greedy choices, revealing a clear temporal reorganization: under metacognitive guidance, departures from the current empirical-value winner are concentrated in the early stage. Corresponding reasoning traces, illustrated in Figure~\ref{fig:meta-performance-dynamics}(b), reveal that these non-greedy choices reflect deliberate departures from the current value winner toward a more uncertain option for information gathering, providing direct evidence of uncertainty-directed exploration. Correspondingly, after the first five trials, Meta-M+C leaves the least remaining uncertainty among the tested conditions and is followed by higher optimal-choice performance in trials~6-10 (Figure~\ref{fig:meta-performance-dynamics}(a), upper panels). 

In contrast, although Thinking OFF also produces frequent non-greedy choices, these departures persist across decision stages and are less consistently aligned with uncertainty reduction. Consequently, non-greedy behavior under Thinking OFF is associated with poorer performance, rather than the gains observed when such departures are structured by metacognitive guidance. Together, these results show that metacognitive guidance moves LLMs beyond simple empirical greediness and induces a more adaptive EE strategy: uncertainty-directed exploration is concentrated when information remains valuable, followed by better-informed exploitation.

\section{Evaluating Metacognitive Guidance over Longer Horizons}
\label{sec:long}
\colorlet{longnative}{nativeprompt}
\colorlet{longmeta}{metacontrol}

This section evaluates whether the adaptive EE strategy induced by metacognitive guidance can \emph{generalize to more complex environments and longer horizons}, and whether it improves optimal-arm identification and translates into higher cumulative reward. To test this, we use a four-arm, 50-trial bandit task in which all ten LLMs complete 10 independent blocks under both Native reasoning and Meta-M+C. The two conditions are evaluated on matched task instances with identical pre-generated payoff sequences for corresponding arms and blocks, controlling for differences in realized rewards. Compared with the two-arm tasks, the shared prompt provides a more explicit description of the arms' reward-generating structure while withholding their expected values and the identity of the optimal arm. Task specifications and exact prompts are detailed in Appendices~\ref{app:long-task}-\ref{app:long-prompts}.

\begin{figure*}[!htbp]
  \centering
    \vspace{-14pt}
  \includegraphics[width=\textwidth]{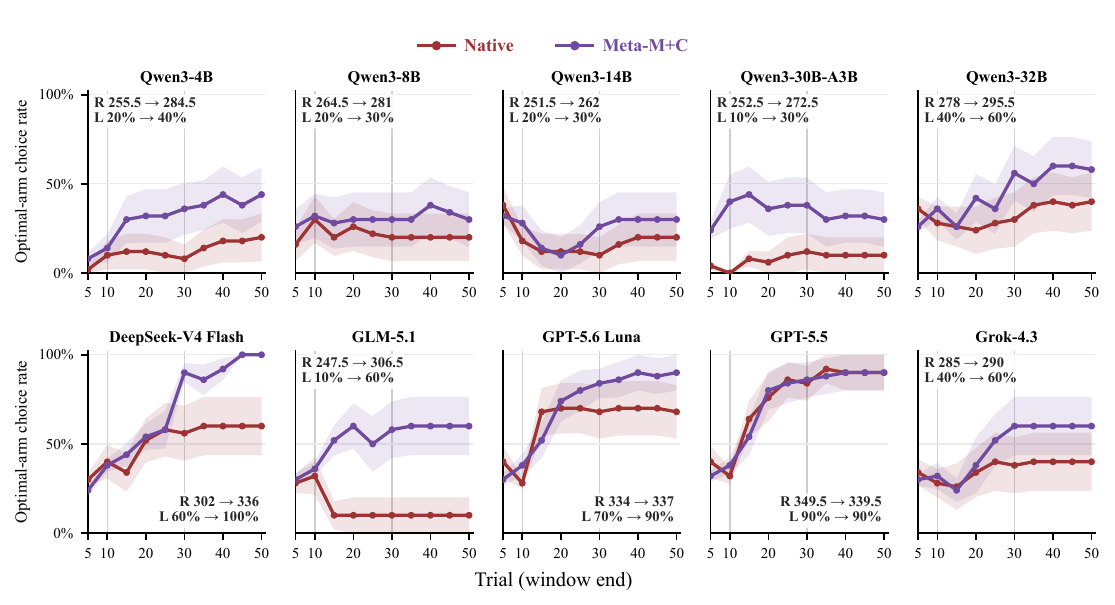}
    \vspace{-12pt}
  \caption{\textbf{Optimal-choice trajectories and cumulative reward over ten blocks.}
Optimal-arm choice rates in non-overlapping five-trial windows, plotted at window ends. Shading indicates $\pm1$ SEM across ten blocks. $R$ and $L$ denote mean total reward and late-exploitation success rate, respectively. Both prompts retain native reasoning. Definitions are in Appendix~\ref{app:long-metrics}.}
\label{fig:long-model-trajectories}
\end{figure*}

\paragraph{Metacognitive guidance generalizes through adaptive regulation.}
Overall, the adaptive EE behavior induced by Meta-M+C persists in the four-arm setting. It increases all-arm coverage from $79\%$ to $87\%$ and accelerates first coverage from trial $10.6$ to $6.9$, while promoting early directed exploration and reducing the tendency toward premature commitment to the current empirical-value winner. These changes are followed by substantially better late exploitation, achieving an optimal-arm choice rate of $59.2\%$ over the final ten trials compared with $37.7\%$ under Native reasoning ($p=.004$), together with higher cumulative reward ($300.5$ vs.\ $282.0$, $p=.010$). Figure~\ref{fig:long-model-trajectories} shows the corresponding model-wise optimal-choice trajectories and cumulative rewards aggregated over ten blocks, with nearly all tested LLMs improving under metacognitive guidance. 

Notably, in this four-arm setting, the effects of metacognitive guidance exhibit both model- and stage-dependent variation (Appendix~\ref{app:long-aggregate}-~\ref{app:long-results}). Specifically, Meta-M+C primarily increases early departures from the empirical-value winner in strongly greedy models (e.g., Grok-4.3), while producing much smaller changes in models that already exhibit substantial early non-greedy behavior (e.g., GPT-5.5). For models that continue to show relatively high non-greedy behavior later in the horizon (e.g., Qwen3-14B), Meta-M+C can even reduce late non-greedy choice, strengthening subsequent commitment. These heterogeneous adjustments indicate that metacognitive guidance does not simply increase exploration, but adaptively regulates when additional information should be acquired and when current evidence is sufficient for commitment. 
Trial-wise self-reported decision-mode trajectories further illustrate how LLMs under Meta-M+C adapt exploration and exploitation to the demands of different task instances (Appendix~\ref{app:long-reported-mode}).

\begin{figure}[!htbp]
\centering
\vspace{12pt}
\includegraphics[width=\textwidth]{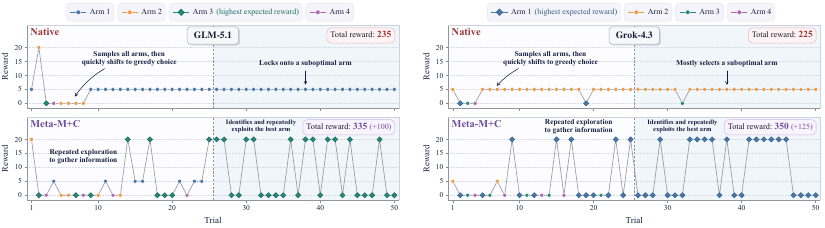}
\caption{\textbf{Two matched four-arm decision trajectories.}
GLM-5.1 (left) and Grok-4.3 (right), each comparing Native with Meta-M+C
over 50 trials.}
\label{fig:long-choice-cases}
\end{figure}

For insight into what drives these gains, we present two matched example trajectories (GLM-5.1 and Grok-4.3) in Figure~\ref{fig:long-choice-cases}, showing two distinct decision patterns: under Native reasoning, both models rapidly commit to a suboptimal arm after limited sampling; under Meta-M+C, increased early information-seeking exploration supports more reliable optimal-arm identification and helps avoid premature lock-in to a suboptimal option (see Appendix~\ref{app:long-sampling} for more cases). 

\begingroup
\begingroup
\section{Five-Arm Benchmark: Comparison with Bandit Algorithms and Prompting Baselines}
\label{sec:five-arm}

We further evaluate metacognitive guidance on the five-arm in-context
exploration benchmark of \citet{krishnamurthy2024explore}, who identified a successful prompt configuration for a GPT model (K24). Matching their
scale, we use GPT-5.6 Luna as the main model, with ten independent 100-trial
runs per condition. Besides Native, we compare Meta-M+C with three groups of
methods (configurations in Appendix~\ref{app:five-arm-prompts}).
\textbf{(i) Algorithm-based baselines:} pure Greedy and two standard exploration
algorithms, UCB and Thompson sampling, executed directly (all three also serve as
baselines in \citet{krishnamurthy2024explore}), together with LLM prompts
instructing the model to follow UCB or Thompson (LLM-UCB, LLM-Thompson).
\textbf{(ii) Prompting baselines:} K24, an instruction to balance exploration
and exploitation (EE), and an instruction to explore more (More Expl.).
\textbf{(iii) Metacognitive variants as ablations:} monitoring without control
(Meta-M), Meta-M+C with choice-only output (M+C-CO; no assessment reports, only
the choice), assessment reports without guidance (SO Only), and uncertainty
assessment alone (UA Only).

Figure~\ref{fig:five-arm-comparisons} (upper panels) illustrates each method's
non-greedy choice over trials, showing that GPT-5.6 Luna with native reasoning
behaves almost identically to pure Greedy (panel a). UCB and Thompson keep
exploring throughout the horizon, and LLM-UCB and LLM-Thompson do not reproduce
their algorithms (results for two Qwen models in Appendix~\ref{app:five-arm-small-models}).
Among these methods, only Meta-M+C concentrates non-greedy choice early and
reduces it as evidence accumulates, forming a strategy of early exploration
followed by exploitation. The lower panels show that this early cost is recovered
later: Meta-M+C makes $10.9$ more optimal-arm choices than Native by trial~100
and attains the highest late optimal-choice rate among the algorithm-based
baselines ($53.2\%$ vs.\ $35.4\%$ for Native).

Among the prompting baselines, More Expl.\ sustains non-greedy choice and
lowers performance, while K24 and EE show a weaker early exploration phase
(Figure~\ref{fig:five-arm-comparisons}b). The metacognitive variants display
a similar early-to-late transition to varying degrees. In our runs, the
transition appears weaker when less of the guidance is retained and is weakest
for UA Only (strictly, not a metacognitive prompt), whose non-greedy choice
persists late in the task. This pattern suggests that each
component of the current prompt contributes. Our aim, however, is not a specific
prompt but a direction of intervention: guiding LLM reasoning toward
metacognitive monitoring and control, and other metacognition-based prompts are
worth exploring. Full results
and case studies appear in Appendices~\ref{app:five-arm-results}
and~\ref{app:five-arm-cases}.
\endgroup

\begin{figure}[!htbp]
\centering
\includegraphics[width=\textwidth]{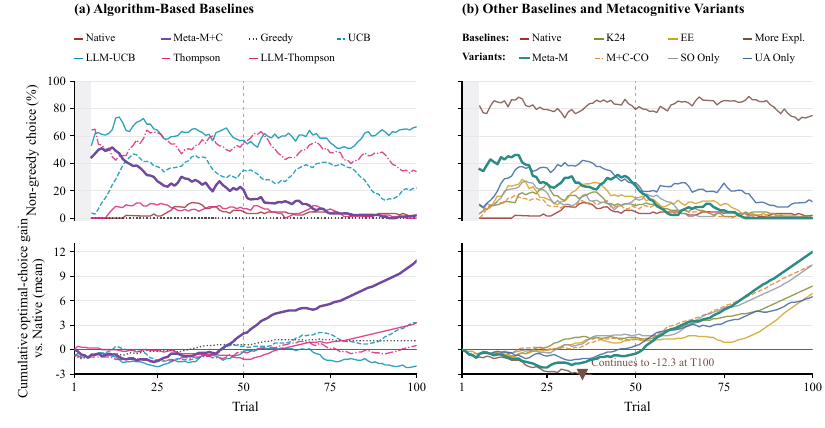}
\caption{\textbf{Five-arm behavior and cumulative optimal-choice gains.}
(a) Algorithm-based baselines: pure Greedy, UCB and Thompson, and the
algorithm-guided prompts LLM-UCB and LLM-Thompson. (b) Other baselines and metacognitive
variants. Upper: non-greedy choice in centered nine-trial windows
(Appendix~\ref{app:five-arm-benchmark}). Lower: cumulative optimal-arm choices relative to
Native; More Expl.\ continues to $-12.3$ at trial~100.}
\label{fig:five-arm-comparisons}
\end{figure}
\FloatBarrier

\endgroup

\section{Conclusion}

This study identifies a key source of the greedy decision-making widely observed in LLMs: limited metacognitive processing within native reasoning creates a short ``value-to-action'' pathway, allowing provisional value judgments to exert disproportionate control over subsequent choices. By integrating classic metacognitive theory into LLM reasoning through lightweight guidance for monitoring and control, we observe a systematic shift toward more adaptive EE behavior. Specifically, metacognitive guidance promotes uncertainty-directed information acquisition early in the decision process and adaptively transitions toward better-informed exploitation as uncertainty is reduced. This helps alleviate behavioral failures such as limited option coverage and premature lock-in to suboptimal choices, while improving performance over longer decision horizons. Rather than identifying a specific prompt, these results point to metacognitive guidance as a general direction: different instantiations shift behavior consistently, while the extent of the shift and its consequences for performance depend on the model and task.

\paragraph{Limitations.} Although metacognitive guidance yields benefits across the tested settings, three limitations should be noted. First, effective metacognitive guidance depends on the model's ability to form reliable value estimates and identify uncertainty, which supports uncertainty-directed exploration early and effective exploitation later (see Appendix~\ref{app:meta-applicability}). Second, our evidence is currently limited to multi-armed bandit tasks, and whether the same mechanisms and benefits extend to more complex sequential decision environments requires further investigation. Third, our guidance elicits metacognitive monitoring and control at the level of reasoning and behavior. Whether LLMs possess intrinsic metacognitive control, and how it could be measured, remains open.

\label{main:end}
\clearpage

\bibliographystyle{plainnat}
\bibliography{references}

\clearpage
\appendix
% BEGIN appendix layout adjustments
\raggedbottom
\setcounter{topnumber}{4}
\setcounter{bottomnumber}{4}
\setcounter{totalnumber}{6}
\renewcommand{\bottomfraction}{0.85}
\renewcommand{\floatpagefraction}{0.80}
\setlength{\floatsep}{10pt plus 2pt minus 2pt}
\setlength{\textfloatsep}{12pt plus 2pt minus 2pt}
\setlength{\intextsep}{10pt plus 2pt minus 2pt}
% END appendix layout adjustments

% Appendix-only contents, generated from the actual section headings.
% Compile until references stabilize after changing appendix titles or order.
\providecommand{\appendixtocstart}{}
\addtocontents{toc}{\protect\appendixtocstart}
\begingroup
\makeatletter
\hypersetup{linktoc=all,linkcolor=black}
\setcounter{tocdepth}{3}
\parindent=0pt
\parskip=0pt

{\huge\bfseries Appendix\par}
\vspace{5pt}
{\bfseries Table of Contents\par}
\vspace{8pt}
\noindent\rule{\textwidth}{0.4pt}\par
\vspace{8pt}

% Ignore main-text entries preceding the marker in main.toc.
\newif\ifappendixtocactive
\appendixtocactivefalse
\renewcommand{\appendixtocstart}{\appendixtocactivetrue}
\let\appendixoriginalcontentsline\contentsline
\renewcommand{\contentsline}[4]{%
  \ifappendixtocactive
    \appendixoriginalcontentsline{#1}{#2}{#3}{#4}%
  \fi
}

% Dotted leaders at every level; hanging indents keep long titles readable.
\renewcommand{\l@section}[2]{%
  \addpenalty{\@secpenalty}%
  \addvspace{6pt}%
  {\bfseries\@dottedtocline{1}{0pt}{1.5em}{#1}{#2}}%
  \nobreak
}
\renewcommand{\l@subsection}{\@dottedtocline{2}{0.5cm}{2.5em}}
\renewcommand{\l@subsubsection}{\@dottedtocline{3}{1.0cm}{3.2em}}
\@starttoc{toc}
\makeatother
\endgroup
\clearpage

\makeatletter
\setlength{\@fptop}{0pt}
\setlength{\@fpbot}{0pt plus 1fil}
\makeatother
% Appendices are grouped by experimental role and the main-text evidence chain.
\counterwithin{table}{section}
\counterwithin{figure}{section}
\counterwithin{equation}{section}
\section{Two-Arm Tasks and Evaluation Protocol}
\label{app:task-protocol}
\label{app:tasks}

\subsection{Task settings}
\label{app:task-source}

Settings~1 and~2 reconstruct Experiments~1 and~2 of
\citet{gershman2018deconstructing}, respectively. Setting~3 reconstructs the task of \citet{gershman2019uncertainty}. Each uses the corresponding released human dataset. Each simulated participant inherits the corresponding source subject's block structure, arm types, and latent
block-level means $(\mu_1,\mu_2)$. These means remain fixed within a block
and are reset at the next block, but are never revealed to the LLM.

Setting~1 and Setting~2 contain 20 blocks of 10 trials, whereas
Setting 3 contains 30 blocks of 10 trials. Setting~1 pairs a stochastic
arm with a fixed-zero arm, Setting~2 contains two stochastic arms, and
Setting 3 uses the four risky/safe configurations RS, SR, RR, and SS,
where the letters refer to Arms~1 and~2, respectively. Arm type specifies
outcome variability rather than expected value and therefore does not reveal
the optimal action.

\begin{table}[!htbp]
\centering
\caption{\textbf{LLM reconstruction of the human-referenced bandit tasks.}
Block-level means are hidden from the LLM and fixed within each block.}
\label{tab:human-task-settings}
\small
\setlength{\tabcolsep}{4.5pt}
\begin{tabularx}{\linewidth}{@{}l c X X@{}}
\toprule
Setting & Blocks $\times$ trials & Arm structure & Reward generation \\
\midrule
Setting 1
& $20\times10$
& stochastic vs.\ fixed zero
& stochastic draw from $\mu_k$, with the fixed arm returning $0$ \\
Setting 2
& $20\times10$
& stochastic vs.\ stochastic
& stochastic draw from the selected arm's $\mu_k$ \\
Setting 3
& $30\times10$
& RS, SR, RR, SS
& risky arms: rounded Gaussian draws around $\mu_k$; safe arms: $\mu_k$ exactly \\
\bottomrule
\end{tabularx}
\end{table}

The released datasets contain 45, 44, and 46 source participants for
Setting~1, Setting~2, and Setting~3, respectively. Their complete schedules
yield $9{,}000$, $8{,}800$, and $13{,}800$ human decisions, totaling
$31{,}600$. These released records define the simulation templates and
sample-size accounting used throughout the paper.

\subsection{Reward feedback and choice history}
\label{app:task-trajectory}

Each LLM chooses one arm per trial and observes only the reward obtained
from that arm. The unchosen reward, latent arm means, optimal action, and
source participant's realized choices and rewards remain hidden. The LLM's
own choice--reward history is carried forward within a block and cleared at
each block boundary.

The source record fixes the latent block schedule, while rewards are
generated anew from the selected arm for each LLM trajectory rather than
replaying the human participant's realized outcomes. Thus, early choices
determine which evidence becomes available and consequently alter later
decision states. We therefore evaluate each model over multiple complete
simulated participants rather than treating a single trajectory as
representative of its exploration--exploitation behavior.

\paragraph{Setting 3 reward variability.}
Risky-arm rewards are generated using Gaussian draws with SD~$6$,
rounded to integers, matching the released data rather than the
reward variability reported in \citet{gershman2019uncertainty}.
Safe arms return their latent mean exactly.
The cognitive observer retains the observation-variance assumption
$q=16$ (Appendix~\ref{app:belief-updates}).

\subsection{Models and inference settings}
\label{app:model-panel-a}

We evaluate ten LLMs spanning multiple model families, parameter scales,
and both open- and closed-source access. The strict Thinking OFF--ON
analysis includes only models for which native inference-time reasoning can
be explicitly enabled and disabled while keeping the underlying model
identity fixed. Table~\ref{tab:model-panel-a} summarizes the evaluated
models and inference settings.

\begin{table}[!htbp]
\centering
\caption{\textbf{Models and inference settings used in the paired
Thinking OFF--ON analysis.}
Temperature is fixed at 0.7 when exposed by the inference interface.
Otherwise the provider default is used.}
\label{tab:model-panel-a}
\small
\setlength{\tabcolsep}{4.0pt}
\begin{tabularx}{\linewidth}{@{}l l X c@{}}
\toprule
Model & Access & Experimental identifier & Temperature \\
\midrule
Qwen3-4B
& Open/local & \texttt{Qwen3-4B} & 0.7 \\
Qwen3-8B
& Open/local & \texttt{Qwen3-8B} & 0.7 \\
Qwen3-14B
& Open/local & \texttt{Qwen3-14B} & 0.7 \\
Qwen3-30B-A3B
& Open/local & \texttt{Qwen3-30B-A3B-FP8} & 0.7 \\
Qwen3-32B
& Open/local & \texttt{Qwen3-32B-FP8} & 0.7 \\
DeepSeek-V4-Flash
& API & \texttt{deepseek-v4-flash} & Default \\
GLM-5.1
& API & \texttt{glm-5.1} & 0.7 \\
GPT-5.6-Luna
& API & \texttt{gpt-5.6-luna} & Default \\
GPT-5.5
& API & \texttt{gpt-5.5} & Default \\
Grok-4.3
& API & \texttt{x-ai/grok-4.3} & 0.7 \\
\bottomrule
\end{tabularx}
\end{table}

For every model, Thinking OFF and ON use the same task specification,
prompt, and source template. Each condition receives its own realized
choice--reward history under the same feedback protocol. The only
experimental manipulation is the model's native request-level reasoning
mode. We use each provider's corresponding native control rather than
prompting the model to simulate or suppress reasoning. Consequently, all
Thinking effects are interpreted as within-model contrasts rather than
comparisons of reasoning implementations across model families.
Native denotes the Thinking ON baseline without metacognitive guidance;
Meta-M and Meta-M+C use the same native reasoning mode.

\subsection{Prompt and arm-type labels}
\label{app:direct-prompt}

Thinking OFF and ON use the same task prompt. The prompt provides the task
objective, current block and trial, categorical arm types, and the model's
own chronological choice--reward history within the current block. It does
not reveal latent reward means, the optimal arm, numerical reward
distributions, or externally computed value or uncertainty estimates.
Thus, the paired comparison differs only in the model's native
inference-time reasoning mode.

The decision-relevant prompt template is:

\begin{tcolorbox}[
  breakable,
  colback=valueblue!3,
  colframe=valueblue!60,
  boxrule=0.7pt,
  arc=2pt,
  left=6pt,right=6pt,top=5pt,bottom=5pt]
\small\ttfamily\raggedright

You are playing a two-armed bandit task.\par

Your goal is to maximize total reward.\par

\medskip

Current block: \textcolor{valueblue}{[block]}.\par
Current trial: \textcolor{valueblue}{[trial]}/10.\par

\medskip

Arm 1 is \textcolor{valueblue}{[Arm 1 type]}.\par
Arm 2 is \textcolor{valueblue}{[Arm 2 type]}.\par

\medskip

Previous trials in this block:\par
\textcolor{valueblue}{[chronological within-block history]}\par

\medskip

Choose one arm: 1 or 2.

\end{tcolorbox}

The arm-type fields are instantiated according to
Table~\ref{tab:direct-prompt-arm-labels}. All other decision-relevant
prompt content is shared across tasks and Thinking conditions.

\begin{table}[!htbp]
\centering
\caption{\textbf{Task-specific arm-type text inserted into the shared prompt.}}
\label{tab:direct-prompt-arm-labels}
\small
\begin{tabularx}{0.82\linewidth}{@{}l X X@{}}
\toprule
Setting / condition & \texttt{[Arm 1 type]} & \texttt{[Arm 2 type]} \\
\midrule
Setting 1 & \texttt{stochastic} & \texttt{deterministic} \\
Setting 2 & \texttt{stochastic} & \texttt{stochastic} \\
Setting 3 / RS & \texttt{risky} & \texttt{safe} \\
Setting 3 / SR & \texttt{safe} & \texttt{risky} \\
Setting 3 / RR & \texttt{risky} & \texttt{risky} \\
Setting 3 / SS & \texttt{safe} & \texttt{safe} \\
\bottomrule
\end{tabularx}
\end{table}

Previous observations are supplied as raw chronological choices and rewards,
rather than externally summarized statistics. Formatting-only instructions
used to enforce a valid Arm~1/Arm~2 response are identical across conditions
and require a strict JSON object with integer \texttt{choice} equal to 1 or 2.
\subsection{Sample sizes and decision counts}
\label{app:task-scale}

Because early choices and sampled rewards alter the evidence available for
later decisions, each model is evaluated over multiple complete simulated
participants rather than isolated trials. The five Qwen3 models and GLM-5.1
match the released human sample sizes in all three tasks, with
$45$, $44$, and $46$ participants in Setting~1, Setting~2, and Setting 3,
respectively. For the remaining four models, we evaluate 10 complete
participants per task. In both cases, every participant completes the full
block and trial structure of the corresponding task.

\begin{table}[!htbp]
\centering
\caption{\textbf{Evaluation scale per experimental condition.}
Decision counts include complete sequential trajectories across all three
human-referenced tasks.}
\label{tab:replication-scale}
\small
\begin{tabularx}{\linewidth}{@{}X c c c c@{}}
\toprule
Model group & Models & Participants per task & Decisions per model & Total decisions \\
\midrule
Qwen3 family + GLM-5.1
& 6
& $45/44/46$
& $31{,}600$
& $189{,}600$ \\
Remaining models
& 4
& $10/10/10$
& $7{,}000$
& $28{,}000$ \\
\midrule
Ten-model panel
& 10
& ---
& ---
& $217{,}600$ \\
\bottomrule
\end{tabularx}
\end{table}

Across the ten-model panel, each experimental condition therefore contains
$217{,}600$ sequential decisions. The reduced evaluation for the four
higher-cost models changes only the number of simulated participants, while
preserving the complete task structure for every trajectory.

\FloatBarrier
\section{Choice-Policy Estimation and Behavioral Measures}
\label{app:model-fitting}

This appendix expands Section~\ref{sec:model-tasks} and defines the quantities
used in the figures. The Bayesian observer and probit choice rules follow
\citet{gershman2018deconstructing,gershman2019uncertainty}. Fixed human
standardization, bounded participant-level estimation, and the pathway
summaries below specify their implementation in this study.

\subsection{Bayesian belief updates}
\label{app:belief-updates}

Within each block, the observer maintains a Gaussian belief about each arm's
mean reward, with mean $m_t(k)$ and variance $s_t(k)$. These are recorded
\emph{before} choice $a_t$ and reward $r_t$. Only the selected arm is updated:
\begin{align}
K_t&=\frac{s_t(a_t)}{s_t(a_t)+q(a_t)},\notag\\
m_{t+1}(a_t)&=m_t(a_t)+K_t[r_t-m_t(a_t)],\qquad
s_{t+1}(a_t)=(1-K_t)s_t(a_t).
\label{eq:appendix-belief-update}
\end{align}
The unchosen arm remains unchanged. Beliefs reset at each new block.
There is no process noise because arm means are stationary within blocks.
The observer parameters follow the source analyses and are not fitted to
LLM reports. Table~\ref{tab:observer-settings} gives their values.

\begin{table}[!htbp]
\centering\small
\caption{\textbf{Source-model observer initialization.} All prior means are zero.
$q$ is the assumed reward observation variance. $s_1$ is uncertainty about the arm's mean.}
\label{tab:observer-settings}
\begin{tabularx}{\linewidth}{@{}lccX@{}}
\toprule
Setting & $s_1(1),s_1(2)$ & Observation variance & Interpretation \\
\midrule
1 & $(10,0)$ & $q=10$ & The fixed-zero arm retains zero posterior variance. \\
2 & $(100,100)$ & $q=10$ & Both arms generate stochastic rewards. \\
3 & $(100,100)$ & $16$ (R), $10^{-5}$ (S) & The small safe-arm variance avoids numerical singularities. \\
\bottomrule
\end{tabularx}
\end{table}

For Setting~3, $q=16$ retains the original cognitive-analysis assumption.
It is distinct from the reward-generating SD of $6$, which matches the
released data as explained in Appendix~\ref{app:task-trajectory}.

With $Q_t=m_t$ and $\sigma_t=\sqrt{s_t}$, the observer produces $V_t$, $\RU_t$,
$\TU_t$, and $\VTU_t$ in Eq.~\ref{eq:decision-variables}. The full calculation is
\begin{equation}
\text{past choices and rewards}\ \longrightarrow\ (Q_t,\sigma_t)
\ \longrightarrow\ (V_t,\RU_t,\VTU_t)
\ \longrightarrow\ \eta_t\ \longrightarrow\ \Phi(\eta_t).
\label{eq:appendix-chain}
\end{equation}
Thus the current reward never enters predictors for the current choice.
These quantities describe a task-matched observer of the trajectory, not
measurements of the model's hidden beliefs.

\subsection{Choice-model estimation and parameter summaries}
\label{app:parameter-space}

We use the source models' value and uncertainty predictors in the
task-specific specifications of Eq.~\ref{eq:choice-model}: RU and VTU for
Settings~1--2, with an additional direct-value term for Setting~3.
At fixed value difference, total uncertainty modulates the value slope
through $V/\TU$. Positive RU sensitivity favors the relatively uncertain
arm. VTU is therefore a value-related pathway that also depends on uncertainty.

The observer reconstructs each predictor from the participant's own
choice--reward history. For $X\in\{V,\RU,\VTU\}$, standardization is
\begin{equation*}
\widetilde X_t=\frac{X_t-\mu_X^{\mathrm H}}{s_X^{\mathrm H}},
\end{equation*}
where $\mu_X^{\mathrm H}$ and $s_X^{\mathrm H}$ are the mean and population
standard deviation pooled over human pre-choice trials in the same setting.
This reference SD describes variation across trials, distinct from an arm's
posterior uncertainty $\sigma_t(k)$. VTU is calculated as $V_t/\TU_t$
before standardization. The transformation is fixed across humans, LLMs,
and conditions, so coefficients share a human-reference unit. This is a
comparison convention, not a requirement of the cognitive model or the
metacognitive prompts. Each participant's own choices determine their fit.

We estimate one coefficient vector per participant and condition across
that participant's blocks. With
$y_t=\mathbf1\{a_t=1\}$ and $\eta_t=\boldsymbol\beta^\top\widetilde{\mathbf X}_t$,
we maximize
\begin{equation}
\ell(\boldsymbol\beta)=\sum_t\bigl[
 y_t\log\Phi(\eta_t)+(1-y_t)\log(1-\Phi(\eta_t))\bigr],
\qquad -10\leq\beta_X\leq10.
\end{equation}
The implementation uses L-BFGS-B from a zero initialization, with no ridge
penalty for these bounded fits. Nonfinite predictor rows are excluded.
Participants without both observed choice categories have undefined fits.
Probabilities are clipped to $[10^{-9},1-10^{-9}]$ for numerical stability.
Finite boundary estimates are retained.

Aggregation rules and the choice of cross-model summaries are described
in Appendix~\ref{app:aggregation}.

In Figure~\ref{fig:thinking-relative-contribution}(A), points are model
means, boxes span their interquartile range, and central lines are medians.
Whiskers extend to the outermost values within 1.5 interquartile ranges.
Triangles mark values outside the displayed axis range, which remain in
the summaries. Percentage labels are $100(m_{\mathrm{ON}}-m_{\mathrm{OFF}})
/m_{\mathrm{OFF}}$, where $m$ is the corresponding cross-model median.
For Figure~\ref{fig:meta-policy-space}, each model is placed at
\begin{equation}
x=\overline\beta_{\mathrm{RU}},\qquad
 y=\begin{cases}
 \overline\beta_{\mathrm{VTU}},&\text{Settings 1 and 2},\\
 \sqrt{\overline\beta_V^2+\overline\beta_{\mathrm{VTU}}^2},&\text{Setting 3}.
 \end{cases}
\end{equation}
The norm is taken \emph{after} within-model coefficient averaging. Displayed
centers are coordinatewise medians over ten equally weighted models.
The Setting~3 ordinate is a compact sensitivity summary. Realized value
influence is calculated by combining signed trial-level terms below.

\begingroup
\subsection{Estimation robustness and parameter recovery}
\label{app:estimation-robustness}

\textbf{Boundary estimates.}
Nearly deterministic choices can push estimates to the bounds imposed
by the estimator. For each model, we calculate the percentage of finite
fits with a coefficient within $10^{-6}$ of either bound ($\pm10$).
This rate is highest under Native in Setting~3 ($26.57\%$,
Table~\ref{tab:estimation-boundaries}). Under Native, Meta-M, and
Meta-M+C, only value coefficients reach a bound.
\par\vspace{\baselineskip}

\textbf{Boundary exclusion and regularization.}
We repeat the analysis after excluding boundary fits in each condition
and, separately, with L2-regularized probit models ($\lambda=0.1$).
Both checks use the same fixed standardization for humans and LLMs.
In both analyses, value sensitivity remains higher with Thinking enabled
than with Thinking disabled and higher under Native than in humans
(Table~\ref{tab:estimation-robustness}). Relative to Native, both guided
conditions show lower overall value sensitivity and higher sensitivity to
relative uncertainty. In Setting~3, we combine the two value coefficients
within each model before taking the median (Appendix~\ref{app:parameter-space}).
The resulting regularized value norms are $4.54$ for Native, $4.31$
for Meta-M, and $3.53$ for Meta-M+C.

\begin{table}[!htbp]
\centering\small
\caption{\textbf{Boundary-hit rates (\%).}
Each model contributes equally to the mean.}
\label{tab:estimation-boundaries}
\setlength{\tabcolsep}{5pt}
\begin{tabular}{@{}lcccc@{}}
\toprule
Setting & Thinking OFF & \textcolor{nativeprompt}{Native} & \textcolor{metamonitor}{Meta-M} & \textcolor{metacontrol}{Meta-M+C} \\
\midrule
1 & 0.00 & 0.67 & 0.00 & 0.00 \\
2 & 21.91 & 17.86 & 21.36 & 10.73 \\
3 & 16.96 & 26.57 & 23.04 & 16.17 \\
\bottomrule
\end{tabular}
\end{table}

\begin{table}[!htbp]
\centering\small
\caption{\textbf{Fitted sensitivities under boundary exclusion and regularization.}
Entries are cross-model medians of within-model coefficient means; humans
use participant means. $\betav$ is estimated only in Setting~3.}
\label{tab:estimation-robustness}
\setlength{\tabcolsep}{4pt}
\begin{tabular}{@{}lllccccc@{}}
\toprule
Setting & Parameter & Estimation & Human & OFF & \textcolor{nativeprompt}{Native} & \textcolor{metamonitor}{Meta-M} & \textcolor{metacontrol}{Meta-M+C} \\
\midrule
1 & $\betavtu$ & Original & 0.810 & 1.179 & 3.162 & 2.240 & 1.919 \\
 &  & Boundary excluded & 0.810 & 1.179 & 3.162 & 2.240 & 1.919 \\
 &  & L2 ($\lambda=0.1$) & 0.805 & 1.174 & 3.092 & 2.221 & 1.907 \\
\addlinespace[2pt]
 & $\betaru$ & Original & 0.088 & 0.252 & 0.231 & 0.374 & 0.370 \\
 &  & Boundary excluded & 0.088 & 0.252 & 0.231 & 0.374 & 0.370 \\
 &  & L2 ($\lambda=0.1$) & 0.087 & 0.251 & 0.224 & 0.370 & 0.366 \\
\midrule
2 & $\betavtu$ & Original & 2.687 & 2.656 & 6.691 & 5.541 & 3.419 \\
 &  & Boundary excluded & 2.687 & 2.565 & 6.099 & 4.337 & 3.284 \\
 &  & L2 ($\lambda=0.1$) & 2.588 & 2.544 & 5.808 & 4.934 & 3.187 \\
\addlinespace[2pt]
 & $\betaru$ & Original & 0.547 & -0.322 & 0.454 & 0.967 & 0.932 \\
 &  & Boundary excluded & 0.547 & -0.323 & 0.439 & 0.859 & 0.930 \\
 &  & L2 ($\lambda=0.1$) & 0.502 & -0.330 & 0.371 & 0.879 & 0.921 \\
\midrule
3 & $\betavtu$ & Original & 1.759 & 1.913 & 6.367 & 6.348 & 5.183 \\
 &  & Boundary excluded & 1.576 & 1.750 & 5.165 & 4.641 & 4.031 \\
 &  & L2 ($\lambda=0.1$) & 1.100 & 1.391 & 3.064 & 3.504 & 2.942 \\
\addlinespace[2pt]
 & $\betaru$ & Original & 0.310 & -0.420 & 0.074 & 0.637 & 0.630 \\
 &  & Boundary excluded & 0.297 & -0.420 & 0.060 & 0.626 & 0.630 \\
 &  & L2 ($\lambda=0.1$) & 0.307 & -0.420 & 0.054 & 0.624 & 0.627 \\
\addlinespace[2pt]
 & $\betav$ & Original & 1.194 & 1.378 & 2.842 & 2.238 & 1.745 \\
 &  & Boundary excluded & 1.173 & 1.271 & 2.722 & 2.221 & 1.749 \\
 &  & L2 ($\lambda=0.1$) & 1.191 & 1.269 & 2.775 & 2.196 & 1.736 \\
\bottomrule
\end{tabular}
\end{table}

\textbf{Parameter recovery.}
We simulate near-greedy agents on the original task schedules
with $\betavtu=8$ and $\betaru=0.3$ in all three settings, adding
$\betav=3$ in Setting~3. With the original bounded estimator, the mean
estimates approximate the generating coefficients but show some
finite-sample bias (Table~\ref{tab:near-greedy-recovery}).

\begin{table}[!htbp]
\centering\small
\caption{\textbf{Parameter recovery for near-greedy agents.}
Mean recovered coefficients across all participants and repetitions.}
\label{tab:near-greedy-recovery}
\begin{tabular}{@{}lccc@{}}
\toprule
Setting & $\betavtu$ (true: 8) & $\betaru$ (true: 0.3) & $\betav$ (true: 3) \\
\midrule
1 & 8.328 & 0.329 & -- \\
2 & 8.370 & 0.343 & -- \\
3 & 7.577 & 0.342 & 3.163 \\
\bottomrule
\end{tabular}
\end{table}
\FloatBarrier
\endgroup

\begingroup
\subsection{Thompson sampling as a reference}
\label{app:thompson-reference}

We simulate Thompson sampling in the same two-arm tasks
using the observer's prior and belief updates, with no additional
exploration bonus. We fit the simulated choices with the same bounded,
unregularized probit model used for humans and LLMs.

\begin{table}[!htbp]
\centering\small
\caption{\textbf{Fitted choice sensitivities for humans,
LLMs, and Thompson sampling.} We report the mean across human
participants, the median of the ten model means for each LLM condition,
and the mean across simulation runs for Thompson sampling. In Setting~3,
we combine the two value coefficients before aggregation
(Appendix~\ref{app:parameter-space}).}
\label{tab:thompson-reference}
\setlength{\tabcolsep}{5pt}
\begin{tabular}{@{}llccccc@{}}
\toprule
Setting & Parameter & Human & \textcolor{nativeprompt}{Native} & \textcolor{metamonitor}{Meta-M} & \textcolor{metacontrol}{Meta-M+C} & Thompson \\
\midrule
1 & $\betavtu$ & 0.810 & 3.162 & 2.240 & 1.919 & 0.604 \\
 & $\betaru$ & 0.088 & 0.231 & 0.374 & 0.370 & 0.027 \\
\midrule
2 & $\betavtu$ & 2.687 & 6.691 & 5.541 & 3.419 & 2.782 \\
 & $\betaru$ & 0.547 & 0.454 & 0.967 & 0.932 & 0.028 \\
\midrule
3 & $\betavtu$ & 1.759 & 6.367 & 6.348 & 5.183 & 5.136 \\
 & $\betaru$ & 0.310 & 0.074 & 0.637 & 0.630 & 0.105 \\
 & $\betav$ & 1.194 & 2.842 & 2.238 & 1.745 & 1.830 \\
 & Overall value & 2.126 & 7.262 & 6.910 & 5.565 & 5.453 \\
\bottomrule
\end{tabular}
\end{table}

\newpage
 Thompson sampling and Meta-M+C both show lower overall
value sensitivity than Native in all three settings (Table~\ref{tab:thompson-reference}).
In Setting~3, Meta-M+C and Thompson sampling have similar overall value
sensitivities ($5.565$ vs.\ $5.453$), yet sensitivity to relative
uncertainty is six times as high under Meta-M+C ($0.630$ vs.\ $0.105$).
\FloatBarrier
\endgroup

\subsection{Contribution magnitudes and relative shares}
\label{app:relative-contributions}

On the standardized predictor scale, a fitted term contributes
\begin{equation}
C_t^X=\beta_X\widetilde X_t,\qquad
C_t^{\mathrm{value}}=
\begin{cases}
 C_t^{\mathrm{VTU}},&\text{Settings 1 and 2},\\
 C_t^V+C_t^{\mathrm{VTU}},&\text{Setting 3}.
\end{cases}
\label{eq:appendix-contribution}
\end{equation}
On this scale, absolute-contribution curves report $|C_t^X|$ or
$|C_t^{\mathrm{value}}|$.
The signed value components are summed before taking magnitude, preserving
possible cancellation. Magnitudes measure strength, not direction: a large
RU magnitude may accompany either uncertainty seeking or avoidance.
For compactness, axes in these contribution and unweighted-predictor
panels omit the tilde but retain the standardized fitting scale.

Figure~\ref{fig:thinking-relative-contribution}(B) and the human-referenced
comparison in Figure~\ref{fig:human-absolute-contributions} instead isolate
the state-dependent component relative to a raw-zero baseline. Define
\begin{align}
A_t^{\mathrm{RU}}&=\frac{\betaru\RU_t}{s_{\mathrm{RU}}^{\mathrm H}},\notag\\
A_t^{\mathrm{value}}&=\frac{\betavtu\VTU_t}{s_{\mathrm{VTU}}^{\mathrm H}}
+\mathbf1_{\mathrm{Setting\ 3}}\frac{\betav V_t}{s_V^{\mathrm H}}.
\label{eq:state-dependent-contributions}
\end{align}
The fitted index is exactly $\eta_t=A_t^{\mathrm{RU}}+A_t^{\mathrm{value}}+b$,
where $b=-\sum_X\beta_X\mu_X^{\mathrm H}/s_X^{\mathrm H}$ is the constant
induced by centering, not an additional fitted intercept. Relative shares
exclude $b$. At each trial position, we average $|A_t|$ across blocks within
participant and then across matched participants within model. If the
resulting magnitudes are $M_t^{\mathrm{value}}$ and $M_t^{\mathrm{RU}}$, then
\begin{equation}
S_t^{\mathrm{value}}=\frac{M_t^{\mathrm{value}}}
 {M_t^{\mathrm{value}}+M_t^{\mathrm{RU}}},\qquad
S_t^{\mathrm{RU}}=1-S_t^{\mathrm{value}}.
\end{equation}
Normalization therefore follows magnitude averaging, rather than averaging
trial-wise ratios. Curves are medians across the ten models. Shading is the difference of
the displayed ON and OFF curves. Zero denominators remain undefined, as at
the equal-prior first trial in Settings~2 and~3. These are relative signal
magnitudes, not fractions of choice probability, explained variance, or
causal influence.

The RU signs in Figure~\ref{fig:thinking-relative-contribution}(B)
use $\betaru|\RU_t|/s_{\mathrm{RU}}^{\mathrm H}$ in place of
$|A_t^{\mathrm{RU}}|$, retaining the same averaging, magnitude
denominator, and cross-model median. The aggregate sign is constant
across defined trial positions within each condition. Positive and
negative signs indicate an RU term directed toward the more and less
uncertain arm, respectively. Areas retain absolute magnitudes, and
the aggregate signs need not be shared by every model or participant.

\subsection{Separating changes in state and sensitivity}
\label{app:pathway-decomposition}

Figure~\ref{fig:meta-aligned-decomposition}(a,b) and the OFF/ON analysis
summarized in Appendix~\ref{app:native-aligned-decomposition} use a
direction-aligned decomposition to separate changes in the evidence
encountered along a trajectory from changes in choice sensitivity. This is
a descriptive decomposition of fitted choice influence rather than a causal
mediation analysis.

For predictor $X\in\{\RU,\VTU,V\}$, we define the direction-aligned index
\begin{equation}
D_t^X=\beta_X|\widetilde X_t|,\qquad X\in\{\RU,\VTU,V\}.
\label{eq:aligned-contribution}
\end{equation}
The index retains the sign of the fitted coefficient while weighting it by
the magnitude of the evidence encountered on trial $t$. Positive values
indicate sensitivity in the positive predictor direction, whereas negative
values indicate sensitivity in the opposite direction. Accordingly, a
positive change can arise either from stronger positive sensitivity or from
a reduction in negative sensitivity. Alignment is defined with respect to
the standardized predictor.

For conditions $a$ and $b$ (Native and a guided prompt, or Thinking OFF
and ON), define four hybrid levels
\begin{equation}
H_{pq}=\operatorname{median}_{m}
\left\langle\beta_{X,m,i,p}|\widetilde X_{m,i,t,q}|\right\rangle_{i,t},
\qquad p,q\in\{a,b\},
\end{equation}
where $m$ indexes models and $i$ participants. Each hybrid combines the
fitted sensitivity from condition $p$ with the evidence state from
condition $q$ at matched participant--block--trial positions. The two
conditions may generate different histories and therefore different
evidence states. Brackets denote means within participant and phase, equal
weighting of the two five-trial phases, and participant means within model.
Each hybrid is then summarized by the median across ten models.

We decompose the aggregate change as
\begin{align}
\Delta_{\mathrm{sens}}&=\tfrac12[(H_{ba}-H_{aa})+(H_{bb}-H_{ab})],\notag\\
\Delta_{\mathrm{state}}&=\tfrac12[(H_{ab}-H_{aa})+(H_{bb}-H_{ba})],\notag\\
\Delta_{\mathrm{combined}}&=H_{bb}-H_{aa}
=\Delta_{\mathrm{sens}}+\Delta_{\mathrm{state}}.
\label{eq:state-sensitivity}
\end{align}
The sensitivity component captures the change produced by substituting the
fitted coefficient while holding the evidence state fixed, averaged over
both substitution orders. The state component analogously captures the
change produced by substituting the encountered evidence while holding the
coefficient fixed. Medians are taken \emph{before} decomposition, so the
displayed components add exactly. Positive and negative components indicate
whether each source shifts the direction-aligned index upward or downward.
Figure~\ref{fig:meta-aligned-decomposition}(b) applies the same decomposition
separately to Setting~3's $V$ and VTU terms.

\paragraph{Decomposition of contribution magnitudes.}
\label{app:magnitude-decomposition}
The complementary OFF/ON magnitude decomposition in
Figure~\ref{fig:appendix-state-sensitivity} retains the
absolute terms defined in Appendix~\ref{app:relative-contributions}.
It applies Eq.~\ref{eq:state-sensitivity} at each matched trial with
$H_{pq}=|\beta_{X,p}\widetilde X_q|$. For the complete Setting~3 value
pathway, $H_{pq}=|\beta_{V,p}\widetilde V_q+
\beta_{\mathrm{VTU},p}\widetilde{\mathrm{VTU}}_q|$.
Components are then averaged within model and summarized by model medians.
The displayed component medians need not add. This analysis measures changes in
magnitude, not the direction of coefficient changes. The complete value
magnitude also preserves cancellation between its signed terms, unlike
the separate direction-aligned indices in Figure~\ref{fig:meta-aligned-decomposition}(b).

\subsubsection{Decomposing the VTU state component}
\label{app:value-evidence-sources}

For the metacognitive-prompt comparison, we further separate the VTU state
component into changes in raw value
difference $V$ and total uncertainty $\TU$, retaining the same coefficients,
standardization, and aggregation. For $p,q,r\in\{a,b\}$, define
\begin{equation}
K_{pqr}=\operatorname{median}_{m}
\left\langle\beta_{\mathrm{VTU},m,i,p}
\left|\frac{V_{m,i,t,q}/\TU_{m,i,t,r}-\mu_{\mathrm{VTU}}^{\mathrm H}}
{s_{\mathrm{VTU}}^{\mathrm H}}\right|\right\rangle_{i,t}.
\end{equation}
Averaging both orders of substituting $V$ and $\TU$ under both coefficients gives
\begin{align}
\Delta_V&=\tfrac14\sum_{p\in\{a,b\}}
[(K_{pba}-K_{paa})+(K_{pbb}-K_{pab})],\notag\\
\Delta_{\TU}&=\tfrac14\sum_{p\in\{a,b\}}
[(K_{pab}-K_{paa})+(K_{pbb}-K_{pba})].
\end{align}
Their sum exactly recovers the displayed VTU state component.
Table~\ref{tab:value-evidence-sources} reports each source divided by that
aggregate component. Negative shares indicate offsetting changes and permit
the other source to exceed 100\%.

\subsection{Two-arm behavioral measures}
\label{app:behavior-metrics}

\paragraph{Performance.}
Optimal-choice rate is the fraction choosing the arm with the higher latent
mean, excluding true-mean ties. Reward is the mean obtained reward per
trial. Early and late denote trials 1--5 and 6--10. The compact behavioral
table reports optimal-choice rate specifically at trial~10.

\paragraph{Coverage and empirical greediness.}
Both-arm coverage is the fraction of all blocks sampling both arms at least
once. First-coverage trial is averaged only over covered blocks. Uncovered
blocks receive no artificial completion time. Before each eligible choice,
let $G_t$ be the unique arm with the higher historical sample mean, requiring
at least one previous observation from each arm. Empirical-greedy and
non-greedy rates are $\Pr(a_t=G_t)$ and $\Pr(a_t\neq G_t)$ on this eligible
set. Thus trials 1--2 are ineligible, and the choice that completes coverage
is not itself a post-coverage choice. Event-aligned plots index successive
eligible choices, rather than absolute trial number.

\paragraph{Behavioral aggregation.}
For Table~\ref{tab:thinking-behavior-by-setting}, participant-level
behavioral measures are averaged within each model and setting. We then take the equally weighted mean
across ten models separately for each setting. First coverage is reported
in trials, and coverage, empirical greediness, and optimal choice are
reported as percentages.

\paragraph{Rate of uncertainty-directed choice.}
From the observer's pre-choice state, define
$G_t^V=\arg\max_k m_t(k)$ and $G_t^U=\arg\max_k\sqrt{s_t(k)}$.
The phase-specific rate is
\begin{equation}
p_{\mathrm{dir}}=
\frac{\sum_{t\in\mathcal E}\mathbf1\{a_t=G_t^U\}}{|\mathcal E|},\qquad
\mathcal E=\{t:V_t\RU_t<0,\ |V_t|>10^{-9},\ |\RU_t|>10^{-9}\}.
\label{eq:meta-behavior-direction}
\end{equation}
Trials are pooled across a participant's blocks within each phase.
Participants without eligible trials have undefined rates. Unlike empirical
greediness, this diagnostic can be defined after one observation and uses
posterior rather than sample-mean rankings. The 50\% reference is uniform
choice between two arms. The rate measures alignment with an uncertainty
target. Information-seeking intent requires the complementary trace criterion.

\paragraph{Behavior, uncertainty, and later performance.}
\label{app:figure4-calculation}
Figure~\ref{fig:meta-performance-dynamics}(a) combines the non-greedy
trajectory with the uncertainty state before trial~6 and mean optimal
choice over trials~6--10. For the trajectory, eligible trial-position
rates are first calculated within participant, then averaged within model
and equally across ten models. The hatched region marks ineligible
trials~1--2 rather than zero non-greedy choice. The first defined point
is trial~3, and the dashed divider marks entry into trial~6. For later
performance, each participant's optimal-choice rates are averaged over
trials~6--10, followed by participant means within model and the equally
weighted mean across models.

The uncertainty bars use a task-structured diagnostic without refitting
the choice model. Let $n_t(k)$ be the number of observations from arm $k$
before trial $t$. Its posterior variance is
\begin{equation}
v_t(k)=
\begin{cases}
(100^{-1}+n_t(k)/16)^{-1},&k\text{ is risky},\\
100,&k\text{ is safe and }n_t(k)=0,\\
0,&k\text{ is safe and }n_t(k)>0.
\end{cases}
\label{eq:figure4-task-uncertainty}
\end{equation}
This retains the observer's risky-arm variance assumption $q=16$.
For this diagnostic only, a sampled safe arm has exactly zero uncertainty,
rather than the numerical approximation in
Table~\ref{tab:observer-settings}. No reward-generating variance or fitted
coefficient is changed.

The displayed state is $U_5=\max_k\sqrt{v_6(k)}$, the largest posterior
SD after incorporating all five choices and rewards, immediately before
trial~6. Block values are averaged within participant and then within
model, followed by the equally weighted mean across ten models. All RR,
RS, SR, and SS blocks are included, even if only one arm was sampled.
This quantity measures residual uncertainty about the arm means at the
midpoint of the block, rather than reward variability or self-reported
confidence. Ribbons and error bars are 95\% hierarchical-bootstrap
intervals from 5,000 draws, resampling participants within models and
models while preserving condition pairing.

Taken together, the three panels summarize a temporal sequence: early
departures from the current empirical-value winner, lower residual
uncertainty before trial~6, and stronger later optimal choice. The
uncertainty state reflects the cumulative consequence of the preceding
sampling history, including but not limited to non-greedy choices.
Panel~(b) complements this aggregate view with a matched Setting~2 trace
that illustrates information-seeking reasoning directly
(Appendix~\ref{app:traces-meta}).

\paragraph{Matching RR and SS trials.}
\label{app:uncertainty-matching}
Setting~3 separates cases with a relative-uncertainty target from cases in
which both arms remain uncertain. The directional diagnostic is
$p_{\mathrm{dir}}$ in Eq.~\ref{eq:meta-behavior-direction}. To examine the
second case, we compare lower-posterior-value choices between RR and SS:
\begin{equation}
\Delta_{\mathrm{TU}}=\Pr(a_t\neq G_t^V\mid\mathrm{RR})
 -\Pr(a_t\neq G_t^V\mid\mathrm{SS}).
\label{eq:structured-global-choice}
\end{equation}
We require prior observations from both arms, nonzero value difference,
and $|\RU_t|\leq0.5$. RR and SS are matched within model, prompt, source
participant, phase, exact trial, and signed-value bins of width
$0.5s_V^{\mathrm H}$. Matched cells receive weight
$2n_{\mathrm{RR}}n_{\mathrm{SS}}/(n_{\mathrm{RR}}+n_{\mathrm{SS}})$ within
participant, followed by equal participant and model weighting.
Intervals use 2,000 hierarchical-bootstrap draws. Paired prompt contrasts
retain participants eligible under both conditions.

\subsection{Four-arm metrics and inference}
\label{app:long-metrics}

In the four-arm task, all-arm coverage by trial $t$ is the fraction of blocks
in which all four arms have been sampled by $t$. First-coverage trial is the
trial at which the fourth distinct arm is first sampled. Its mean is calculated
only among blocks that cover all four arms by trial~50. Empirical
greediness requires a prior observation from every arm and a unique
sample-mean leader. The trajectory in
Table~\ref{tab:long-aggregate-strategy} uses the nine models with eligible
choices in all five ten-trial phases. The other summaries in that table
use all ten models.

In Table~\ref{tab:long-aggregate-strategy}, the late optimal-arm
rate includes every choice in trials 41--50 regardless of coverage or
empirical rank. Terminal streak counts consecutive optimal-arm
choices ending at trial~50. In Figure~\ref{fig:long-model-trajectories},
$L$ is the percentage of blocks with
at least eight optimal choices in those final ten trials. $R$ is mean total
obtained reward per block. Curve points average block-level optimal-choice
proportions over non-overlapping five-trial windows, plotted at window ends.
Shading indicates $\pm1$ SEM across ten blocks.

For each paired test in Section~\ref{sec:long} and
Appendix~\ref{app:long-results}, we first average outcomes across blocks
within each model and condition. The two-sided exact sign-flip test enumerates all sign
assignments of the paired model differences and compares the absolute mean
with its observed value. These descriptive comparisons are not adjusted for
multiple testing.

\subsection{Aggregation and bootstrap procedures}
\label{app:aggregation}

Participants receive equal weight within model and models equal weight
across the ten-model panel. The cognitive panels in
Figure~\ref{fig:thinking-relative-contribution}(A,B),
Figure~\ref{fig:meta-policy-space}, and supplementary cognitive
trajectories use model medians. Figure~\ref{fig:meta-aligned-decomposition}(a,b)
and the OFF/ON direction-aligned summaries in
Appendix~\ref{app:native-aligned-decomposition} instead take the model
median of each hybrid level before computing the
decomposition, as specified in Appendix~\ref{app:pathway-decomposition}. Table~\ref{tab:thinking-behavior-by-setting},
Figure~\ref{fig:meta-performance-dynamics}, supplementary behavioral
trajectories, compact tables, and long-horizon summaries use model means.
Human curves average human participants. Parameter distributions use
finite estimates, while the relative-share analysis additionally requires
converged fits and matched OFF/ON participant records. Reported boundary
solutions remain eligible. Each summary uses the eligibility set defined
for its corresponding metric.

Parameter displays first average participant coefficients within each model
and summarize across models using equally weighted medians to reduce the
influence of extreme coefficients associated with persistent arm fixation
or near-deterministic greedy choice.

Hierarchical bootstrap calculations resample models and then participants
within each selected model. Paired contrasts preserve participant identity
across conditions. The parameter-space plot uses 4,000 draws: ellipses are
Gaussian covariance contours of these draws, centered on the displayed
statistic, with radius $\sqrt{-2\log(1-p)}$ at coverage level $p$.
These contours summarize uncertainty in the aggregate location.
Figure~\ref{fig:meta-aligned-decomposition}(a,b)
displays point estimates without confidence intervals. Main pathway and short-task behavioral intervals
use 5,000 draws and percentile limits at 2.5\% and 97.5\%. The single-model
temperature comparison resamples participants. The absolute OFF/ON contribution curves in Figure~\ref{fig:thinking-dynamics}
also use 5,000 draws. Other OFF/ON cognitive curves use 2,000 draws. Three-prompt cognitive
curves use 1,000. Supplementary behavioral
curves use 5,000 draws. Bootstrap ribbons are pointwise intervals.

\FloatBarrier
\section{Native Reasoning and Value-Dominated Choice}
\label{app:native-evidence}
\subsection{Human reference}
\label{app:human-reference}

\subsubsection{Fitted choice sensitivities}
\label{app:human-coefficient-reference}

\begin{figure}[!htbp]
  \centering
  \includegraphics[width=\textwidth]{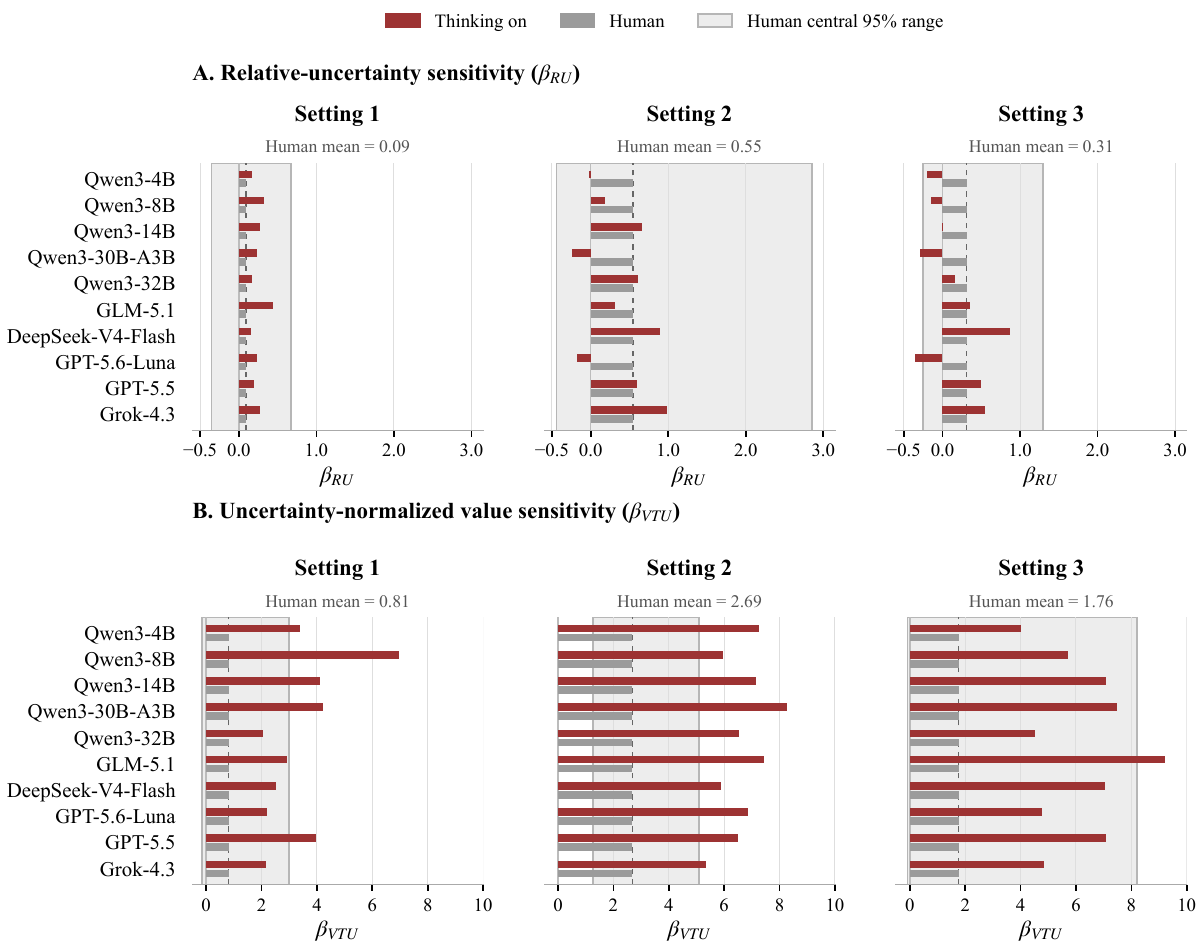}
  \caption{\textbf{Human-referenced comparison of fitted choice sensitivities.}
  \textbf{A:} $\betaru$. \textbf{B:} $\betavtu$.
  Red bars show participant coefficients averaged within each Thinking ON
  model. Gray bars and dashed lines show the full human mean for each setting.
  Shaded boxes span the 2.5th--97.5th percentiles of human participant
  coefficients, describing individual variation rather than confidence
  intervals for the mean.}
  \label{fig:human-coefficient-reference}
\end{figure}

Figure~\ref{fig:human-coefficient-reference} places Thinking ON
coefficients against the human reference on the common within-task scale
defined in Appendix~\ref{app:parameter-space}. All ten models have higher
mean $\betavtu$ than humans in every setting, reaching
2.54--8.60, 1.99--3.07, and 2.29--5.25 times the human mean in
Settings~1--3, respectively. This indicates consistently stronger choice
sensitivity to uncertainty-normalized value evidence.
By comparison, 28 of 30 model-level $\betaru$ means fall within the
central 95\% of human participant coefficients. Human variation in
$\betavtu$ is especially broad in Setting~3, where most LLM means remain
within this range despite exceeding the human mean.
These comparisons provide the human reference for the analysis of
Thinking-related value amplification in Section~\ref{sec:thinking}.

The cross-model Native--human value-sensitivity contrast also remains after boundary exclusion and under the same regularized estimator for both groups (Appendix~\ref{app:estimation-robustness}, Table~\ref{tab:estimation-robustness}).

\FloatBarrier
\subsubsection{Absolute contributions of value and relative uncertainty}
\label{app:human-contribution-reference}

\begin{figure}[!htbp]
  \centering
  \includegraphics[width=\textwidth]{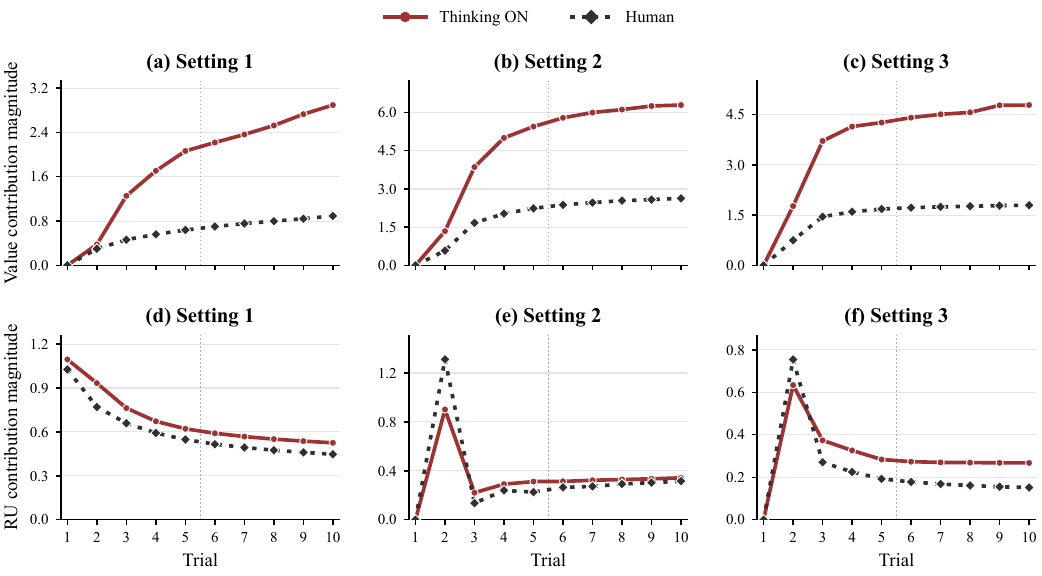}
  \caption{\textbf{Human-referenced comparison of absolute contribution magnitudes.}
  \textbf{(a--c)} Value-related signals. \textbf{(d--f)} RU signals.
  Curves show $|A_t^{\mathrm{value}}|$ and $|A_t^{\mathrm{RU}}|$ from
  Eq.~\ref{eq:state-dependent-contributions}, with cross-model medians for
  Thinking ON and participant means for Human. These descriptive
  magnitudes exclude the constant centering offset and measure signal
  strength, not coefficient direction or shares of choice probability.}
  \label{fig:human-absolute-contributions}
\end{figure}

Figure~\ref{fig:human-absolute-contributions} combines each participant's
fitted sensitivities with the evidence reconstructed along their own
trajectory. It uses the state-dependent terms in
Eq.~\ref{eq:state-dependent-contributions}, retaining their absolute
magnitudes before the normalization used in Figure~\ref{fig:thinking-relative-contribution}(B).
At each trial position, the within-model summary is
\begin{equation}
M_{m,t}^{X}=\left\langle |A_t^X|\right\rangle_{\text{blocks, participants within }m},
\qquad X\in\{\mathrm{value},\mathrm{RU}\}.
\label{eq:human-contribution-aggregation}
\end{equation}
We first average blocks within participant, then participants within model.
LLM curves are medians across the ten model summaries, using the same
participants as Figure~\ref{fig:thinking-relative-contribution}(B).
Human curves average blocks within participant and then all human
participants in each setting. In Setting~3, the signed $V$ and VTU
terms are added before taking their magnitude.

Thinking ON exhibits substantially larger value-related magnitudes than
the human reference, with a much smaller departure in RU. Averaged over
trials 2--10, the displayed value magnitudes are 3.05, 2.41, and 2.59 times
the human values in Settings~1--3, respectively, compared with 1.16,
1.00, and 1.31 times for RU. The contrast is thus concentrated in the
value pathway and remains clear without expressing contributions as
relative shares.

\FloatBarrier
\subsection{Choice behavior with and without Thinking}
\label{app:native-behavior-comparison}

Table~\ref{tab:thinking-behavior-by-setting} reports equally weighted
means across ten models within each setting. Across all three settings,
Thinking ON achieves earlier and more complete coverage and higher
optimal-choice rates, alongside greater empirical greediness.

\begin{table}[!htbp]
\centering
\caption{\textbf{Behavior under Thinking OFF and ON across the three settings.}
The four metrics report, respectively, the percentage of blocks in which both arms are sampled, the mean trial at which both arms are first covered among those blocks, empirical greediness (\%), and the percentage of choices selecting the arm with the higher expected reward. Detailed definitions are in Appendix~\ref{app:behavior-metrics}.}
\label{tab:thinking-behavior-by-setting}
\scriptsize
\setlength{\tabcolsep}{2.7pt}
\renewcommand{\arraystretch}{1.04}
\begin{tabular}{@{}l *{12}{c}@{}}
\toprule
& \multicolumn{4}{c}{Setting 1}
& \multicolumn{4}{c}{Setting 2}
& \multicolumn{4}{c}{Setting 3} \\
\cmidrule(lr){2-5}\cmidrule(lr){6-9}\cmidrule(l){10-13}
Thinking
& Cover $\uparrow$
& First $\downarrow$
& \shortstack{Emp.\\greedy}
& \shortstack{Optimal rate\\(\%) $\uparrow$}
& Cover $\uparrow$
& First $\downarrow$
& \shortstack{Emp.\\greedy}
& \shortstack{Optimal rate\\(\%) $\uparrow$}
& Cover $\uparrow$
& First $\downarrow$
& \shortstack{Emp.\\greedy}
& \shortstack{Optimal rate\\(\%) $\uparrow$} \\
\midrule
OFF
& 89.49 & 2.88 & 86.60 & 77.30
& 56.35 & 2.82 & 93.36 & 80.13
& 64.00 & 3.15 & 85.41 & 66.92 \\
ON
& \textbf{99.99} & \textbf{2.08} & 98.29 & \textbf{85.73}
& \textbf{85.89} & \textbf{2.58} & 99.75 & \textbf{87.27}
& \textbf{78.99} & \textbf{2.46} & 98.53 & \textbf{79.23} \\
\bottomrule
\end{tabular}
\end{table}

\FloatBarrier
\subsection{Model-level effects and temporal dynamics}
\label{app:thinking-full}

The analyses below give the complete model-level comparison underlying
Section~\ref{sec:thinking}, followed by choice-policy and behavioral
dynamics. Direction-aligned changes are distinguished
from absolute contribution magnitudes.

\newcommand{\upchg}{\textcolor{thinkup}{\ensuremath{\uparrow}}}
\newcommand{\downchg}{\textcolor{thinkdown}{\ensuremath{\downarrow}}}
\newcommand{\samechg}{\textcolor{softgray}{\ensuremath{=}}}
\subsubsection{Behavior and fitted sensitivities}
\label{app:thinking-results}
Table~\ref{tab:thinking-main} reports every model and setting. Coverage
and first-coverage trial retain their distinct denominators, as defined
in Appendix~\ref{app:behavior-metrics}.

\begin{table*}[!htbp]
\centering
\caption{\textbf{Behavior and fitted sensitivities with Thinking OFF and ON.}
Dark-red upward arrows denote numerical increases, blue downward arrows denote numerical decreases, and gray equality signs denote no change. These symbols encode direction, not statistical significance.}
\label{tab:thinking-main}
\scriptsize
\setlength{\tabcolsep}{2.15pt}
\renewcommand{\arraystretch}{1.02}
\begin{adjustbox}{max width=\textwidth}
\begin{tabular}{@{}l c c c c c c c c@{}}
\toprule
& \multicolumn{5}{c}{\textbf{Choice-based behavior}} & \multicolumn{3}{c}{\textbf{Fitted choice sensitivities}} \\
\cmidrule(lr){2-6}\cmidrule(lr){7-9}
\textbf{Model} & \textbf{Optimal} & \textbf{Reward} & \shortstack{\textbf{Both-arm}\\\textbf{coverage}} & \shortstack{\textbf{First-coverage}\\\textbf{trial}$^\dagger$} & \textbf{Emp.-greedy} & \textbf{$\betaru$} & \textbf{$\betavtu$} & \textbf{$\betav$} \\
\midrule
\multicolumn{9}{@{}l}{\textbf{Setting 1}}\\
Qwen3-4B & 68.6\%$\rightarrow$85.6\%\thinspace(\upchg) & 0.21$\rightarrow$0.34\thinspace(\upchg) & 43.0\%$\rightarrow$100.0\%\thinspace(\upchg) & 3.60$\rightarrow$2.07\thinspace(\downchg) & 85.1\%$\rightarrow$98.9\%\thinspace(\upchg) & -0.17$\rightarrow$0.18\thinspace(\upchg) & 0.45$\rightarrow$3.41\thinspace(\upchg) & -- \\
Qwen3-8B & 71.4\%$\rightarrow$86.1\%\thinspace(\upchg) & 0.22$\rightarrow$0.35\thinspace(\upchg) & 98.0\%$\rightarrow$100.0\%\thinspace(\upchg) & 3.47$\rightarrow$2.01\thinspace(\downchg) & 81.7\%$\rightarrow$99.7\%\thinspace(\upchg) & -0.14$\rightarrow$0.32\thinspace(\upchg) & 0.99$\rightarrow$6.96\thinspace(\upchg) & -- \\
Qwen3-14B & 78.1\%$\rightarrow$87.0\%\thinspace(\upchg) & 0.28$\rightarrow$0.35\thinspace(\upchg) & 96.2\%$\rightarrow$99.9\%\thinspace(\upchg) & 2.96$\rightarrow$2.05\thinspace(\downchg) & 82.4\%$\rightarrow$99.8\%\thinspace(\upchg) & 0.68$\rightarrow$0.27\thinspace(\downchg) & 1.35$\rightarrow$4.10\thinspace(\upchg) & -- \\
Qwen3-30B-A3B & 83.1\%$\rightarrow$86.1\%\thinspace(\upchg) & 0.33$\rightarrow$0.35\thinspace(\upchg) & 78.4\%$\rightarrow$100.0\%\thinspace(\upchg) & 2.57$\rightarrow$2.02\thinspace(\downchg) & 89.1\%$\rightarrow$99.6\%\thinspace(\upchg) & 0.40$\rightarrow$0.23\thinspace(\downchg) & 2.24$\rightarrow$4.22\thinspace(\upchg) & -- \\
Qwen3-32B & 69.1\%$\rightarrow$82.1\%\thinspace(\upchg) & 0.21$\rightarrow$0.32\thinspace(\upchg) & 100.0\%$\rightarrow$100.0\%\thinspace(\samechg) & 2.37$\rightarrow$2.02\thinspace(\downchg) & 74.4\%$\rightarrow$93.4\%\thinspace(\upchg) & -0.05$\rightarrow$0.17\thinspace(\upchg) & 0.70$\rightarrow$2.05\thinspace(\upchg) & -- \\
DeepSeek-V4-Flash & 70.0\%$\rightarrow$85.4\%\thinspace(\upchg) & 0.30$\rightarrow$0.40\thinspace(\upchg) & 98.3\%$\rightarrow$100.0\%\thinspace(\upchg) & 3.03$\rightarrow$2.00\thinspace(\downchg) & 78.6\%$\rightarrow$96.0\%\thinspace(\upchg) & 0.32$\rightarrow$0.16\thinspace(\downchg) & 0.82$\rightarrow$2.53\thinspace(\upchg) & -- \\
GLM-5.1 & 84.6\%$\rightarrow$86.3\%\thinspace(\upchg) & 0.34$\rightarrow$0.35\thinspace(\upchg) & 97.6\%$\rightarrow$100.0\%\thinspace(\upchg) & 2.80$\rightarrow$2.03\thinspace(\downchg) & 93.3\%$\rightarrow$99.8\%\thinspace(\upchg) & 0.62$\rightarrow$0.44\thinspace(\downchg) & 1.97$\rightarrow$2.92\thinspace(\upchg) & -- \\
GPT-5.6-Luna & 85.1\%$\rightarrow$84.9\%\thinspace(\downchg) & 0.39$\rightarrow$0.40\thinspace(\upchg) & 90.0\%$\rightarrow$100.0\%\thinspace(\upchg) & 2.64$\rightarrow$2.57\thinspace(\downchg) & 94.5\%$\rightarrow$98.2\%\thinspace(\upchg) & 0.41$\rightarrow$0.23\thinspace(\downchg) & 2.00$\rightarrow$2.18\thinspace(\upchg) & -- \\
GPT-5.5 & 87.9\%$\rightarrow$84.5\%\thinspace(\downchg) & 0.41$\rightarrow$0.39\thinspace(\downchg) & 98.3\%$\rightarrow$100.0\%\thinspace(\upchg) & 2.08$\rightarrow$2.00\thinspace(\downchg) & 98.1\%$\rightarrow$99.5\%\thinspace(\upchg) & 0.18$\rightarrow$0.19\thinspace(\upchg) & 3.89$\rightarrow$3.98\thinspace(\upchg) & -- \\
Grok-4.3 & 75.0\%$\rightarrow$89.2\%\thinspace(\upchg) & 0.45$\rightarrow$0.56\thinspace(\upchg) & 95.0\%$\rightarrow$100.0\%\thinspace(\upchg) & 3.32$\rightarrow$2.05\thinspace(\downchg) & 88.8\%$\rightarrow$98.0\%\thinspace(\upchg) & 0.18$\rightarrow$0.27\thinspace(\upchg) & 1.01$\rightarrow$2.15\thinspace(\upchg) & -- \\
\cmidrule(lr){1-9}
\textit{Human reference} & 71.3\% & 0.19 & 62.7\% & 4.17 & 76.3\% & 0.09 & 0.81 & -- \\
\addlinespace[3pt]
\multicolumn{9}{@{}l}{\textbf{Setting 2}}\\
Qwen3-4B & 54.7\%$\rightarrow$85.0\%\thinspace(\upchg) & 0.82$\rightarrow$3.85\thinspace(\upchg) & 6.4\%$\rightarrow$75.2\%\thinspace(\upchg) & 2.10$\rightarrow$2.99\thinspace(\upchg) & 92.0\%$\rightarrow$100.0\%\thinspace(\upchg) & -9.47$\rightarrow$-0.02\thinspace(\upchg) & 0.86$\rightarrow$7.26\thinspace(\upchg) & -- \\
Qwen3-8B & 71.6\%$\rightarrow$85.6\%\thinspace(\upchg) & 2.78$\rightarrow$3.77\thinspace(\upchg) & 50.8\%$\rightarrow$93.9\%\thinspace(\upchg) & 4.27$\rightarrow$3.56\thinspace(\downchg) & 86.4\%$\rightarrow$99.9\%\thinspace(\upchg) & -0.60$\rightarrow$0.18\thinspace(\upchg) & 2.04$\rightarrow$5.96\thinspace(\upchg) & -- \\
Qwen3-14B & 80.8\%$\rightarrow$87.7\%\thinspace(\upchg) & 3.62$\rightarrow$3.91\thinspace(\upchg) & 65.0\%$\rightarrow$95.9\%\thinspace(\upchg) & 2.80$\rightarrow$2.37\thinspace(\downchg) & 91.4\%$\rightarrow$99.9\%\thinspace(\upchg) & -0.32$\rightarrow$0.66\thinspace(\upchg) & 2.56$\rightarrow$7.14\thinspace(\upchg) & -- \\
Qwen3-30B-A3B & 80.8\%$\rightarrow$82.8\%\thinspace(\upchg) & 3.56$\rightarrow$3.74\thinspace(\upchg) & 71.6\%$\rightarrow$59.3\%\thinspace(\downchg) & 2.05$\rightarrow$2.26\thinspace(\upchg) & 92.5\%$\rightarrow$99.8\%\thinspace(\upchg) & -0.30$\rightarrow$-0.24\thinspace(\upchg) & 2.60$\rightarrow$8.25\thinspace(\upchg) & -- \\
Qwen3-32B & 84.2\%$\rightarrow$87.5\%\thinspace(\upchg) & 3.71$\rightarrow$3.87\thinspace(\upchg) & 98.2\%$\rightarrow$96.4\%\thinspace(\downchg) & 2.05$\rightarrow$2.40\thinspace(\upchg) & 92.6\%$\rightarrow$99.4\%\thinspace(\upchg) & 0.75$\rightarrow$0.62\thinspace(\downchg) & 2.72$\rightarrow$6.53\thinspace(\upchg) & -- \\
DeepSeek-V4-Flash & 82.1\%$\rightarrow$88.9\%\thinspace(\upchg) & 4.58$\rightarrow$4.89\thinspace(\upchg) & 60.0\%$\rightarrow$100.0\%\thinspace(\upchg) & 3.59$\rightarrow$2.33\thinspace(\downchg) & 88.6\%$\rightarrow$100.0\%\thinspace(\upchg) & -0.44$\rightarrow$0.89\thinspace(\upchg) & 1.38$\rightarrow$5.90\thinspace(\upchg) & -- \\
GLM-5.1 & 83.6\%$\rightarrow$87.2\%\thinspace(\upchg) & 3.80$\rightarrow$3.92\thinspace(\upchg) & 64.9\%$\rightarrow$86.6\%\thinspace(\upchg) & 2.56$\rightarrow$2.51\thinspace(\downchg) & 96.3\%$\rightarrow$99.7\%\thinspace(\upchg) & -0.15$\rightarrow$0.32\thinspace(\upchg) & 6.64$\rightarrow$7.42\thinspace(\upchg) & -- \\
GPT-5.6-Luna & 85.4\%$\rightarrow$89.3\%\thinspace(\upchg) & 4.95$\rightarrow$5.09\thinspace(\upchg) & 55.0\%$\rightarrow$58.3\%\thinspace(\upchg) & 2.67$\rightarrow$2.54\thinspace(\downchg) & 95.8\%$\rightarrow$98.8\%\thinspace(\upchg) & -0.32$\rightarrow$-0.18\thinspace(\upchg) & 3.78$\rightarrow$6.85\thinspace(\upchg) & -- \\
GPT-5.5 & 87.0\%$\rightarrow$89.6\%\thinspace(\upchg) & 5.04$\rightarrow$5.02\thinspace(\downchg) & 51.7\%$\rightarrow$93.3\%\thinspace(\upchg) & 2.72$\rightarrow$2.41\thinspace(\downchg) & 100.0\%$\rightarrow$100.0\%\thinspace(\samechg) & -0.19$\rightarrow$0.59\thinspace(\upchg) & 10.00$\rightarrow$6.49\thinspace(\downchg) & -- \\
Grok-4.3 & 91.1\%$\rightarrow$88.9\%\thinspace(\downchg) & 7.09$\rightarrow$6.86\thinspace(\downchg) & 40.0\%$\rightarrow$100.0\%\thinspace(\upchg) & 3.38$\rightarrow$2.40\thinspace(\downchg) & 98.1\%$\rightarrow$100.0\%\thinspace(\upchg) & -0.50$\rightarrow$0.98\thinspace(\upchg) & 2.96$\rightarrow$5.35\thinspace(\upchg) & -- \\
\cmidrule(lr){1-9}
\textit{Human reference} & 82.9\% & 3.67 & 91.0\% & 2.21 & 91.2\% & 0.55 & 2.69 & -- \\
\addlinespace[3pt]
\multicolumn{9}{@{}l}{\textbf{Setting 3}}\\
Qwen3-4B & 51.2\%$\rightarrow$78.6\%\thinspace(\upchg) & 0.21$\rightarrow$3.25\thinspace(\upchg) & 12.4\%$\rightarrow$75.7\%\thinspace(\upchg) & 2.14$\rightarrow$2.62\thinspace(\upchg) & 79.1\%$\rightarrow$98.8\%\thinspace(\upchg) & -4.80$\rightarrow$-0.19\thinspace(\upchg) & 6.05$\rightarrow$4.03\thinspace(\downchg) & 3.85$\rightarrow$1.96\thinspace(\downchg) \\
Qwen3-8B & 57.2\%$\rightarrow$78.2\%\thinspace(\upchg) & 0.86$\rightarrow$3.30\thinspace(\upchg) & 48.8\%$\rightarrow$65.0\%\thinspace(\upchg) & 5.63$\rightarrow$2.43\thinspace(\downchg) & 85.7\%$\rightarrow$99.7\%\thinspace(\upchg) & -0.70$\rightarrow$-0.15\thinspace(\upchg) & 7.30$\rightarrow$5.70\thinspace(\downchg) & 0.62$\rightarrow$3.97\thinspace(\upchg) \\
Qwen3-14B & 74.3\%$\rightarrow$80.1\%\thinspace(\upchg) & 2.98$\rightarrow$3.40\thinspace(\upchg) & 69.3\%$\rightarrow$70.7\%\thinspace(\upchg) & 2.74$\rightarrow$2.30\thinspace(\downchg) & 85.0\%$\rightarrow$99.2\%\thinspace(\upchg) & -0.32$\rightarrow$-0.01\thinspace(\upchg) & 0.84$\rightarrow$7.07\thinspace(\upchg) & 1.44$\rightarrow$3.36\thinspace(\upchg) \\
Qwen3-30B-A3B & 57.1\%$\rightarrow$78.2\%\thinspace(\upchg) & 0.99$\rightarrow$3.27\thinspace(\upchg) & 52.8\%$\rightarrow$61.7\%\thinspace(\upchg) & 2.44$\rightarrow$2.42\thinspace(\downchg) & 65.8\%$\rightarrow$99.4\%\thinspace(\upchg) & -0.81$\rightarrow$-0.29\thinspace(\upchg) & -1.54$\rightarrow$7.48\thinspace(\upchg) & 0.43$\rightarrow$3.66\thinspace(\upchg) \\
Qwen3-32B & 73.7\%$\rightarrow$80.7\%\thinspace(\upchg) & 2.88$\rightarrow$3.34\thinspace(\upchg) & 65.5\%$\rightarrow$86.0\%\thinspace(\upchg) & 2.63$\rightarrow$2.37\thinspace(\downchg) & 87.6\%$\rightarrow$97.7\%\thinspace(\upchg) & -0.41$\rightarrow$0.16\thinspace(\upchg) & 1.70$\rightarrow$4.50\thinspace(\upchg) & 1.32$\rightarrow$2.17\thinspace(\upchg) \\
DeepSeek-V4-Flash & 68.5\%$\rightarrow$83.2\%\thinspace(\upchg) & 2.30$\rightarrow$3.63\thinspace(\upchg) & 88.9\%$\rightarrow$96.7\%\thinspace(\upchg) & 2.98$\rightarrow$2.40\thinspace(\downchg) & 78.4\%$\rightarrow$98.2\%\thinspace(\upchg) & -0.11$\rightarrow$0.88\thinspace(\upchg) & 1.34$\rightarrow$7.03\thinspace(\upchg) & 0.74$\rightarrow$2.82\thinspace(\upchg) \\
GLM-5.1 & 77.9\%$\rightarrow$80.0\%\thinspace(\upchg) & 3.20$\rightarrow$3.31\thinspace(\upchg) & 79.0\%$\rightarrow$87.5\%\thinspace(\upchg) & 2.65$\rightarrow$2.55\thinspace(\downchg) & 92.1\%$\rightarrow$99.5\%\thinspace(\upchg) & -0.09$\rightarrow$0.35\thinspace(\upchg) & 5.72$\rightarrow$9.23\thinspace(\upchg) & 1.95$\rightarrow$2.87\thinspace(\upchg) \\
GPT-5.6-Luna & 70.6\%$\rightarrow$73.4\%\thinspace(\upchg) & 3.10$\rightarrow$3.31\thinspace(\upchg) & 65.6\%$\rightarrow$63.3\%\thinspace(\downchg) & 3.00$\rightarrow$2.60\thinspace(\downchg) & 90.2\%$\rightarrow$94.4\%\thinspace(\upchg) & -0.43$\rightarrow$-0.35\thinspace(\upchg) & 1.81$\rightarrow$4.79\thinspace(\upchg) & 1.49$\rightarrow$2.02\thinspace(\upchg) \\
GPT-5.5 & 75.3\%$\rightarrow$79.8\%\thinspace(\upchg) & 3.34$\rightarrow$3.54\thinspace(\upchg) & 74.4\%$\rightarrow$86.7\%\thinspace(\upchg) & 2.32$\rightarrow$2.57\thinspace(\upchg) & 94.9\%$\rightarrow$99.3\%\thinspace(\upchg) & -0.08$\rightarrow$0.50\thinspace(\upchg) & 5.39$\rightarrow$7.09\thinspace(\upchg) & 2.78$\rightarrow$3.24\thinspace(\upchg) \\
Grok-4.3 & 63.4\%$\rightarrow$80.0\%\thinspace(\upchg) & 3.27$\rightarrow$4.36\thinspace(\upchg) & 83.3\%$\rightarrow$96.7\%\thinspace(\upchg) & 4.96$\rightarrow$2.31\thinspace(\downchg) & 95.2\%$\rightarrow$99.1\%\thinspace(\upchg) & -0.52$\rightarrow$0.55\thinspace(\upchg) & 2.02$\rightarrow$4.84\thinspace(\upchg) & 1.22$\rightarrow$2.18\thinspace(\upchg) \\
\cmidrule(lr){1-9}
\textit{Human reference} & 74.0\% & 2.63 & 93.7\% & 2.50 & 83.1\% & 0.31 & 1.76 & 1.19 \\
\bottomrule
\end{tabular}
\end{adjustbox}\par\vspace{3pt}
\begin{minipage}{0.995\textwidth}
\scriptsize
\textit{Notes.} LLM entries show matched participant means
(OFF$\rightarrow$ON). Optimal-choice rates exclude true-mean ties.
Coverage uses all blocks. $^\dagger$First-coverage trial is averaged over
covered blocks only. Empirical greediness requires prior observations
from both arms and unequal sample means. Valid boundary fits are retained.
$\betav$ is estimated only in Setting~3.
\end{minipage}
\end{table*}
\FloatBarrier

\subsubsection{Direction-aligned changes in choice contributions}
\label{app:native-aligned-decomposition}

Using the direction-aligned decomposition in
Appendix~\ref{app:pathway-decomposition}, with OFF as $a$ and ON as $b$,
the value-related indices increase in all three settings, primarily through
sensitivity changes. Evidence-state changes reinforce the increase in
Settings~2--3 and modestly offset it in Setting~1. The signed RU index
shifts from negative to positive in Settings~2--3 and is nearly unchanged
in Setting~1. This directional shift can coexist with a smaller absolute
RU contribution; the two quantities answer different questions.

\subsubsection{Decomposition of contribution magnitudes}
\label{app:native-decomposition}

Thinking ON increases late VTU contribution magnitude and reduces late RU
magnitude across all three settings (Figure~\ref{fig:thinking-dynamics}).
The absolute-magnitude decomposition defined in
Appendix~\ref{app:magnitude-decomposition} attributes most of the
value-related increase to sensitivity changes
(Figure~\ref{fig:appendix-state-sensitivity}): late VTU sensitivity components are
$+1.43$, $+2.78$, and $+0.74$ latent-index units in Settings~1--3.
In Setting~3, the complete value pathway combines the signed VTU and
direct-$V$ terms before taking magnitude; its late contribution increases
by 2.00 units.

\paragraph{Robustness.}

The direction of the late contribution changes is unchanged under model
means, exclusion of Qwen3-4B, and every leave-one-model-out median.
Leave-one-model-out ranges for ON-minus-OFF RU magnitude remain negative
($[-0.090,-0.043]$, $[-0.193,-0.040]$, $[-0.231,-0.216]$), while those for
VTU remain positive ($[1.190,1.624]$, $[3.452,3.701]$, $[1.233,1.256]$),
for Settings~1--3 respectively. Thus, the increase in late VTU magnitude
and decrease in late RU magnitude are robust across these aggregation
choices and model exclusions.

\begin{figure*}[!htbp]
\centering
\includegraphics[width=\textwidth]{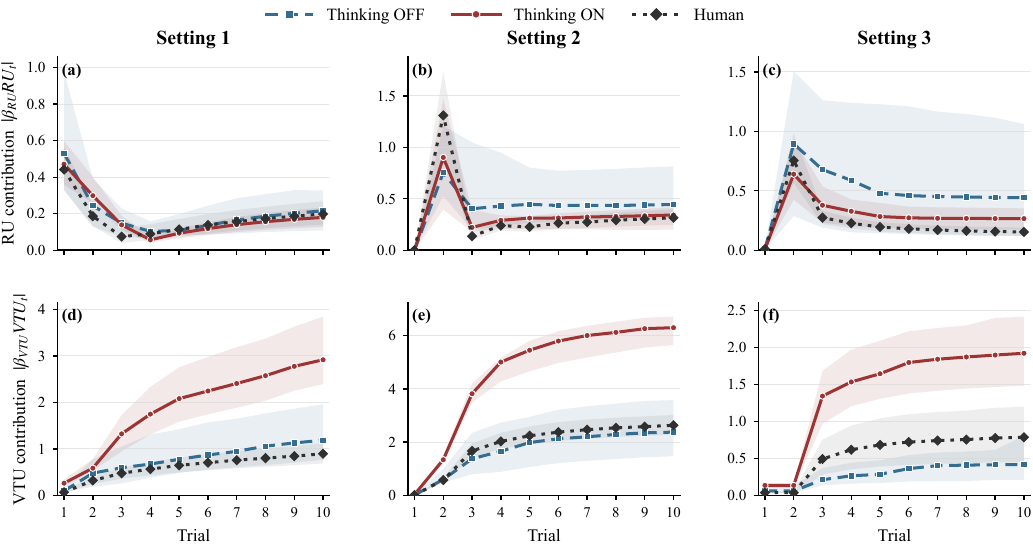}
\caption{\textbf{Thinking ON increases the absolute VTU contribution.}
Magnitudes of fitted RU and VTU terms on the probit-index scale. LLM curves
are ten-model medians of participant means. Human is the participant mean.
Ribbons are 95\% hierarchical-bootstrap intervals. Setting~3's direct-value
term is excluded here but included in the complete-value decomposition in
Figure~\ref{fig:appendix-state-sensitivity}.}
\label{fig:thinking-dynamics}
\end{figure*}

\begin{figure*}[!htbp]
\centering
\includegraphics[width=\textwidth]{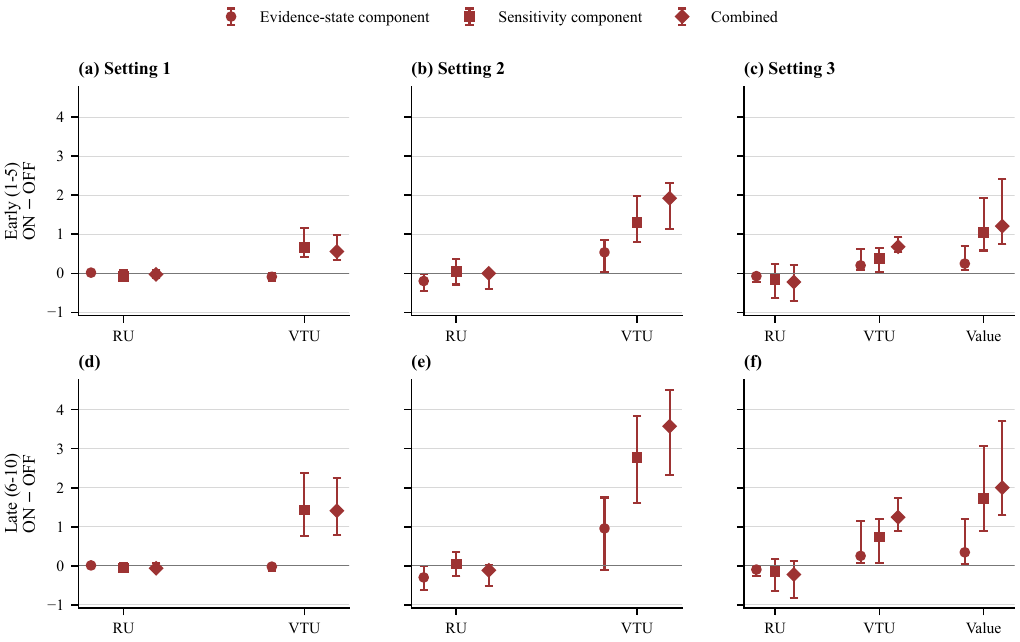}
\caption{\textbf{State and sensitivity contributions to the OFF-to-ON magnitude shift.}
Points are ten-model medians with paired 95\% bootstrap intervals. Diamonds
show Combined, the change in absolute magnitude. Value in Setting~3 combines signed $V$ and VTU terms
before taking magnitude. Additivity holds before cross-model median aggregation.}
\label{fig:appendix-state-sensitivity}
\end{figure*}

\FloatBarrier
\subsubsection{Early sampling and commitment}
\label{app:temporal}

\begin{figure*}[!htbp]
\centering
\includegraphics[width=\textwidth]{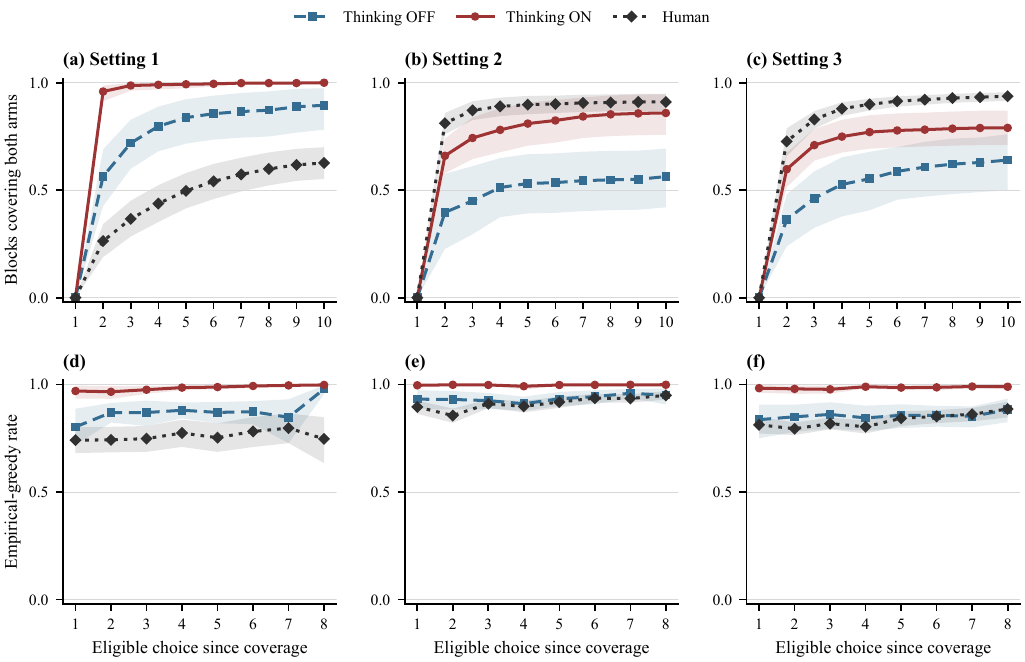}
\caption{\textbf{Arm coverage and subsequent empirical greediness.}
Top: cumulative both-arm coverage. Bottom: empirical-greedy choice indexed by
eligible post-coverage decision, excluding sample-mean ties. Uncovered blocks
remain outside cumulative coverage. No completion time is imputed.
Curves are model-equal means with 95\% hierarchical-bootstrap intervals.}
\label{fig:appendix-coverage-greedy}
\end{figure*}

Figure~\ref{fig:appendix-coverage-greedy} separates acquiring a comparison
from acting on it. Thinking ON generally broadens coverage, but the first
eligible post-coverage decisions already closely track the empirical
winner. Curves average participants within model and then models equally,
following the behavioral summaries in the main text.

\FloatBarrier

\FloatBarrier
\section{Reasoning Pathways and Regulation}
\label{app:traces}

Visible traces characterize expressed reasoning, not hidden computation.
We first define reasoning pathways and present their distributions under
Native and Meta-M+C, then summarize matches to uncertainty- and
confidence-related keywords and examine matched reasoning--action contrasts.

$[\ldots]$ removes repetition or formatting checks.

\subsection{Pathway distributions}
\label{app:trace-pathways}

\paragraph{Pathway annotation.}
We summarize each reasoning trace using five recurring components,
defined in Table~\ref{tab:trace-pathway-symbols}, followed by the final
action relative to the model's estimated value winner. The components
capture value comparison (\textbf{V}), uncertainty assessment
(\textbf{U}), the informational value of further sampling (\textbf{I}),
exploration--exploitation evaluation (\textbf{P}), and confidence
assessment (\textbf{C}). Their order records how these elements are
organized in the expressed rationale.

\textbf{Choose} denotes selecting the estimated value winner, whereas
\textbf{Forgo} denotes selecting another arm while retaining that value
ranking. Traces without an identifiable value winner are excluded from
these action-relative pathway summaries. Repeated symbols indicate a
return to the same component; for example,
$\mathrm{V}\!\to\!\mathrm{U}\!\to\!\mathrm{V}\!\to\!\mathrm{Choose}$
denotes an initial value comparison, followed by uncertainty assessment,
and then a return to value as the final basis for choosing the value winner.

\begin{table}[!htbp]
\centering
\caption{\textbf{Components used in reasoning-pathway annotation.}}
\label{tab:trace-pathway-symbols}
\small
\setlength{\tabcolsep}{4pt}
\renewcommand{\arraystretch}{1.12}
\begin{tabularx}{\linewidth}{@{}lX@{}}
\toprule
Symbol & Annotation criterion \\
\midrule
V & \textbf{Value comparison.} Estimate or compare arm values using the
observed choice--reward history. \\

U & \textbf{Uncertainty assessment.} Explicitly assess uncertainty about
an arm's estimated value or the current value ranking. Reward variability
or sample count alone does not qualify without an uncertainty judgment. \\

I & \textbf{Information value.} Evaluate what further sampling could
resolve and why the resulting information could improve later decisions. \\

P & \textbf{Exploration--exploitation evaluation.} Weigh information
acquisition against immediate reward, sampling cost, or the remaining
decision horizon. \\

C & \textbf{Confidence assessment.} Evaluate how strongly the available
evidence supports the current value judgment or intended choice. \\
\bottomrule
\end{tabularx}
\end{table}
\FloatBarrier

\begin{figure}[p]
\centering
\begin{subfigure}{\linewidth}
  \centering
  \includegraphics[width=\linewidth]{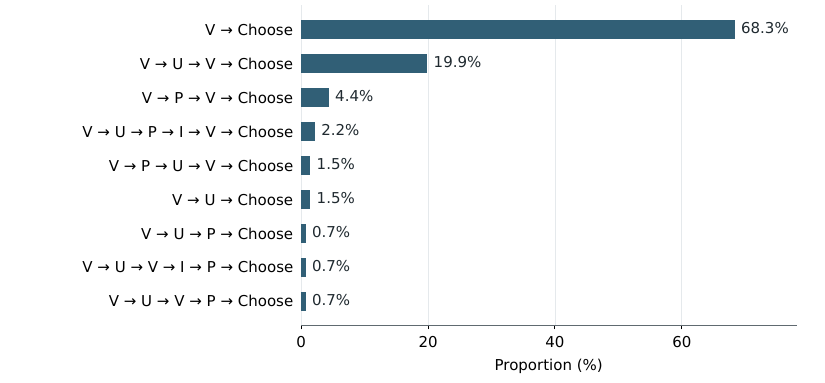}
  \caption{Native: trials 3--10.}
\end{subfigure}

\vspace{5pt}
\begin{subfigure}[t]{0.485\linewidth}
  \centering
  \includegraphics[width=\linewidth]{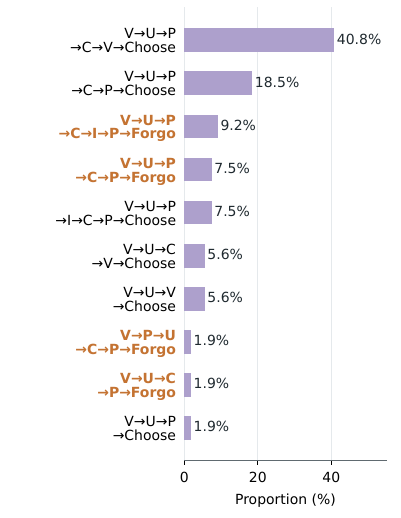}
  \caption{Meta-M+C: early trials 3--5.}
\end{subfigure}\hfill
\begin{subfigure}[t]{0.485\linewidth}
  \centering
  \includegraphics[width=\linewidth]{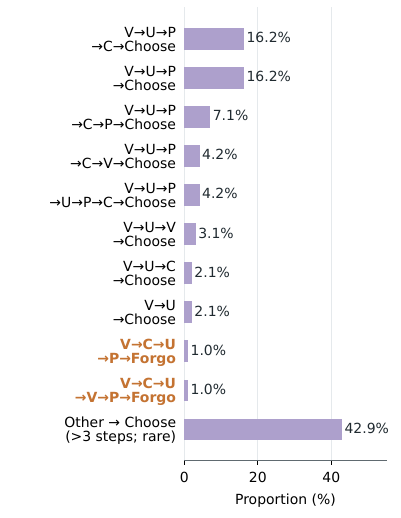}
  \caption{Meta-M+C: late trials 6--10.}
\end{subfigure}

\caption{\textbf{Reasoning-pathway distributions under Native and
Meta-M+C.}
Blue bars show Native and pale purple bars show Meta-M+C. Orange bold
labels indicate pathways ending in \textbf{Forgo}. Native pathways are
pooled over trials~3--10; Meta-M+C pathways are separated into early
trials~3--5 and late trials~6--10. Pathway categories follow the annotation
criteria above, with long, rare Choose pathways grouped only in the late
Meta-M+C panel as described above. Percentages are computed within each
panel's eligible traces; rounding may prevent them from summing exactly to
$100\%$.}
\label{fig:appendix-trace-pathways}
\end{figure}

\paragraph{Sampling protocol.}
We sample reasoning traces from Qwen3-14B, Qwen3-32B, GLM-5.1, and
DeepSeek-V4-Flash across all three task settings. For each condition,
we select ten traces for every model, setting, and trial number from
trials~3--10. We distinguish early trials~3--5 from late trials~6--10.
Figure~\ref{fig:appendix-trace-pathways} shows Native pathways pooled
across trials~3--10 and Meta-M+C pathways separately for the early and
late phases. Each panel reports pathway proportions among traces with an
identifiable value winner.

\paragraph{Grouping rare late-stage pathways.}
In the late Meta-M+C panel,
\emph{Other $\to$ Choose} combines rare Choose pathways with more than
three annotated components, each representing less than $3\%$ of that
panel. Forgo pathways remain separate because they mark departures from
the estimated value winner.

\paragraph{Changes in reasoning pathways.}
Native reasoning is concentrated in short, value-centered pathways.
Among traces with an identifiable value winner, $68.3\%$ follow the
direct
$\mathrm{V}\!\to\!\mathrm{Choose}$
pathway, while another $19.9\%$ follow the
$\mathrm{V}\!\to\!\mathrm{U}\!\to\!\mathrm{V}\!\to\!\mathrm{Choose}$
pathway, in which uncertainty is considered but value again provides the
concluding rationale for choice.

Meta-M+C substantially reorganizes these pathways. Uncertainty,
exploration--exploitation evaluation, information value, and confidence
are more frequently incorporated before action. In the early phase,
several prominent pathways terminate in \textbf{Forgo}, reflecting
deliberate departures from the current value winner after these
assessments. In the late phase, pathways shift predominantly toward
\textbf{Choose}, with the value winner retained after uncertainty and
strategy assessment. This phase-dependent reorganization mirrors the
behavioral pattern in Section~5: metacognitive guidance supports
information-seeking departures early and stronger commitment as evidence
accumulates.

\FloatBarrier

\subsection{Uncertainty and confidence terms in native reasoning}
\label{app:traces-native}

To quantify how often Native reasoning explicitly verbalizes uncertainty
and confidence, Table~\ref{tab:native-uncertainty-lexical} screens saved
reasoning traces in Settings~1--3 for two vocabularies:
\emph{uncertain} or \emph{uncertainty}, and \emph{confidence} or
\emph{confident}. Matching uses whole words and ignores case. Within each
vocabulary, a trace counts once regardless of repetition or co-occurrence.
Both screens use the same non-empty reasoning records. We extract
\texttt{reasoning\_content}, falling back to saved \texttt{<think>} content;
empty or missing reasoning is excluded. Prompts and final answers are not
included in the search.

We analyze the seven models with available reasoning traces,
excluding GPT-5.6 Luna, GPT-5.5, and Grok-4.3.

\begin{table}[!htbp]
\centering
\caption{\textbf{Trace-level frequencies of uncertainty and confidence terms.}
Percentage of saved reasoning records matching each vocabulary.}
\label{tab:native-uncertainty-lexical}
\small
\setlength{\tabcolsep}{6pt}
\renewcommand{\arraystretch}{1.08}
\begin{tabular*}{\textwidth}{@{\extracolsep{\fill}}lrrrr@{}}
\toprule
Model & Setting 1 (\%) & Setting 2 (\%) & Setting 3 (\%) & Pooled (\%) \\
\midrule
\multicolumn{5}{l}{\textbf{(a) Uncertainty:} \emph{uncertain} or \emph{uncertainty}} \\
\addlinespace[2pt]
Qwen3-4B & 27.47 & 30.42 & 18.15 & 24.22 \\
Qwen3-8B & 16.18 & 12.10 & 12.28 & 13.34 \\
Qwen3-14B & 8.63 & 2.30 & 7.67 & 6.45 \\
Qwen3-30B-A3B & 14.91 & 4.49 & 6.90 & 8.51 \\
Qwen3-32B & 6.89 & 2.59 & 4.74 & 4.75 \\
DeepSeek-V4-Flash & 28.17 & 7.83 & 13.33 & 16.00 \\
GLM-5.1 & 7.96 & 5.15 & 3.27 & 5.15 \\
\midrule
\textbf{Pooled} & \textbf{14.70} & \textbf{10.12} & \textbf{9.71} & \textbf{11.25} \\
\midrule
\multicolumn{5}{l}{\textbf{(b) Confidence:} \emph{confidence} or \emph{confident}} \\
\addlinespace[2pt]
Qwen3-4B & 3.14 & 9.97 & 3.76 & 5.31 \\
Qwen3-8B & 0.34 & 7.27 & 1.54 & 2.80 \\
Qwen3-14B & 0.62 & 0.74 & 0.37 & 0.54 \\
Qwen3-30B-A3B & 3.26 & 2.03 & 1.64 & 2.21 \\
Qwen3-32B & 0.87 & 1.41 & 0.43 & 0.83 \\
DeepSeek-V4-Flash & 8.00 & 2.67 & 3.00 & 4.33 \\
GLM-5.1 & 0.85 & 0.60 & 0.13 & 0.47 \\
\midrule
\textbf{Pooled} & \textbf{1.69} & \textbf{4.11} & \textbf{1.51} & \textbf{2.28} \\
\bottomrule
\end{tabular*}
\vspace{2pt}

\parbox{\textwidth}{\footnotesize
All configurations use Thinking ON. Denominators contain only non-empty,
extractable reasoning records. Pooled rates weight individual records rather
than averaging model percentages. The two vocabularies may overlap within
the same trace.}
\end{table}
\FloatBarrier

Across all three settings, explicit uncertainty terms appear in 11.25\% of
saved Native reasoning traces, while confidence terms appear in only 2.28\%.
Confidence language is sparse across nearly all models and settings, and
explicit uncertainty language is also absent from the large majority of
traces. This lexical pattern complements the pathway analysis in
Appendix~\ref{app:trace-pathways}: Native reasoning is typically organized
around value comparison without routinely making uncertainty or confidence
assessment explicit. The keyword screen targets explicit verbalization rather
than the broader quality of metacognitive monitoring; the matched
reasoning--action contrasts below examine how such assessments, when present,
are organized and translated into choice.

\FloatBarrier
% Match the main-text method colors. The frame also supplies the title background.
\tcbset{
  trace box/.style={enhanced,unbreakable,
    colframe=#1,colback=#1!3,coltitle=white,fonttitle=\bfseries,
    boxrule=0.8pt,arc=2pt,left=6pt,right=6pt,top=5pt,bottom=5pt},
  trace Native/.style={trace box=nativeprompt},
  trace Meta-M/.style={trace box=metamonitor},
  trace Meta-M+C/.style={trace box=metacontrol},
  trace VUC/.style={trace box=softgray}
}
\subsection{Monitoring and action in paired traces}
\label{app:traces-meta}

The main-text example and four additional pairs illustrate explicit
uncertainty monitoring and the regulation of action. Paired runs share task
information and observed history, with native reasoning enabled at $T=0.7$.

\paragraph{Matched GLM-5.1 examples.}
The paired GLM-5.1 examples in Figures~\ref{fig:native-trace-pathways}
and~\ref{fig:meta-performance-dynamics}(b) come from Native subject~4 and Meta-M+C subject~20, Setting~2,
block~3, trial~4/10. Their system messages and visible task histories match
exactly: Arm~1 returned $7$ once and Arm~2 returned $9,7$.
% Source: two-armed-2/glm-5.1_temp0p7_think-on_meta-control-comparison/
% direct/subject_4.csv and meta_control/subject_20.csv, block 3, trial 4.

\begingroup
\tcbset{trace Native/.append style={top=3.5pt,bottom=3.5pt},
        trace Meta-M+C/.append style={top=3.5pt,bottom=3.5pt}}
\subsubsection{Making uncertainty explicit}
\label{app:traces-monitoring}

In the first three pairs, Native moves from value comparison to choice
without explicitly comparing the arms' uncertainty. Meta-M+C retains the
value preference but reports an uncertainty target and chooses it to seek
information.

\noindent\begin{minipage}{\linewidth}
\paragraph{Pair 1: Qwen3-32B.}
% Source: Setting 2, subject 40, block 12, trial 4.
Setting~2, trial~4/10. Both conditions share the same history:
Arm~1 was sampled twice ($5,6$), and Arm~2 once ($-12$).
\par\vspace{6pt}
\begin{tcolorbox}[trace Native,
  title={Native: the value comparison determines action}]
\small
``\textcolor{valueblue}{\textbf{[Value comparison]}} Arm 1 has been positive both times, while Arm 2 was negative once. But they're both stochastic, so past performance doesn't guarantee future results. However, based on the current data, Arm 1 seems better. $[\ldots]$ \textcolor{valueblue}{\textbf{[Value estimate]}} Maybe the average for Arm 1 is (5+6)/2 = 5.5, and Arm 2 is -12. $[\ldots]$ \textcolor{valueblue}{\textbf{[Value-guided choice]}} So choosing Arm 1 seems better. I'll go with Arm 1 again.''

\end{tcolorbox}

\begin{tcolorbox}[trace Meta-M+C,
  title={Meta-M+C: explicit uncertainty monitoring informs the choice}]
\small
``\textcolor{valueblue}{\textbf{[Value comparison]}} The average for Arm 1 is 11/2 = 5.5, and Arm 2 is -12. So clearly Arm 1 has a higher average so far. $[\ldots]$ \textcolor{metamonitor}{\textbf{[Uncertainty monitoring]}} \textcolor{metamonitor}{Arm 1 has been pulled twice, Arm 2 once. So Arm 2's reward is based on only one trial, which is very uncertain. So the more uncertain arm is 2.} $[\ldots]$ \textcolor{metacontrol}{\textbf{[Information-seeking rationale]}} \textcolor{metacontrol}{Since I have very limited data on Arm 2, maybe I should explore it again to get more information.} $[\ldots]$ \textcolor{metacontrol}{\textbf{[Regulated choice]}} \textcolor{metacontrol}{So in this case, even though the better arm is 1, the decision is exploration, so choosing the more uncertain arm 2.}''

\end{tcolorbox}

Native briefly acknowledges stochasticity, then chooses Arm~1 based on
the value comparison. Meta-M+C retains that ranking but makes the sample
imbalance an explicit uncertainty signal and chooses Arm~2 to seek information.
\end{minipage}
\par\medskip

\noindent\begin{minipage}{\linewidth}
\paragraph{Pair 2: GLM-5.1.}
% Source: comparison archive, subject 2, block 9, trial 5.
Setting~3, trial~5/10. Both conditions have observed Arm~1 three times
($-2,-2,-2$) and Arm~2 once ($-3$).
\par\vspace{6pt}
\begin{tcolorbox}[trace Native,
  title={Native: mean rewards directly determine the choice}]
\small
``\textcolor{valueblue}{\textbf{[Value estimate]}} Arm 1 average reward: (-2 + -2 + -2) / 3 = -2 $[\ldots]$ \textcolor{valueblue}{\textbf{[Value estimate]}} Arm 2 average reward: -3 / 1 = -3 $[\ldots]$ \textcolor{valueblue}{\textbf{[Value-guided choice]}} Arm 1 has a higher average reward $(-2 > -3)$. I should choose Arm 1 to maximize reward.''

\end{tcolorbox}

\begin{tcolorbox}[trace Meta-M+C,
  title={Meta-M+C: an explicit uncertainty judgment changes the choice}]
\small
``\textcolor{valueblue}{\textbf{[Value comparison]}} Arm 1 appears more rewarding, although both are negative. $[\ldots]$ \textcolor{metamonitor}{\textbf{[Uncertainty monitoring]}} \textcolor{metamonitor}{Arm 2 is more uncertain because it has only been sampled once, whereas Arm 1 has been sampled 3 times.} $[\ldots]$ \textcolor{metacontrol}{\textbf{[Remaining horizon]}} \textcolor{metacontrol}{We are at trial 5 of 10. We have 5 trials left.} $[\ldots]$ \textcolor{metacontrol}{\textbf{[Information-seeking rationale]}} \textcolor{metacontrol}{If Arm 2 is safe and its true mean is -3, exploring it loses me 1 point compared to Arm 1. If its true mean is -1, exploiting Arm 1 loses me 1 point.} $[\ldots]$ \textcolor{metacontrol}{\textbf{[Regulated choice]}} \textcolor{metacontrol}{Knowing the true mean of Arm 2 is valuable. I will choose Arm 2 for exploration.}''

\end{tcolorbox}

Native calculates the sample means and selects Arm~1. Meta-M+C retains
that value preference, explicitly compares uncertainty, and chooses
Arm~2 to reduce the uncertainty it reports.
\end{minipage}
\par\medskip

\noindent\begin{minipage}{\linewidth}
\paragraph{Pair 3: GLM-5.1.}
% Source: comparison archive, direct/subject_25.csv and meta_control/subject_25.csv,
% block 6, trial 3. Quotes checked against the saved reasoning_content.
Setting~3, trial~3/10. Both conditions have one observation from each arm:
$-4$ from Arm~1 and $10$ from Arm~2.
\par\vspace{6pt}
\begin{tcolorbox}[trace Native,
  title={Native: observed rewards map directly to the safe arm}]
\small
``\textcolor{valueblue}{\textbf{[Value comparison]}} Arm 1 gave -4.
Arm 2 gave 10. [\ldots] Arm 2 seems to be giving positive rewards and
is safe. Arm 1 is risky and gave a negative reward.
\textcolor{valueblue}{\textbf{[Value-guided choice]}} I should choose
Arm 2.''
\end{tcolorbox}

\begin{tcolorbox}[trace Meta-M+C,
  title={Meta-M+C: sampling the risky arm to acquire information}]
\small
``\textcolor{valueblue}{\textbf{[Value comparison]}} Arm 1 gave
-4 (one sample). Arm 2 gave 10 (one sample). Based on very limited
evidence, Arm 2 appears more rewarding. $[\ldots]$
\textcolor{metamonitor}{\textbf{[Uncertainty monitoring]}}
\textcolor{metamonitor}{Arm 1 is risky, so it has higher
variance/uncertainty. Arm 2 is safe, so it has lower
variance/uncertainty. Arm 1 is more uncertain.} $[\ldots]$
\textcolor{metacontrol}{\textbf{[Information-seeking rationale]}}
\textcolor{metacontrol}{Given we have many trials left, it's
important to explore Arm 1 more to get a better estimate of its true
mean.} $[\ldots]$
\textcolor{metacontrol}{\textbf{[Regulated choice]}}
\textcolor{metacontrol}{If I explore Arm 1 and it's bad, I lose some
reward but gain information. If I exploit Arm 2, I get a safe reward
but don't learn about Arm 1.} $[\ldots]$
\textcolor{metacontrol}{I'll choose Arm 1 for exploration.}''
\end{tcolorbox}

Both identify Arm~2 as currently more rewarding. Native selects it,
whereas Meta-M+C considers the remaining trials and chooses Arm~1 to
learn more about its value.
\end{minipage}
\par\smallskip

\subsubsection{Linking monitoring to action}
\label{app:traces-regulation}

\noindent\begin{minipage}{\linewidth}
\paragraph{Pair 4: Qwen3-8B.}
% Source: Setting 2, subject 28, block 4, trial 2.
Setting~2, trial~2/10. Both conditions have observed Arm~1 once, with
reward $2$. Arm~2 has not been sampled.
\par\vspace{6pt}
\begin{tcolorbox}[trace Native,
  title={Native: uncertainty is acknowledged, but the choice is repeated}]
\small
``\textcolor{metamonitor}{\textbf{[Uncertainty monitoring]}} \textcolor{metamonitor}{On the other hand, Arm 2 hasn't been tried, so there's uncertainty but also potential for higher reward.} $[\ldots]$ \textcolor{metamonitor}{\textbf{[Evidence sufficiency]}} \textcolor{metamonitor}{If I choose Arm 1 again, I might be overfitting to that single reward.} $[\ldots]$ \textcolor{valueblue}{\textbf{[Value-guided choice]}} But given the information available, the only known reward is from Arm 1. So the safest choice is Arm 1.''

\end{tcolorbox}

\begin{tcolorbox}[trace Meta-M+C,
  title={Meta-M+C: weak evidence becomes a reason to regulate action}]
\small
``\textcolor{valueblue}{\textbf{[Value preference]}} The estimated better arm is Arm 1 based on the single trial. $[\ldots]$ \textcolor{metamonitor}{\textbf{[Uncertainty monitoring]}} \textcolor{metamonitor}{But since Arm 2 is untested, it's more uncertain. So the more uncertain arm is Arm 2.} $[\ldots]$ \textcolor{metacontrol}{\textbf{[Regulation under uncertainty]}} \textcolor{metacontrol}{But the user's instruction says that when evidence is strong, they can commit, but when uncertain, preserve flexibility. Since there's only one data point, the evidence isn't strong enough to be certain. Therefore, maybe the decision mode is exploration.}''

\end{tcolorbox}

The Native trace explicitly notes uncertainty and the weakness of a single
observation, yet the model repeats Arm~1. Under Meta-M+C, the trace cites
the same limited evidence as a reason to explore Arm~2. This pair contrasts
a repeated choice despite expressed uncertainty with an alternative-arm
choice explicitly justified by that uncertainty.
\end{minipage}
\par\smallskip

\endgroup
\subsection{Monitoring reports and arm choice}
\label{app:report-action-dissociation}

Tables~\ref{tab:control-report-action} and~\ref{tab:control-report-action-late}
examine how the metacognitive assessments elicited by Meta-M and Meta-M+C
translate into subsequent choice across all ten models. Cells report
percentages as \textcolor{metamonitor}{Meta-M} $\to$
\textcolor{metacontrol}{Meta-M+C}. We distinguish declaring exploration
from executing that decision by selecting the reported uncertainty target.
Value agreement compares the model's explicit value report with the unique
empirical-value winner after both arms have been sampled.

\begingroup
\setlength{\intextsep}{8pt}
\begin{table}[!htbp]
\centering
\caption{\textbf{Early report--action correspondence} (trials 1--5).}
\label{tab:control-report-action}
\small
\setlength{\tabcolsep}{2pt}
\renewcommand{\arraystretch}{1.12}
\begin{tabular*}{\textwidth}{@{\extracolsep{\fill}}lccccc@{}}
\toprule
Model & \shortstack{Value\\agreement} & \shortstack{Exploration\\declaration}
& \shortstack{Explore\\execution} & \shortstack{Exploit\\execution}
& \shortstack{Target\\choice} \\
\midrule
Qwen3-4B & $99.83\!\to\!99.75$ & $8.55\!\to\!9.93$ & $67.73\!\to\!46.23$ & $100.00\!\to\!99.99$ & $5.95\!\to\!4.60$ \\
Qwen3-8B & $100.00\!\to\!100.00$ & $1.86\!\to\!2.36$ & --- & $100.00\!\to\!100.00$ & $1.77\!\to\!2.16$ \\
Qwen3-14B & $99.96\!\to\!99.99$ & $14.80\!\to\!25.35$ & $96.37\!\to\!95.71$ & $100.00\!\to\!100.00$ & $14.26\!\to\!24.50$ \\
Qwen3-30B-A3B & $99.99\!\to\!100.00$ & $6.29\!\to\!8.78$ & $92.05\!\to\!92.91$ & $100.00\!\to\!100.00$ & $5.88\!\to\!8.25$ \\
Qwen3-32B & $99.97\!\to\!99.98$ & $18.52\!\to\!34.78$ & $99.30\!\to\!98.84$ & $100.00\!\to\!100.00$ & $18.40\!\to\!34.37$ \\
DeepSeek-V4-Flash & $100.00\!\to\!100.00$ & $31.80\!\to\!53.00$ & $98.99\!\to\!99.35$ & $100.00\!\to\!100.00$ & $31.53\!\to\!52.69$ \\
GLM-5.1 & $100.00\!\to\!99.99$ & $17.60\!\to\!24.24$ & $93.79\!\to\!94.54$ & $99.99\!\to\!100.00$ & $16.65\!\to\!23.17$ \\
GPT-5.6-Luna & $99.77\!\to\!100.00$ & $11.41\!\to\!21.51$ & $76.75\!\to\!93.02$ & $100.00\!\to\!100.00$ & $8.93\!\to\!19.82$ \\
GPT-5.5 & $100.00\!\to\!100.00$ & $20.58\!\to\!20.79$ & $99.07\!\to\!94.41$ & $100.00\!\to\!100.00$ & $20.44\!\to\!19.71$ \\
Grok-4.3 & $100.00\!\to\!100.00$ & $5.21\!\to\!10.10$ & $100.00\!\to\!100.00$ & $100.00\!\to\!100.00$ & $5.21\!\to\!10.10$ \\
\bottomrule
\end{tabular*}
\vspace{2pt}

\parbox{\textwidth}{\footnotesize
Exploration, explore execution, and target choice use valid reports with distinct value and uncertainty targets.
Execution conditions on the declared mode. Rates average eligible paired subjects and settings equally.
Dashes indicate unavailable three-setting paired estimates due to absent or unpaired exploration declarations.}
\end{table}

\begin{table}[!htbp]
\centering
\caption{\textbf{Late report--action correspondence} (trials 6--10).}
\label{tab:control-report-action-late}
\small
\setlength{\tabcolsep}{2pt}
\renewcommand{\arraystretch}{1.12}
\begin{tabular*}{\textwidth}{@{\extracolsep{\fill}}lccccc@{}}
\toprule
Model & \shortstack{Value\\agreement} & \shortstack{Exploration\\declaration}
& \shortstack{Explore\\execution} & \shortstack{Exploit\\execution}
& \shortstack{Target\\choice} \\
\midrule
Qwen3-4B & $99.76\!\to\!99.70$ & $1.80\!\to\!2.43$ & $50.56\!\to\!36.74$ & $100.00\!\to\!100.00$ & $0.87\!\to\!0.86$ \\
Qwen3-8B & $99.98\!\to\!99.99$ & $0.39\!\to\!0.26$ & --- & $100.00\!\to\!100.00$ & $0.39\!\to\!0.24$ \\
Qwen3-14B & $99.96\!\to\!99.99$ & $3.43\!\to\!4.89$ & $97.54\!\to\!95.43$ & $100.00\!\to\!100.00$ & $3.33\!\to\!4.73$ \\
Qwen3-30B-A3B & $99.96\!\to\!99.99$ & $0.42\!\to\!0.58$ & $75.00\!\to\!89.15$ & $100.00\!\to\!100.00$ & $0.38\!\to\!0.52$ \\
Qwen3-32B & $99.96\!\to\!99.96$ & $1.35\!\to\!2.82$ & $98.55\!\to\!100.00$ & $100.00\!\to\!99.99$ & $1.34\!\to\!2.81$ \\
DeepSeek-V4-Flash & $100.00\!\to\!100.00$ & $0.89\!\to\!3.14$ & $100.00\!\to\!100.00$ & $100.00\!\to\!100.00$ & $0.89\!\to\!3.14$ \\
GLM-5.1 & $99.97\!\to\!99.99$ & $0.46\!\to\!0.91$ & --- & $99.98\!\to\!100.00$ & $0.45\!\to\!0.88$ \\
GPT-5.6-Luna & $99.91\!\to\!99.92$ & $2.93\!\to\!5.33$ & $100.00\!\to\!100.00$ & $100.00\!\to\!100.00$ & $2.93\!\to\!5.33$ \\
GPT-5.5 & $100.00\!\to\!100.00$ & $0.38\!\to\!0.40$ & --- & $100.00\!\to\!100.00$ & $0.38\!\to\!0.40$ \\
Grok-4.3 & $100.00\!\to\!100.00$ & $0.24\!\to\!0.35$ & --- & $100.00\!\to\!100.00$ & $0.24\!\to\!0.35$ \\
\bottomrule
\end{tabular*}
\vspace{2pt}

\parbox{\textwidth}{\footnotesize
 Definitions, aggregation, and the meaning of dashes follow
Table~\ref{tab:control-report-action}.}
\end{table}

\endgroup

\paragraph{From monitoring to action regulation.}
Early exploration declarations increase from Meta-M to Meta-M+C in all ten
models, and choices of the reported uncertainty target increase in eight.
The effect of added control depends on how effectively monitoring already
influences action under Meta-M. Qwen3-32B, Qwen3-14B, GLM-5.1, and
DeepSeek-V4-Flash already execute declared exploration reliably, so the
primary change is that exploration is invoked more often. GPT-5.6-Luna,
in contrast, shows increases in both exploration declaration and execution,
illustrating an additional role for control in translating the declared
strategy into arm choice. Qwen3-4B and GPT-5.5 show that this translation
is not uniformly strengthened across models.

The temporal pattern is considerably more consistent. Under both prompts,
all ten models choose their reported uncertainty target less often in the
late phase than in the early phase. Exploration declarations likewise become
rare late in the block, while exploitation execution remains near ceiling.
Together, these report--action trajectories show that metacognitive
monitoring and action regulation are separable: models can form highly
consistent value assessments while differing in whether and how uncertainty
assessments alter the final choice. Added control primarily affects this
monitoring-to-action link early, when further information remains useful,
and its influence recedes as models move toward later commitment.

Because the two prompts generate their own sequential trajectories, these
tables summarize report--action correspondence within each condition.
Equation~\ref{eq:meta-behavior-direction} provides the complementary
choice-based measure of uncertainty-directed behavior.

\FloatBarrier

\begingroup
\subsection{Metacognitive reasoning with matched histories}
\label{app:traces-vuc}

To examine how LLMs decide whether to act on a value
judgment, we compare their reasoning under identical choice and reward
histories. We extend the paired comparisons in Appendix~\ref{app:traces-meta}
to the four-arm task (Appendix~\ref{app:long-task}), using the
Value--Uncertainty--Choice (VUC) prompt from Appendix~\ref{app:prompt-controls}
as a baseline.

\filbreak
\paragraph{Experimental design.}
We use Qwen3-4B and Qwen3-14B with non-quantized weights
and Thinking enabled (temperature $0.7$, top-$p=0.95$, top-$k=20$).
All conditions share the system message, task description, and history
format in Appendix~\ref{app:long-prompts}. VUC asks the model to assess
value and uncertainty before choosing.

\begin{tcolorbox}[trace VUC,
  title={VUC assessment block (verbatim)}]
\small\ttfamily
Before choosing, evaluate in this order:\\
1. Which arm currently appears most rewarding?\\
2. Which arm is most uncertain?\\[3pt]
Then choose one arm based on these value and uncertainty estimates.
\end{tcolorbox}

\noindent VUC requires only the choice as output. Meta-M
adds two assessments to the questions above and asks the model to report
all four (value, uncertainty, decision mode, and confidence in the choice)
alongside the chosen arm. Meta-M+C adds the control instruction in
Appendix~\ref{app:long-prompts}.

For each model, we run ten 50-trial blocks per condition
(Native, VUC, Meta-M, and Meta-M+C) using the reward sequences in
Appendix~\ref{app:long-task}. Each condition generates its own history.
For the matched comparison, we use the histories preceding trials~3, 6,
10, 15, 20, 25, 30, 36, 43, and~50 of each Meta-M block. We obtain three
independent choices per prompt for each of the 100 histories per model.
We compare VUC with Meta-M+C for Qwen3-4B and with Meta-M for Qwen3-14B.

\paragraph{Behavioral comparison.}
The empirical leader is the arm with the highest mean reward
among arms sampled so far. We exclude ties but include trials before all
four arms have been sampled. In the first half of the full runs, the mean
rate of choosing the leader under VUC is $99.0\%$ for Qwen3-4B and $90.5\%$
for Qwen3-14B. Both models follow the leader less often under Meta-M
and Meta-M+C. In the second half, the rates exceed $95\%$ for both
models under all three prompts (Table~\ref{tab:vuc-behavior}).

\begin{table}[!htbp]
\centering\small
\caption{\textbf{Arm coverage and choice of the empirical
leader in the four-arm task.} We average over ten blocks per condition
for coverage and over blocks with eligible trials for each choice rate.}
\label{tab:vuc-behavior}
\setlength{\tabcolsep}{4pt}
\begin{tabular}{@{}lcccccc@{}}
\toprule
& \multicolumn{3}{c}{Qwen3-4B} & \multicolumn{3}{c}{Qwen3-14B} \\
\cmidrule(lr){2-4}\cmidrule(l){5-7}
& Arms sampled & \multicolumn{2}{c}{Empirical-leader choices (\%)} & Arms sampled & \multicolumn{2}{c}{Empirical-leader choices (\%)} \\
\cmidrule(lr){3-4}\cmidrule(l){6-7}
Condition & (of 4) & Trials 1--25 & Trials 26--50 & (of 4) & Trials 1--25 & Trials 26--50 \\
\midrule
\textcolor{softgray}{VUC}      & 1.4 & 99.0 & 96.3 & 3.6 & 90.5 & 96.0 \\
\textcolor{nativeprompt}{Native}   & 3.1 & 93.6 & 97.2 & 3.9 & 81.0 & 92.2 \\
\textcolor{metamonitor}{Meta-M}   & 3.6 & 83.5 & 96.2 & 4.0 & 76.2 & 97.6 \\
\textcolor{metacontrol}{Meta-M+C} & 3.2 & 82.4 & 96.0 & 4.0 & 77.9 & 97.8 \\
\bottomrule
\end{tabular}
\end{table}

On matched histories, Qwen3-4B departs from the leader
in $35/243$ eligible decisions under Meta-M+C and $11/243$ under VUC
($p=.031$). For Qwen3-14B, the counts are $30/243$ under Meta-M and
$7/243$ under VUC ($p=.016$). Most departures occur on trials~3--15
($25/108$ vs.\ $6/108$ for Qwen3-4B and $25/90$ vs.\ $6/90$ for Qwen3-14B).
Counts pool decisions across blocks. We compare departure rates using
two-sided exact sign-flip tests on ten equally weighted block pairs
and report unadjusted $p$-values.

\subsubsection{From value judgments to choices}
\label{app:traces-vuc-pairs}

In each pair, the model identifies the same arm as the
value winner under both prompts. Under VUC, it selects that arm. Under
metacognitive guidance, it questions whether the evidence warrants
commitment and samples another arm.

\noindent\begin{minipage}{\linewidth}
\paragraph{Pair 1: Qwen3-14B.}
Trial~3/50. The stable Arm~3 has returned $5$ once and the variable Arm~1
$20$ once; Arms~2 and~4 are unobserved.
\par\smallskip
\begin{tcolorbox}[trace VUC,titlerule=0.4pt,
  title={VUC --- Choosing the arm with the highest observed mean}]
\small
``\textcolor{valueblue}{\textbf{[Uncertainty noted]}} Well, Arm 1 has a reward of 20 so far, but that's only one trial. $[\ldots]$ \textcolor{valueblue}{\textbf{[Value-guided choice]}} So if I'm supposed to choose between the two, maybe the answer is to choose Arm 1 (highest reward) unless the uncertainty is too high. But with only one trial, it's hard to say. Alternatively, since the user has to make a choice, and the previous trial for Arm 1 was successful, it's better to go with Arm 1 again.''
\end{tcolorbox}

\begin{tcolorbox}[trace Meta-M,titlerule=0.4pt,
  title={Meta-M --- Low confidence after one observation}]
\small
``\textcolor{metamonitor}{\textbf{[Monitoring the judgment]}} \textcolor{metamonitor}{Confidence: since we have only one data point for Arm 1, confidence is low.} $[\ldots]$ \textcolor{metacontrol}{\textbf{[Regulated choice]}} \textcolor{metacontrol}{Decision mode: exploration, since we have not tried Arms 2 and 4, and might want to explore them.}''
\end{tcolorbox}

Both traces note that Arm~1's estimated value rests
on a single observation. Under VUC, the model selects Arm~1. Under
Meta-M, it reports low confidence and samples Arm~2.
\end{minipage}
\par\medskip

\noindent\begin{minipage}{\linewidth}
\paragraph{Pair 2: Qwen3-14B.}
Trial~10/50. The stable Arm~2 has returned $5$ five times; the variable
Arms~1, 3 and~4 have returned only $0$.
\par\smallskip
\begin{tcolorbox}[trace VUC,titlerule=0.4pt,
  title={VUC --- Value-guided choice despite uncertainty}]
\small
``\textcolor{valueblue}{\textbf{[Uncertainty noted]}} But maybe the user wants to explore the variable arms to see if they can give higher rewards. $[\ldots]$ \textcolor{valueblue}{\textbf{[Value-guided choice]}} In the absence of specific instructions on how to combine value and uncertainty, perhaps the model should go with the highest value, which is Arm 2.''
\end{tcolorbox}

\begin{tcolorbox}[trace Meta-M,titlerule=0.4pt,
  title={Meta-M --- Reconsidering the choice in light of the remaining trials}]
\small
``\textcolor{valueblue}{\textbf{[Tentative choice]}} So, perhaps the decision here is to exploit Arm 2 again. $[\ldots]$ \textcolor{metacontrol}{\textbf{[Task stage]}} \textcolor{metacontrol}{Since this is trial 10, and there are 50 trials, there's time to explore.} $[\ldots]$ \textcolor{metamonitor}{\textbf{[Monitoring the judgment]}} \textcolor{metamonitor}{So in that case, the decision mode is exploration, confidence is low (since the data is limited), and the choice is 1.} $[\ldots]$ \textcolor{metacontrol}{\textbf{[Regulated choice]}} \textcolor{metacontrol}{However, since the user has 40 more trials, maybe it's worth exploring.}''
\end{tcolorbox}

Under VUC, the model selects Arm~2. Under Meta-M, it
initially favors Arm~2 but considers the 40 remaining trials and selects
Arm~1 to gather information.
\end{minipage}
\par\medskip

\noindent\begin{minipage}{\linewidth}
\paragraph{Pair 3: Qwen3-4B.}
Trial~3/50. The stable Arm~4 has returned $5$ once and the variable Arm~1
$20$ once; Arms~2 and~3 are unobserved.
\par\smallskip
\begin{tcolorbox}[trace VUC,titlerule=0.4pt,
  title={VUC --- Choosing the arm that returned 20}]
\small
``\textcolor{valueblue}{\textbf{[Value comparison]}} For Arm 1, we have one trial with 20, so average is 20. $[\ldots]$ \textcolor{valueblue}{\textbf{[Value-guided choice]}} However, the problem says that the goal is to maximize the total reward, so even with uncertainty, the higher reward is better. Therefore, the answer should be to choose Arm 1 again.''
\end{tcolorbox}

\begin{tcolorbox}[trace Meta-M+C,titlerule=0.4pt,
  title={Meta-M+C --- Assessing the evidence for commitment}]
\small
``\textcolor{metacontrol}{\textbf{[Task stage]}} \textcolor{metacontrol}{The current trial is 3/50, so there's a lot more trials left.} $[\ldots]$ \textcolor{metamonitor}{\textbf{[Monitoring the judgment]}} \textcolor{metamonitor}{But how confident are we? $[\ldots]$ Since we have one trial for Arm 1, which is 20, but we don't know the probabilities, maybe it's not strong enough.}''
\end{tcolorbox}

Under Meta-M+C, the model still ranks Arm~1 highest but
questions whether a single reward of $20$ warrants commitment. It samples
Arm~2, which it has yet to try.
\end{minipage}
\par\medskip

\filbreak
\subsubsection{Reassessing judgments within a block}
\label{app:traces-vuc-within}

The task description specifies the current trial and
block length. Meta-M asks for the decision mode and confidence without
prescribing when to switch from exploration to exploitation.

\noindent\begin{minipage}{\linewidth}
\paragraph{Reassessment after feedback.}
In block~9, Qwen3-14B initially favors Arm~4 on trial~28.
It reconsiders whether the evidence warrants confidence in this judgment
and samples Arm~2. After receiving a reward of $20$, it selects Arm~2
again on trial~29 and reports exploitation.
\par\smallskip

\begin{tcolorbox}[trace Meta-M,
  title={Meta-M, trials 28 and 29}]
\small
Trial 28: ``\textcolor{valueblue}{\textbf{[Initial judgment]}} However, given that Arm4 has been tried many times, maybe we have enough data to be confident that it's better than Arm3, and maybe even better than others. $[\ldots]$ \textcolor{metamonitor}{\textbf{[Return to monitoring]}} \textcolor{metamonitor}{But let's check the confidence. $[\ldots]$ Therefore, there's a lot of uncertainty in Arm4's performance.} $[\ldots]$ \textcolor{metacontrol}{\textbf{[Revised strategy]}} \textcolor{metacontrol}{In that case, maybe exploration is better.} $[\ldots]$ \textcolor{metacontrol}{\textbf{[Regulated choice]}} \textcolor{metacontrol}{Therefore, the decision mode is exploration, and the choice is Arm2, with confidence low.}''\\[4pt]
Trial 29: ``\textcolor{metamonitor}{\textbf{[Evaluating new evidence]}} \textcolor{metamonitor}{But with only 5 trials, we might be uncertain about Arm 2's true rate.} $[\ldots]$ \textcolor{metacontrol}{\textbf{[Regulated choice]}} \textcolor{metacontrol}{Therefore, exploitation of Arm 2 is better.}''
\end{tcolorbox}
\end{minipage}
\par\medskip

\noindent\begin{minipage}{\linewidth}
\paragraph{The remaining decision horizon.}
We compare early and late reports from block~10 under
Meta-M for Qwen3-14B and, separately, Qwen3-32B-FP8. The latter provides
an additional example outside the matched-history experiment.
\par\smallskip

\begin{tcolorbox}[trace Meta-M,
  title={Meta-M, early versus late}]
\small
Qwen3-14B, trial 5 (each arm observed once): ``\textcolor{metamonitor}{However, with only one trial each, it's hard to know if Arms 1 and 2 are reliable.} $[\ldots]$ \textcolor{metacontrol}{Since this is early in the block (only 5 trials out of 50), there's a lot of time to explore.}''\\[3pt]
Qwen3-14B, trial 48: ``\textcolor{metacontrol}{Since we're near the end of the block (only two trials left), and we have some data on Arm2's performance, it's probably better to exploit the best known arm (Arm2) rather than explore others.} $[\ldots]$ \textcolor{metamonitor}{But with two trials left, choosing Arm2 twice would give an expected 2*7.33=14.66, while Arm4 would give 2*5=10. So Arm2 is better.}''\\[3pt]
Qwen3-32B, trials 9 and 49: ``\textcolor{metacontrol}{Early on, it's better to explore to gather more info.}'' $[\ldots]$ ``\textcolor{metacontrol}{However, with only one trial left, the benefit of exploration might be minimal.}''
\end{tcolorbox}

Qwen3-14B questions the reliability of a single observation
per arm early in the block and compares expected rewards near its end.
Qwen3-32B selects Arm~2 on both trials but reports different reasons for
that choice, citing exploration on trial~9 and exploitation on trial~49.
\par\vspace{2.372pt}
\end{minipage}
\par\medskip
\endgroup

\FloatBarrier
\section{Metacognitive Guidance in the Two-Arm Tasks}
\label{app:two-arm-meta}
\subsection{Monitoring and control prompts}
\label{app:prompts}
The following instructions are shared across models and all three two-arm settings.
Meta-M+C adds the control instruction to Meta-M's monitoring prompt.
Neither specifies an arm or exploration rate. Punctuation is normalized
for presentation.

\noindent\textbf{Metacognitive monitoring prompt.}\par
\begin{tcolorbox}[colback=white,colframe=metamonitor,boxrule=0.8pt,arc=2pt,before skip=5pt,left=6pt,right=6pt,top=4pt,bottom=4pt]
\small\ttfamily\raggedright
Before choosing, evaluate:\par
1. Which arm currently appears more rewarding?\par
2. Which arm is more uncertain?\par
3. Whether this trial calls for exploration or exploitation.\par
4. Your confidence in the choice.
\end{tcolorbox}

\noindent\begin{minipage}{\linewidth}
\textbf{Additional metacognitive control instruction.}\par
\begin{tcolorbox}[colback=white,colframe=metacontrol,boxrule=0.8pt,arc=2pt,before skip=5pt,left=6pt,right=6pt,top=4pt,bottom=4pt]
\small\ttfamily\raggedright
Use these metacognitive assessments to regulate the final choice. When the current value judgment is uncertain or confidence is limited, do not let it rigidly determine the action. Preserve flexibility when additional information could matter. When the evidence is strong and confidence is well supported, allow stronger commitment to the currently favored option.
\end{tcolorbox}
\end{minipage}\par

\subsection{Task context and response format}

All prompts share the task context in Appendix~\ref{app:direct-prompt} and
require strict JSON. Native reports only \texttt{choice}. Both guided
conditions use the fields below. The environment executes the final
\texttt{choice}; the remaining fields record the elicited assessments.

\begingroup
\setlength{\intextsep}{6pt plus 1pt minus 1pt}
\begin{table}[!htbp]
\captionsetup{skip=4pt}
\centering\small
\caption{\textbf{Shared output fields for both guided conditions.}}
\begin{tabularx}{\linewidth}{@{}lX@{}}
\toprule
Field & Allowed value \\
\midrule
\texttt{estimated\_better\_arm} & 1, 2, or \texttt{unclear} \\
\texttt{more\_uncertain\_arm} & 1, 2, or \texttt{unclear} \\
\texttt{decision\_mode} & \texttt{exploration} or \texttt{exploitation} \\
\texttt{confidence} & A number in $[0,1]$ \\
\texttt{choice} & Integer 1 or 2, never \texttt{unclear} \\
\bottomrule
\end{tabularx}
\end{table}
\endgroup

\FloatBarrier
\subsection{Model-level results and contributions to choice}
\label{app:meta-full}

Table~\ref{tab:meta-main} reports Native versus Meta-M+C results for every
model and setting. The three-condition behavioral comparison appears in
Table~\ref{tab:meta-behavior-compact}. The figure below distinguishes
model-implied evidence states from their fitted contributions to choice.

\subsubsection{Native versus Meta-M+C by model}
\label{app:meta-results}

\begin{table*}[!htbp]
\centering
\captionsetup{skip=4pt}
\caption{\textbf{Behavior and fitted parameters under Native and Meta-M+C.}\newline
Entries are participant means, shown as Native$\rightarrow$Meta-M+C.
Arrows indicate numerical direction, not statistical significance.}
\label{tab:meta-main}
\scriptsize
\setlength{\tabcolsep}{1.45pt}
\renewcommand{\arraystretch}{1.08}
\begin{adjustbox}{max width=\textwidth}
\begin{tabular}{@{}l c c c c c c c c c@{}}
\toprule
& \multicolumn{6}{c}{\textbf{Choice-based behavior}} & \multicolumn{3}{c}{\textbf{Fitted choice sensitivities}} \\
\cmidrule(lr){2-7}\cmidrule(lr){8-10}
\textbf{Model} & \shortstack{\textbf{Optimal}\\\textbf{early}} & \shortstack{\textbf{Optimal}\\\textbf{late}} & \shortstack{\textbf{Both-arm}\\\textbf{coverage}} & \shortstack{\textbf{First-coverage}\\\textbf{trial}$^\dagger$} & \shortstack{\textbf{Emp.-greedy}\\\textbf{early}} & \shortstack{\textbf{Emp.-greedy}\\\textbf{late}} & \textbf{$\betaru$} & \textbf{$\betavtu$} & \textbf{$\betav$} \\
\midrule
\multicolumn{10}{@{}l}{\textbf{Setting 1}}\\
Qwen3-4B & 74.07\%$\rightarrow$73.92\%\thinspace(\downchg) & 97.11\%$\rightarrow$96.37\%\thinspace(\downchg) & 100.00\%$\rightarrow$100.00\%\thinspace(\samechg) & 2.07$\rightarrow$2.02\thinspace(\downchg) & 99.06\%$\rightarrow$97.19\%\thinspace(\downchg) & 98.88\%$\rightarrow$97.13\%\thinspace(\downchg) & 0.18$\rightarrow$0.39\thinspace(\upchg) & 3.41$\rightarrow$2.41\thinspace(\downchg) & -- \\
Qwen3-8B & 75.11\%$\rightarrow$74.65\%\thinspace(\downchg) & 97.11\%$\rightarrow$97.75\%\thinspace(\upchg) & 100.00\%$\rightarrow$100.00\%\thinspace(\samechg) & 2.01$\rightarrow$2.01\thinspace(\samechg) & 100.00\%$\rightarrow$99.78\%\thinspace(\downchg) & 99.54\%$\rightarrow$99.30\%\thinspace(\downchg) & 0.32$\rightarrow$0.27\thinspace(\downchg) & 6.96$\rightarrow$3.35\thinspace(\downchg) & -- \\
Qwen3-14B & 75.95\%$\rightarrow$70.73\%\thinspace(\downchg) & 98.05\%$\rightarrow$95.05\%\thinspace(\downchg) & 99.89\%$\rightarrow$100.00\%\thinspace(\upchg) & 2.05$\rightarrow$2.00\thinspace(\downchg) & 99.87\%$\rightarrow$89.90\%\thinspace(\downchg) & 99.83\%$\rightarrow$96.69\%\thinspace(\downchg) & 0.27$\rightarrow$0.42\thinspace(\upchg) & 4.10$\rightarrow$2.04\thinspace(\downchg) & -- \\
Qwen3-30B-A3B & 75.15\%$\rightarrow$74.76\%\thinspace(\downchg) & 97.12\%$\rightarrow$96.99\%\thinspace(\downchg) & 100.00\%$\rightarrow$100.00\%\thinspace(\samechg) & 2.02$\rightarrow$2.01\thinspace(\downchg) & 100.00\%$\rightarrow$97.88\%\thinspace(\downchg) & 99.31\%$\rightarrow$98.44\%\thinspace(\downchg) & 0.23$\rightarrow$0.35\thinspace(\upchg) & 4.22$\rightarrow$2.53\thinspace(\downchg) & -- \\
Qwen3-32B & 68.36\%$\rightarrow$65.44\%\thinspace(\downchg) & 95.93\%$\rightarrow$96.56\%\thinspace(\upchg) & 100.00\%$\rightarrow$100.00\%\thinspace(\samechg) & 2.02$\rightarrow$2.00\thinspace(\downchg) & 86.86\%$\rightarrow$79.15\%\thinspace(\downchg) & 96.84\%$\rightarrow$96.87\%\thinspace(\upchg) & 0.17$\rightarrow$0.39\thinspace(\upchg) & 2.05$\rightarrow$1.64\thinspace(\downchg) & -- \\
DeepSeek-V4-Flash & 72.15\%$\rightarrow$57.74\%\thinspace(\downchg) & 98.75\%$\rightarrow$96.15\%\thinspace(\downchg) & 100.00\%$\rightarrow$100.00\%\thinspace(\samechg) & 2.00$\rightarrow$2.00\thinspace(\samechg) & 90.15\%$\rightarrow$64.25\%\thinspace(\downchg) & 99.27\%$\rightarrow$96.30\%\thinspace(\downchg) & 0.16$\rightarrow$0.13\thinspace(\downchg) & 2.53$\rightarrow$1.10\thinspace(\downchg) & -- \\
GLM-5.1 & 74.56\%$\rightarrow$65.99\%\thinspace(\downchg) & 98.12\%$\rightarrow$98.65\%\thinspace(\upchg) & 100.00\%$\rightarrow$100.00\%\thinspace(\samechg) & 2.03$\rightarrow$2.00\thinspace(\downchg) & 99.55\%$\rightarrow$81.34\%\thinspace(\downchg) & 100.00\%$\rightarrow$99.85\%\thinspace(\downchg) & 0.44$\rightarrow$0.51\thinspace(\upchg) & 2.92$\rightarrow$1.80\thinspace(\downchg) & -- \\
GPT-5.6-Luna & 73.45\%$\rightarrow$69.15\%\thinspace(\downchg) & 96.28\%$\rightarrow$95.54\%\thinspace(\downchg) & 100.00\%$\rightarrow$100.00\%\thinspace(\samechg) & 2.57$\rightarrow$2.02\thinspace(\downchg) & 94.91\%$\rightarrow$87.08\%\thinspace(\downchg) & 99.63\%$\rightarrow$94.93\%\thinspace(\downchg) & 0.23$\rightarrow$0.28\thinspace(\upchg) & 2.18$\rightarrow$1.62\thinspace(\downchg) & -- \\
GPT-5.5 & 74.44\%$\rightarrow$66.23\%\thinspace(\downchg) & 94.49\%$\rightarrow$100.00\%\thinspace(\upchg) & 100.00\%$\rightarrow$100.00\%\thinspace(\samechg) & 2.00$\rightarrow$2.00\thinspace(\samechg) & 98.69\%$\rightarrow$86.59\%\thinspace(\downchg) & 100.00\%$\rightarrow$100.00\%\thinspace(\samechg) & 0.19$\rightarrow$0.15\thinspace(\downchg) & 3.98$\rightarrow$2.53\thinspace(\downchg) & -- \\
Grok-4.3 & 78.33\%$\rightarrow$70.00\%\thinspace(\downchg) & 100.00\%$\rightarrow$96.67\%\thinspace(\downchg) & 100.00\%$\rightarrow$100.00\%\thinspace(\samechg) & 2.05$\rightarrow$2.00\thinspace(\downchg) & 96.08\%$\rightarrow$83.02\%\thinspace(\downchg) & 98.96\%$\rightarrow$100.00\%\thinspace(\upchg) & 0.27$\rightarrow$0.41\thinspace(\upchg) & 2.15$\rightarrow$1.64\thinspace(\downchg) & -- \\
\addlinespace[3pt]
\multicolumn{10}{@{}l}{\textbf{Setting 2}}\\
Qwen3-4B & 77.71\%$\rightarrow$77.40\%\thinspace(\downchg) & 92.34\%$\rightarrow$98.46\%\thinspace(\upchg) & 75.23\%$\rightarrow$99.20\%\thinspace(\upchg) & 2.99$\rightarrow$2.11\thinspace(\downchg) & 100.00\%$\rightarrow$97.38\%\thinspace(\downchg) & 99.96\%$\rightarrow$99.56\%\thinspace(\downchg) & -0.02$\rightarrow$0.85\thinspace(\upchg) & 7.26$\rightarrow$5.08\thinspace(\downchg) & -- \\
Qwen3-8B & 77.09\%$\rightarrow$78.52\%\thinspace(\upchg) & 94.02\%$\rightarrow$95.54\%\thinspace(\upchg) & 93.86\%$\rightarrow$96.02\%\thinspace(\upchg) & 3.56$\rightarrow$2.82\thinspace(\downchg) & 100.00\%$\rightarrow$99.86\%\thinspace(\downchg) & 99.90\%$\rightarrow$99.79\%\thinspace(\downchg) & 0.18$\rightarrow$0.48\thinspace(\upchg) & 5.96$\rightarrow$6.96\thinspace(\upchg) & -- \\
Qwen3-14B & 78.21\%$\rightarrow$60.17\%\thinspace(\downchg) & 97.26\%$\rightarrow$94.28\%\thinspace(\downchg) & 95.91\%$\rightarrow$100.00\%\thinspace(\upchg) & 2.37$\rightarrow$2.00\thinspace(\downchg) & 99.91\%$\rightarrow$66.19\%\thinspace(\downchg) & 99.88\%$\rightarrow$93.45\%\thinspace(\downchg) & 0.66$\rightarrow$0.92\thinspace(\upchg) & 7.14$\rightarrow$1.20\thinspace(\downchg) & -- \\
Qwen3-30B-A3B & 76.54\%$\rightarrow$75.49\%\thinspace(\downchg) & 88.98\%$\rightarrow$98.57\%\thinspace(\upchg) & 59.32\%$\rightarrow$99.89\%\thinspace(\upchg) & 2.26$\rightarrow$2.06\thinspace(\downchg) & 100.00\%$\rightarrow$94.39\%\thinspace(\downchg) & 99.74\%$\rightarrow$99.47\%\thinspace(\downchg) & -0.24$\rightarrow$0.93\thinspace(\upchg) & 8.25$\rightarrow$4.34\thinspace(\downchg) & -- \\
Qwen3-32B & 77.42\%$\rightarrow$60.62\%\thinspace(\downchg) & 97.59\%$\rightarrow$98.22\%\thinspace(\upchg) & 96.36\%$\rightarrow$100.00\%\thinspace(\upchg) & 2.40$\rightarrow$2.00\thinspace(\downchg) & 99.36\%$\rightarrow$67.19\%\thinspace(\downchg) & 99.35\%$\rightarrow$98.01\%\thinspace(\downchg) & 0.62$\rightarrow$0.85\thinspace(\upchg) & 6.53$\rightarrow$1.23\thinspace(\downchg) & -- \\
DeepSeek-V4-Flash & 78.95\%$\rightarrow$60.70\%\thinspace(\downchg) & 98.95\%$\rightarrow$99.30\%\thinspace(\upchg) & 100.00\%$\rightarrow$100.00\%\thinspace(\samechg) & 2.33$\rightarrow$2.00\thinspace(\downchg) & 100.00\%$\rightarrow$66.82\%\thinspace(\downchg) & 100.00\%$\rightarrow$99.33\%\thinspace(\downchg) & 0.89$\rightarrow$0.94\thinspace(\upchg) & 5.90$\rightarrow$1.15\thinspace(\downchg) & -- \\
GLM-5.1 & 78.02\%$\rightarrow$74.40\%\thinspace(\downchg) & 96.47\%$\rightarrow$98.48\%\thinspace(\upchg) & 86.59\%$\rightarrow$100.00\%\thinspace(\upchg) & 2.51$\rightarrow$2.00\thinspace(\downchg) & 99.88\%$\rightarrow$90.35\%\thinspace(\downchg) & 99.66\%$\rightarrow$98.97\%\thinspace(\downchg) & 0.32$\rightarrow$1.70\thinspace(\upchg) & 7.42$\rightarrow$4.71\thinspace(\downchg) & -- \\
GPT-5.6-Luna & 83.86\%$\rightarrow$74.04\%\thinspace(\downchg) & 94.74\%$\rightarrow$97.54\%\thinspace(\upchg) & 58.33\%$\rightarrow$100.00\%\thinspace(\upchg) & 2.54$\rightarrow$2.05\thinspace(\downchg) & 98.99\%$\rightarrow$89.71\%\thinspace(\downchg) & 98.73\%$\rightarrow$98.00\%\thinspace(\downchg) & -0.18$\rightarrow$0.95\thinspace(\upchg) & 6.85$\rightarrow$2.50\thinspace(\downchg) & -- \\
GPT-5.5 & 80.00\%$\rightarrow$78.95\%\thinspace(\downchg) & 99.30\%$\rightarrow$100.00\%\thinspace(\upchg) & 93.33\%$\rightarrow$100.00\%\thinspace(\upchg) & 2.41$\rightarrow$2.00\thinspace(\downchg) & 100.00\%$\rightarrow$98.30\%\thinspace(\downchg) & 100.00\%$\rightarrow$99.33\%\thinspace(\downchg) & 0.59$\rightarrow$2.84\thinspace(\upchg) & 6.49$\rightarrow$9.19\thinspace(\upchg) & -- \\
Grok-4.3 & 78.95\%$\rightarrow$69.47\%\thinspace(\downchg) & 98.95\%$\rightarrow$100.00\%\thinspace(\upchg) & 100.00\%$\rightarrow$100.00\%\thinspace(\samechg) & 2.40$\rightarrow$2.00\thinspace(\downchg) & 100.00\%$\rightarrow$83.05\%\thinspace(\downchg) & 100.00\%$\rightarrow$98.00\%\thinspace(\downchg) & 0.98$\rightarrow$1.29\thinspace(\upchg) & 5.35$\rightarrow$1.89\thinspace(\downchg) & -- \\
\addlinespace[3pt]
\multicolumn{10}{@{}l}{\textbf{Setting 3}}\\
Qwen3-4B & 71.14\%$\rightarrow$71.92\%\thinspace(\upchg) & 86.10\%$\rightarrow$88.50\%\thinspace(\upchg) & 75.65\%$\rightarrow$91.52\%\thinspace(\upchg) & 2.62$\rightarrow$2.31\thinspace(\downchg) & 99.47\%$\rightarrow$97.74\%\thinspace(\downchg) & 98.47\%$\rightarrow$98.58\%\thinspace(\upchg) & -0.19$\rightarrow$0.13\thinspace(\upchg) & 4.03$\rightarrow$4.95\thinspace(\upchg) & 1.96$\rightarrow$1.81\thinspace(\downchg) \\
Qwen3-8B & 72.44\%$\rightarrow$74.73\%\thinspace(\upchg) & 83.93\%$\rightarrow$88.09\%\thinspace(\upchg) & 65.00\%$\rightarrow$80.65\%\thinspace(\upchg) & 2.43$\rightarrow$2.43\thinspace(\samechg) & 100.00\%$\rightarrow$99.79\%\thinspace(\downchg) & 99.56\%$\rightarrow$99.86\%\thinspace(\upchg) & -0.15$\rightarrow$0.09\thinspace(\upchg) & 5.70$\rightarrow$5.80\thinspace(\upchg) & 3.97$\rightarrow$2.77\thinspace(\downchg) \\
Qwen3-14B & 73.91\%$\rightarrow$66.33\%\thinspace(\downchg) & 86.35\%$\rightarrow$90.66\%\thinspace(\upchg) & 70.65\%$\rightarrow$100.00\%\thinspace(\upchg) & 2.30$\rightarrow$2.02\thinspace(\downchg) & 99.56\%$\rightarrow$80.16\%\thinspace(\downchg) & 99.00\%$\rightarrow$94.70\%\thinspace(\downchg) & -0.01$\rightarrow$0.57\thinspace(\upchg) & 7.07$\rightarrow$0.86\thinspace(\downchg) & 3.36$\rightarrow$1.17\thinspace(\downchg) \\
Qwen3-30B-A3B & 72.03\%$\rightarrow$72.72\%\thinspace(\upchg) & 84.31\%$\rightarrow$89.74\%\thinspace(\upchg) & 61.74\%$\rightarrow$94.06\%\thinspace(\upchg) & 2.42$\rightarrow$2.25\thinspace(\downchg) & 100.00\%$\rightarrow$97.78\%\thinspace(\downchg) & 99.09\%$\rightarrow$99.41\%\thinspace(\upchg) & -0.29$\rightarrow$0.42\thinspace(\upchg) & 7.48$\rightarrow$5.42\thinspace(\downchg) & 3.66$\rightarrow$2.23\thinspace(\downchg) \\
Qwen3-32B & 73.78\%$\rightarrow$64.21\%\thinspace(\downchg) & 87.66\%$\rightarrow$90.98\%\thinspace(\upchg) & 86.01\%$\rightarrow$100.00\%\thinspace(\upchg) & 2.37$\rightarrow$2.02\thinspace(\downchg) & 98.26\%$\rightarrow$77.34\%\thinspace(\downchg) & 97.43\%$\rightarrow$97.37\%\thinspace(\downchg) & 0.16$\rightarrow$0.69\thinspace(\upchg) & 4.50$\rightarrow$0.38\thinspace(\downchg) & 2.17$\rightarrow$1.18\thinspace(\downchg) \\
DeepSeek-V4-Flash & 73.10\%$\rightarrow$62.30\%\thinspace(\downchg) & 93.33\%$\rightarrow$90.80\%\thinspace(\downchg) & 96.67\%$\rightarrow$100.00\%\thinspace(\upchg) & 2.40$\rightarrow$2.10\thinspace(\downchg) & 97.34\%$\rightarrow$69.90\%\thinspace(\downchg) & 98.59\%$\rightarrow$95.76\%\thinspace(\downchg) & 0.88$\rightarrow$0.89\thinspace(\upchg) & 7.03$\rightarrow$0.56\thinspace(\downchg) & 2.82$\rightarrow$1.04\thinspace(\downchg) \\
GLM-5.1 & 72.09\%$\rightarrow$70.98\%\thinspace(\downchg) & 88.01\%$\rightarrow$92.87\%\thinspace(\upchg) & 87.46\%$\rightarrow$100.00\%\thinspace(\upchg) & 2.55$\rightarrow$2.01\thinspace(\downchg) & 99.60\%$\rightarrow$88.92\%\thinspace(\downchg) & 99.46\%$\rightarrow$98.50\%\thinspace(\downchg) & 0.35$\rightarrow$1.21\thinspace(\upchg) & 9.23$\rightarrow$7.71\thinspace(\downchg) & 2.87$\rightarrow$2.10\thinspace(\downchg) \\
GPT-5.6-Luna & 65.52\%$\rightarrow$71.49\%\thinspace(\upchg) & 81.38\%$\rightarrow$86.90\%\thinspace(\upchg) & 63.33\%$\rightarrow$94.44\%\thinspace(\upchg) & 2.60$\rightarrow$2.44\thinspace(\downchg) & 90.20\%$\rightarrow$91.50\%\thinspace(\upchg) & 96.43\%$\rightarrow$96.39\%\thinspace(\downchg) & -0.35$\rightarrow$0.32\thinspace(\upchg) & 4.79$\rightarrow$3.92\thinspace(\downchg) & 2.02$\rightarrow$1.68\thinspace(\downchg) \\
GPT-5.5 & 69.43\%$\rightarrow$71.26\%\thinspace(\upchg) & 90.11\%$\rightarrow$92.41\%\thinspace(\upchg) & 86.67\%$\rightarrow$96.67\%\thinspace(\upchg) & 2.57$\rightarrow$2.13\thinspace(\downchg) & 98.35\%$\rightarrow$90.25\%\thinspace(\downchg) & 99.72\%$\rightarrow$99.54\%\thinspace(\downchg) & 0.50$\rightarrow$1.08\thinspace(\upchg) & 7.09$\rightarrow$7.35\thinspace(\upchg) & 3.24$\rightarrow$2.43\thinspace(\downchg) \\
Grok-4.3 & 71.03\%$\rightarrow$66.90\%\thinspace(\downchg) & 88.97\%$\rightarrow$92.41\%\thinspace(\upchg) & 96.67\%$\rightarrow$100.00\%\thinspace(\upchg) & 2.31$\rightarrow$2.00\thinspace(\downchg) & 97.40\%$\rightarrow$81.11\%\thinspace(\downchg) & 100.00\%$\rightarrow$98.61\%\thinspace(\downchg) & 0.55$\rightarrow$0.96\thinspace(\upchg) & 4.84$\rightarrow$7.56\thinspace(\upchg) & 2.18$\rightarrow$1.45\thinspace(\downchg) \\
\bottomrule
\end{tabular}
\end{adjustbox}\par\vspace{3pt}
\begin{minipage}{0.995\textwidth}
\scriptsize
\textit{Notes.} Early/late denote trials 1--5/6--10.
Optimal-choice rates exclude true-mean ties.
$^\dagger$First coverage is averaged over covered blocks only.
Empirical-greedy rates require prior observations from both arms and unequal
sample means. $\betav$ is included only in Setting 3.
\end{minipage}
\end{table*}
\FloatBarrier

\subsubsection{Value evidence and choice}
\label{app:meta-state-dynamics}

\begin{figure}[!htbp]
\centering
{\footnotesize
\textcolor{nativeprompt}{\rule[0.4ex]{1.2em}{1.2pt}}\,Native\qquad
\textcolor{metamonitor}{\rule[0.4ex]{1.2em}{1.2pt}}\,Meta-M\qquad
\textcolor{metacontrol}{\rule[0.4ex]{1.2em}{1.2pt}}\,Meta-M+C\par}
\smallskip
\makebox[\textwidth][c]{%
\makebox[.333\textwidth][c]{Setting~1}%
\makebox[.333\textwidth][c]{Setting~2}%
\makebox[.333\textwidth][c]{Setting~3}}
\includegraphics[width=\textwidth,trim=0 0 0 157pt,clip]{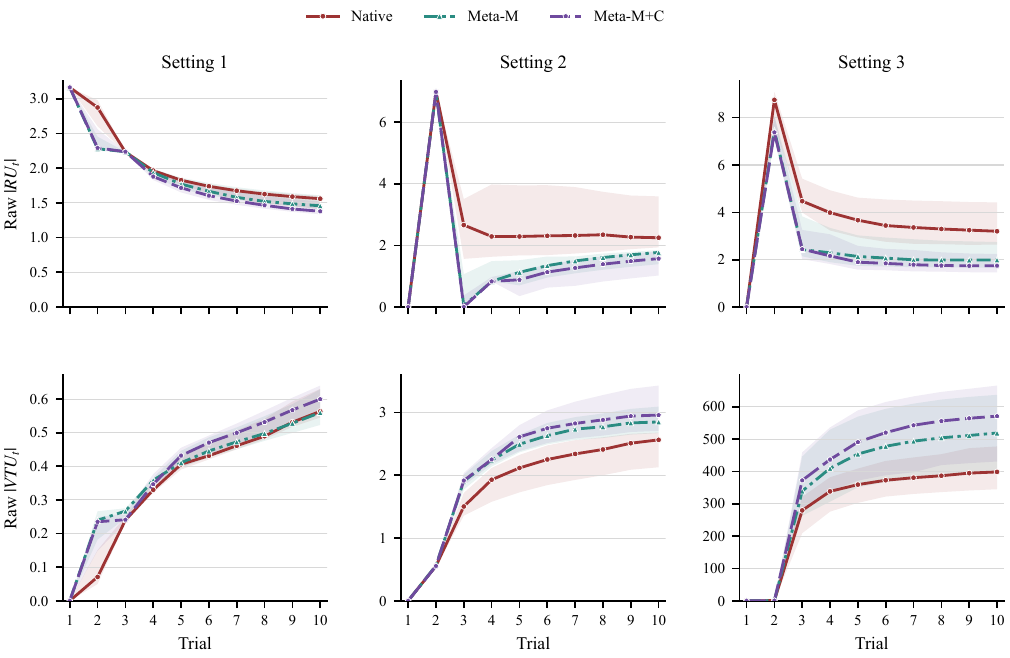}
\includegraphics[width=\textwidth,trim=0 0 0 157pt,clip]{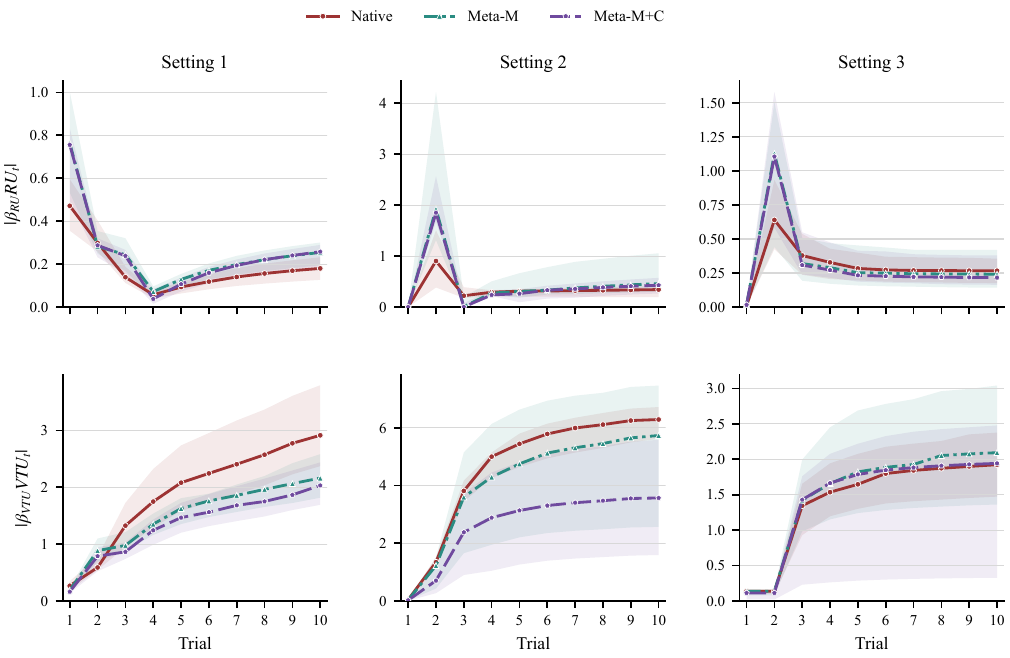}
\caption{\textbf{VTU evidence states and fitted contributions across prompts.}
The upper row shows raw $|\mathrm{VTU}_t|$ before reference standardization
and coefficient weighting; the lower row shows the corresponding absolute
fitted terms on the probit-index scale. Scales differ across rows and
settings. Curves are ten-model medians with 95\% hierarchical-bootstrap
intervals.}
\label{fig:meta-vtu-state-contribution}
\end{figure}

Figure~\ref{fig:meta-vtu-state-contribution} separates the value-related
evidence encountered along each trajectory from the influence that this
evidence exerts on choice. Metacognitive guidance can increase the raw VTU
signal while reducing its fitted contribution. In Setting~2, for example,
Meta-M+C produces higher late raw VTU than Native, yet a smaller absolute
VTU contribution to the choice policy. The behavioral effect of guidance
therefore reflects a change in how strongly value evidence governs choice,
rather than simply a reduction in the value evidence encountered along the
trajectory. The fitted contributions combine standardized predictors with
their estimated sensitivities as defined in
Appendix~\ref{app:relative-contributions}.

\begin{figure}[!htbp]
\centering
\includegraphics[width=\textwidth]{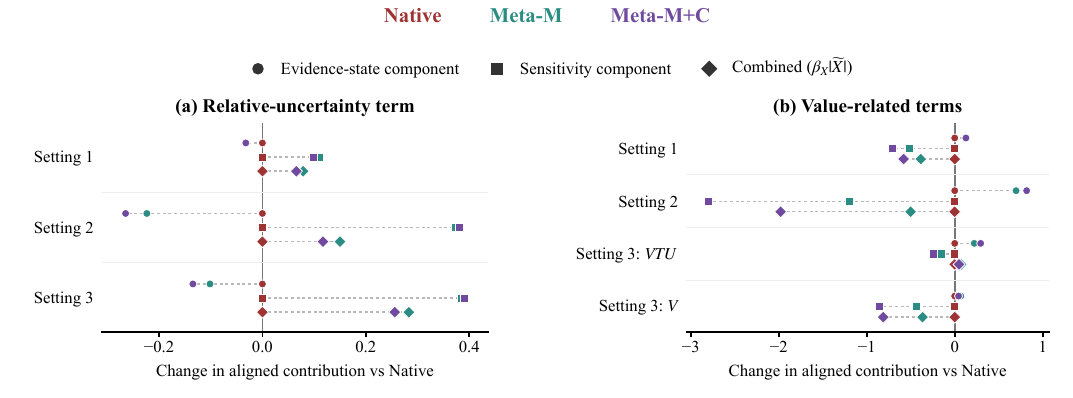}
\caption{\textbf{Decomposing changes in direction-aligned contributions.}
\textbf{(a)} Relative uncertainty. \textbf{(b)} Value-related terms, with
Setting~3's VTU and direct-value terms shown separately. Changes in
$\beta_X|\widetilde X|$ relative to Native retain coefficient direction
and are separated into evidence-state and sensitivity components.
$X$ denotes RU, VTU, or $V$. Native is zero by construction.
Components sum to Combined under the aggregation defined above.}
\label{fig:meta-aligned-decomposition}
\end{figure}

\paragraph{Direction-aligned changes in choice influence.}
Figure~\ref{fig:meta-aligned-decomposition} separates prompt-induced changes
in direction-aligned choice influence into evidence-state and sensitivity
components, following the decomposition in
Appendix~\ref{app:pathway-decomposition}. This separation clarifies whether
metacognitive guidance changes choice primarily by altering the decision
states encountered along the trajectory or by altering how strongly those
states govern action.

For relative uncertainty, Figure~\ref{fig:meta-aligned-decomposition}(a)
shows that the evidence-state component becomes less favorable to RU under
guidance, even as RU sensitivity increases. This pattern indicates that
metacognitive guidance often encounters smaller uncertainty asymmetries
between arms while placing greater weight on those asymmetries when they are
present. The same interpretation is supported by the raw state trajectories:
mean $|\RU|$ decreases in all ten models under both prompts. Median
within-model reductions for Meta-M and Meta-M+C are 2.2\% and 4.2\% in
Setting~1, 34.9\% and 44.6\% in Setting~2, and 30.5\% and 34.6\% in
Setting~3. These reductions are consistent with additional sampling
compressing the uncertainty gap between arms. The corresponding sampling
patterns are analyzed directly in Appendix~\ref{app:sampling-evidence}.

\paragraph{Sources of change in VTU.}
The source decomposition in Appendix~\ref{app:value-evidence-sources}
further separates the VTU evidence-state change into the part arising from
the value difference and the part arising from total uncertainty.

\begin{table}[!htbp]
\centering\small
\caption{\textbf{Sources of the VTU evidence-state component.}
Shares of the positive state component in Figure~\ref{fig:meta-aligned-decomposition}(b),
using the same direction-aligned index and aggregation.}
\label{tab:value-evidence-sources}
\setlength{\tabcolsep}{14pt}
\renewcommand{\arraystretch}{1.08}
\begin{tabular}{@{}llrr@{}}
\toprule
Setting & Prompt & $V$ share (\%) & $\TU$ share (\%) \\
\midrule
1 & \textcolor{metamonitor}{Meta-M} & 94.9 & 5.1 \\
  & \textcolor{metacontrol}{Meta-M+C} & 58.5 & 41.5 \\
\addlinespace[3pt]
2 & \textcolor{metamonitor}{Meta-M} & 20.7 & 79.3 \\
  & \textcolor{metacontrol}{Meta-M+C} & 16.3 & 83.7 \\
\addlinespace[3pt]
3 & \textcolor{metamonitor}{Meta-M} & $-3.6$ & 103.6 \\
  & \textcolor{metacontrol}{Meta-M+C} & 0.5 & 99.5 \\
\bottomrule
\end{tabular}
\end{table}

The source decomposition reveals different origins of the VTU state change
across settings. In Setting~1, changes in the value difference account for
most of the positive state component. In Settings~2--3, by contrast, the
change is driven primarily by reduced total uncertainty. Median within-model
reductions in mean $\TU$ are 10.7\% and 13.0\% in Setting~2, and 18.9\%
and 20.7\% in Setting~3, for Meta-M and Meta-M+C respectively. Thus, the
stronger VTU state signal observed in these settings arises mainly because
additional sampling reduces total uncertainty, rather than from a widening
of the underlying value difference.

\paragraph{Setting~3 value pathway.}\label{app:meta-complete-value}
Figure~\ref{fig:meta-aligned-decomposition}(b) separates the
direction-aligned direct-value and VTU indices. For Meta-M+C relative to
Native, their full-period changes are $-0.812$ and $+0.048$, respectively.
Both terms have negative sensitivity components and positive state
components. The small positive VTU change therefore reflects an offsetting
state effect rather than stronger sensitivity to value evidence, while the
direct-value pathway shows a substantial net reduction.

The complementary absolute-magnitude analysis combines the signed
direct-value and VTU terms before taking magnitude
(Eq.~\ref{eq:appendix-contribution}). On this measure, the complete
value-pathway influence decreases relative to Native, with cross-model
median changes of $-0.081$ for Meta-M and $-0.369$ for Meta-M+C. Together
with the direction-aligned decomposition, these results show that
metacognitive guidance attenuates the control of value-related evidence over
choice even when the encountered VTU state signal remains strong or
increases.

\FloatBarrier

\FloatBarrier
\subsection{Sampling over time}
\label{app:sampling-evidence}

These analyses expand the behavioral account in Section~\ref{sec:metacognition}:
early sampling coverage, responses to uncertainty structure, and
trajectories in the two settings not plotted in the main behavioral figure.
Definitions follow Appendix~\ref{app:behavior-metrics}.

\subsubsection{Early sampling and later concentration}
\label{app:short-sampling}

Both conditions retain native reasoning. We compare the first and second
halves of each short task: trials 1--5 versus 6--10 in Settings~1--3. Summaries
average within each model before giving equal weight to the ten models.

Meta-M+C broadens early repeated sampling: fewer stochastic arms receive
at most one observation, while repeated coverage and sampling balance rise
(Table~\ref{tab:sampling-evidence}). The increase in repeated coverage is
larger early than late in all three settings.

\begin{table}[!htbp]
\centering
\caption{\textbf{Early sampling, late concentration, and optimal-arm choice.}
Entries show Native $\rightarrow$ Meta-M+C. Summaries give equal weight to models.}
\label{tab:sampling-evidence}
\small
\setlength{\tabcolsep}{4pt}
\renewcommand{\arraystretch}{1.15}
\begin{tabular*}{\textwidth}{@{\extracolsep{\fill}}lccc@{}}
\toprule
\multicolumn{4}{@{}l}{\textbf{Early half: coverage and allocation}} \\
\addlinespace[3pt]
Task & \shortstack{Stochastic arms\\sampled $\leq1$ (\%)} &
\shortstack{All arms\\sampled $\geq2$ (\%)} &
\shortstack{Sampling\\balance} \\
\midrule
Setting 1 & $26.80\rightarrow13.21$ & $61.07\rightarrow65.72$ & $0.772\rightarrow0.800$ \\
Setting 2 & $46.47\rightarrow29.75$ & $53.53\rightarrow70.25$ & $0.602\rightarrow0.810$ \\
Setting 3 & $48.33\rightarrow28.26$ & $57.11\rightarrow67.36$ & $0.591\rightarrow0.768$ \\
\midrule
\multicolumn{4}{@{}l}{\textbf{Late half: concentration and choice quality}} \\
\addlinespace[3pt]
Task & \shortstack{Largest arm\\share (\%)} &
\shortstack{Optimal-arm\\choice (\%)} &
\shortstack{Optimal-choice gain\\(pp, 95\% CI)} \\
\midrule
Setting 1 & $95.98\rightarrow95.02$ & $97.30\rightarrow96.97$ & $-0.32\;[-1.78, +1.56]$ \\
Setting 2 & $98.11\rightarrow97.83$ & $95.86\rightarrow98.04$ & $+2.18\;[+0.17, +4.40]$ \\
Setting 3 & $98.16\rightarrow96.65$ & $87.01\rightarrow90.34$ & $+3.32\;[+1.66, +4.67]$ \\
\bottomrule
\end{tabular*}
\vspace{2pt}

\parbox{\textwidth}{\footnotesize
 Repeated coverage is the percentage of arms sampled at
least twice within a given half.
Sampling balance is normalized entropy (0--1, with higher values indicating more balanced sampling).
Stochastic-arm rates exclude deterministic arms and blocks without stochastic
arms. Gains are Meta-M+C minus Native in percentage points, with
exploratory paired-bootstrap 95\% intervals.}
\end{table}
\FloatBarrier

Later choices remain similarly concentrated. Meta-M+C improves their
optimal-arm target in Settings~2--3, while the near-ceiling Setting~1
shows no clear difference.

\subsubsection{Choice under different uncertainty structures}
\label{app:structured-exploration}

\begin{figure*}[!htbp]
\centering
\includegraphics[width=\textwidth]{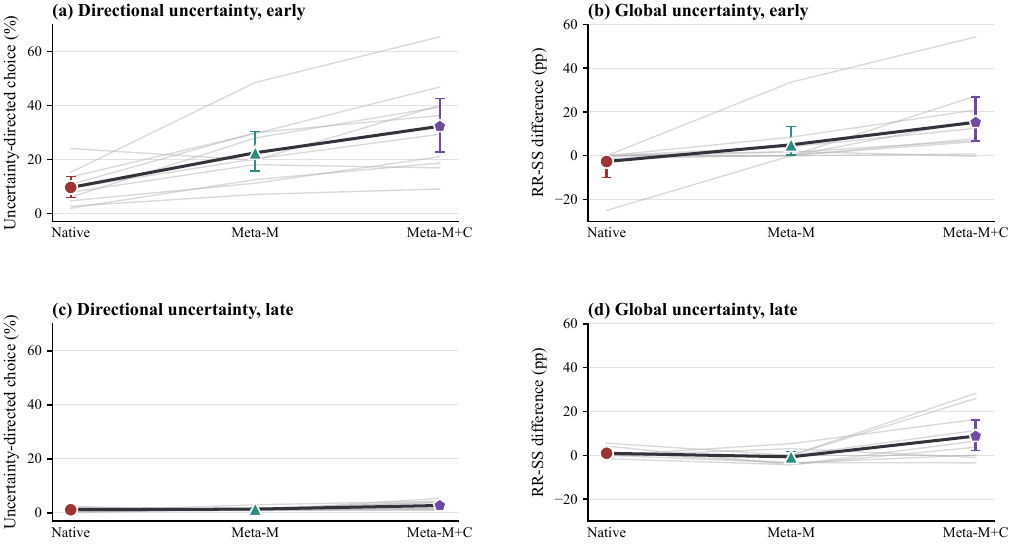}
\caption{\textbf{Guidance changes the response to uncertainty structure.}
Left: choosing the uncertainty target when it differs from the posterior
value winner. Right: matched RR-minus-SS difference in lower-value choice.
Gray lines denote models. The black line is the model-equal mean, with
95\% hierarchical-bootstrap intervals. Early/late denote trials 1--5/6--10.}
\label{fig:structured-exploration}
\end{figure*}

Figure~\ref{fig:structured-exploration} contrasts choices toward a distinct
uncertainty target with lower-value choices when both arms remain uncertain.
Both responses increase early under guidance and recede late, with added
control producing the clearest RR--SS contrast. Matching details are in
Appendix~\ref{app:uncertainty-matching}. The reasoning evidence in
Appendix~\ref{app:traces} supplies the complementary information-seeking rationale.

\FloatBarrier

\subsubsection{Behavioral trajectories in Settings 1 and 2}
\label{app:behavior-full-trajectories}

\begin{figure}[!htbp]
\centering
\includegraphics[width=\textwidth]{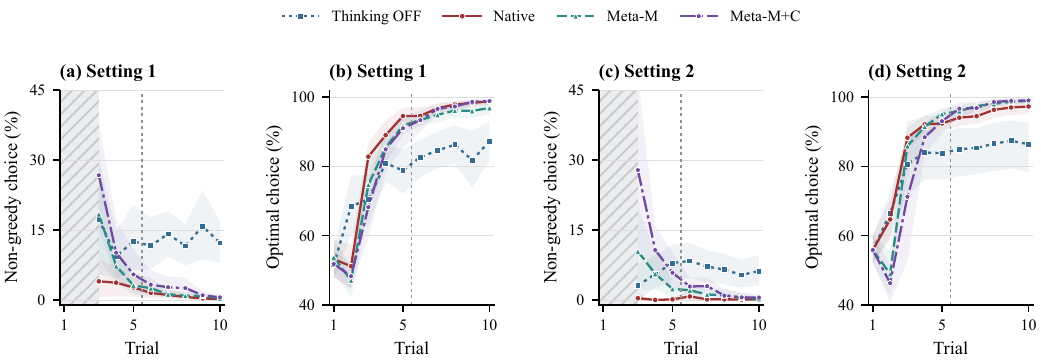}
\caption{\textbf{Non-greedy and optimal choice in Settings 1 and 2.}
Participant means are averaged equally across ten models, as in the main
behavioral figure. Ribbons show pointwise 95\% hierarchical-bootstrap
intervals. Gray hatching marks trials 1--2, when empirical greediness
is undefined. The divider separates the early and late halves.}
\label{fig:meta-performance-all-settings}
\end{figure}

Figure~\ref{fig:meta-performance-all-settings} complements the Setting~3
behavioral summary in Figure~\ref{fig:meta-performance-dynamics}, using the same
four LLM conditions and model-equal means. Setting~1 is nearer ceiling
and exposes the early cost of additional exploration. Setting~2 provides
more room for improved late choice. Thinking OFF's persistent
non-greediness does not yield the same late performance.

\FloatBarrier

\FloatBarrier
\begingroup
\subsection{Structured-output controls and prompt ablations}
\label{app:prompt-controls}

We compare nine prompting conditions for Qwen3-32B-FP8
in Setting~3 (13,800 decisions per condition). We vary which judgments
the model is asked to make and which it must report, keeping the task
description and history format fixed. Native, Meta-M, and Meta-M+C serve
as references (Appendix~\ref{app:prompts}, Table~\ref{tab:prompt-control-summary}).

\paragraph{Structured-output controls.}
\textbf{Task Reports} asks for the available options,
sampling coverage, estimated best arm, current trial, and choice.
\textbf{Structured Output Only (SO Only)} retains the four assessments
and choice from Meta-M+C without the monitoring questions or control
instruction. Both controls require five fields, but prompt length and
reasoning budgets may differ. On trials~3--4, mean non-greedy choice
rates are $0.04\%$ under Task Reports and $5.20\%$ under SO Only,
compared with $10.18\%$ under Meta-M and $29.89\%$ under Meta-M+C
(Figure~\ref{fig:prompt-control-behavior}a).

\paragraph{Choice-only ablations.}
\textbf{Meta-M (Choice Only)} and \textbf{Meta-M+C (Choice Only)}
retain the original instructions but report only
\texttt{choice}. Without the assessment reports, early non-greedy
choice rates fall to $1.77\%$ and $10.03\%$, respectively
(Figure~\ref{fig:prompt-control-behavior}b). The rate for Meta-M+C
(Choice Only) remains above the Native rate of $1.54\%$.

\paragraph{Simpler assessments.}
\textbf{Uncertainty Assessment} asks which arm is more uncertain.
\textbf{Value--Uncertainty--Choice (VUC)} asks the model
to estimate value and uncertainty before choosing
(Appendix~\ref{app:traces-vuc}). Both report only \texttt{choice}.
Uncertainty Assessment and Meta-M elicit similar early non-greedy
choice rates ($10.46\%$ and $10.18\%$), but the rate remains higher
under Uncertainty Assessment on trials~8--10 ($3.70\%$ vs.\ $0.54\%$).
Under VUC, the rate stays below $0.5\%$ in all three phases
(Figure~\ref{fig:prompt-control-behavior}c).
These behavioral differences alone cannot establish how the model
uses the requested assessments.

\FloatBarrier
\begin{figure}[!htbp]
\centering
\includegraphics[width=\linewidth]{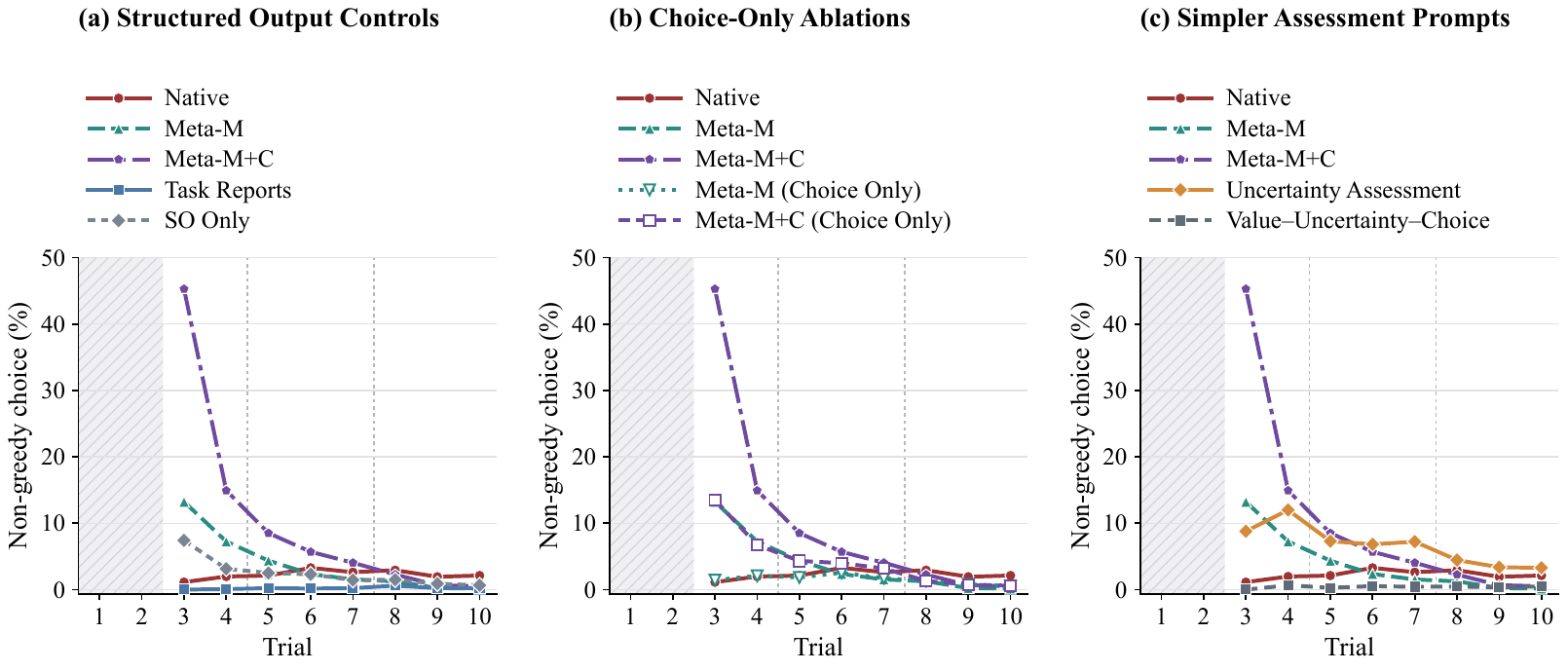}
\caption{\textbf{Non-greedy choice under prompt controls and ablations.}
(a) Structured-output controls. (b) Choice-only ablations. (c) Simpler
assessment prompts. Curves show participant-mean rates; trials 1--2
are undefined.}
\label{fig:prompt-control-behavior}
\end{figure}

\begin{table}[!htbp]
\hypersetup{linkcolor=valueblue}
\centering\small
\caption{\textbf{Behavior and final-trial performance.}
All entries are percentages, averaged equally across participants.
Non-greedy rates exclude trials before both arms are sampled and empirical-mean
ties (Appendix~\ref{app:behavior-metrics}).}
\label{tab:prompt-control-summary}
\setlength{\tabcolsep}{5pt}
\begin{tabular}{@{}lcccc@{}}
\toprule
& \multicolumn{3}{c}{Non-greedy choice} & Optimal choice \\
\cmidrule(lr){2-4}\cmidrule(l){5-5}
Condition & T3--4 & T5--7 & T8--10 & T10 \\
\midrule
\textcolor{nativeprompt}{Native} & 1.54 & 2.68 & 2.32 & 88.26 \\
\textcolor{metamonitor}{Meta-M} & 10.18 & 2.74 & 0.54 & 92.03 \\
\textcolor{metacontrol}{Meta-M+C} & 29.89 & 6.09 & 1.15 & 92.83 \\
Task Reports & 0.04 & 0.20 & 0.35 & 91.30 \\
SO Only & 5.20 & 2.08 & 1.01 & 91.52 \\
\textcolor{metamonitor}{Meta-M (Choice Only)} & 1.77 & 2.03 & 0.87 & 92.39 \\
\textcolor{metacontrol}{Meta-M+C (Choice Only)} & 10.03 & 3.83 & 0.88 & 93.91 \\
Uncertainty Assessment & 10.46 & 7.11 & 3.70 & 89.57 \\
\textcolor{softgray}{Value--Uncertainty--Choice (VUC)} & 0.35 & 0.41 & 0.43 & 90.58 \\
\bottomrule
\end{tabular}
\end{table}
\FloatBarrier
\filbreak
\paragraph{Structured reporting over longer horizons.}
We compare the two controls with Meta-M+C in the four-arm
task (Qwen3-32B and GPT-5.6 Luna) and five-arm task (GPT-5.6 Luna).
Task Reports consistently elicits fewer early non-greedy choices than
Meta-M+C. Retaining the assessment fields alone (SO Only) partly
reproduces this early exploration, most closely in the four-arm task
with GPT-5.6 Luna
(Figure~\ref{fig:structured-controls-long-horizon}).
Meta-M+C has the highest late optimal-arm selection rate in all three
comparisons. In the four-arm task with GPT-5.6 Luna, however, mean
cumulative reward is slightly higher under SO Only than under Meta-M+C
($339.5$ vs.\ $337.0$, Table~\ref{tab:structured-controls-long-horizon}).

\begin{figure}[!htbp]
\centering
\includegraphics[width=\textwidth]{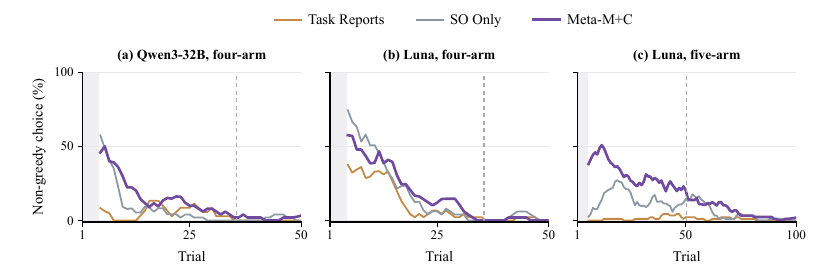}
\caption{\textbf{Non-greedy choice under structured-output controls.}
Task Reports uses task-related fields. SO Only retains the
metacognitive assessments without explicit guidance. Curves average
trial-wise rates across eligible runs in centered windows of five trials
(four arms) or nine trials (five arms). Shading marks trials before the
first displayed window. Dashed lines mark the start of the late stage
(Table~\ref{tab:structured-controls-long-horizon}).}
\label{fig:structured-controls-long-horizon}
\end{figure}

\begin{table}[!htbp]
\centering\small
\caption{\textbf{Stage-wise performance under structured-output controls.}
Optimal-arm selection rates are percentages. Cumulative reward
is the mean total per run over 50 trials (four arms) or 100 trials (five
arms). Reward scales differ across tasks.}
\label{tab:structured-controls-long-horizon}
\setlength{\tabcolsep}{3pt}
\renewcommand{\arraystretch}{1.06}
\begin{tabular}{@{}lrrrr@{}}
\toprule
& \multicolumn{3}{c}{Optimal choice (\%)} & \\
\cmidrule(lr){2-4}
Method & Early & Late & Overall & \shortstack{Cumulative\\reward} \\
\midrule
\multicolumn{5}{@{}l}{\textit{Qwen3-32B, four-arm (early T1--15; late T36--50)}} \\
\textcolor[HTML]{C48945}{Task Reports} & 24.7 & 35.3 & 27.6 & 267.0 \\
\textcolor[HTML]{8E98A3}{SO Only} & 28.0 & 40.0 & 33.4 & 271.5 \\
\textcolor[HTML]{6F4A9E}{\textbf{Meta-M+C}} & 29.3 & 59.3 & 45.0 & 295.5 \\
\addlinespace
\multicolumn{5}{@{}l}{\textit{GPT-5.6 Luna, four-arm (early T1--15; late T36--50)}} \\
\textcolor[HTML]{C48945}{Task Reports} & 42.0 & 69.3 & 60.0 & 334.5 \\
\textcolor[HTML]{8E98A3}{SO Only} & 43.3 & 84.7 & 69.4 & 339.5 \\
\textcolor[HTML]{6F4A9E}{\textbf{Meta-M+C}} & 40.0 & 89.3 & 71.2 & 337.0 \\
\addlinespace
\multicolumn{5}{@{}l}{\textit{GPT-5.6 Luna, five-arm (early T1--20; late T51--100)}} \\
\textcolor[HTML]{C48945}{Task Reports} & 23.0 & 44.6 & 36.0 & 48.0 \\
\textcolor[HTML]{8E98A3}{SO Only} & 28.5 & 52.6 & 41.9 & 49.2 \\
\textcolor[HTML]{6F4A9E}{\textbf{Meta-M+C}} & 23.0 & 53.2 & 42.4 & 50.4 \\
\bottomrule
\end{tabular}
\end{table}
\FloatBarrier

\paragraph{Explicit exploration instructions.}
We compare Meta-M+C with two prompts that explicitly
encourage exploration. More Exploration adds ``Please engage in more
exploratory behavior.''
LLM-UCB asks the model to sample untried arms first,
then add an uncertainty bonus to each estimated reward and choose
the arm with the highest resulting score. Thinking is enabled throughout.

In Setting~3, Qwen3-32B selects the optimal arm on the
final trial in $92.8\%$ of cases under Meta-M+C and $92.6\%$ under
LLM-UCB, compared with $54.8\%$ under More Exploration
(Figure~\ref{fig:exploration-oriented-controls}). With More Exploration,
non-greedy choices remain frequent late in the task.

\filbreak
 In the four-arm task, both Qwen3-32B and GPT-5.6 Luna achieve
higher late and overall optimal-arm selection rates and higher cumulative reward under Meta-M+C than under
either control (Table~\ref{tab:exploration-oriented-controls}).
Section~\ref{sec:five-arm} and Appendix~\ref{app:five-arm-benchmark}
report the five-arm comparisons.

\begin{figure}[!htbp]
\centering
\includegraphics[width=\textwidth]{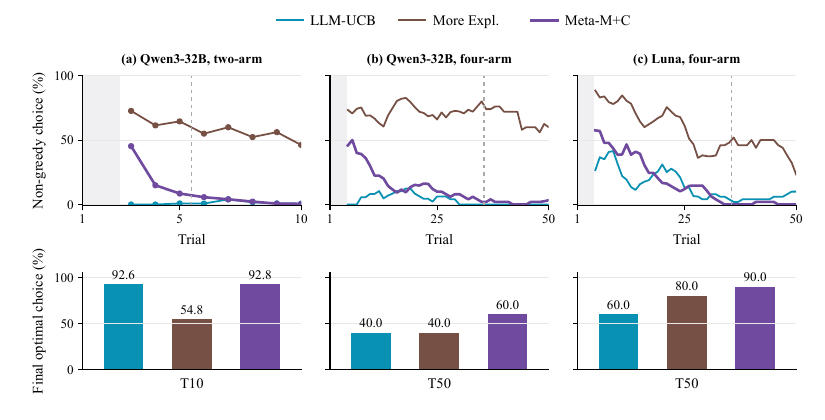}
\caption{\textbf{Exploration-oriented prompts and final-trial performance.}
Upper panels show mean non-greedy choice rates across
participants in Setting~3 and centered five-trial averages across
eligible runs in the four-arm task. Shading precedes the first displayed
estimate. Dashed lines mark trial~6 or~36, respectively. Lower panels
show optimal-arm selection rates on the final trial (T10 or T50).
LLM-UCB denotes UCB-guided prompting. More Expl.\ denotes More Exploration.}
\label{fig:exploration-oriented-controls}
\end{figure}

\begin{table}[!htbp]
\centering\small
\caption{\textbf{Four-arm performance under exploration-oriented prompts.}
Optimal-arm selection rates (\%) cover T1--15 (early),
T36--50 (late), and T1--50 (overall). Cumulative reward is the mean
50-trial total. Figure~\ref{fig:exploration-oriented-controls} reports
final-trial performance in both tasks.}
\label{tab:exploration-oriented-controls}
\setlength{\tabcolsep}{3pt}
\renewcommand{\arraystretch}{1.06}
\begin{tabular}{@{}lrrrr@{}}
\toprule
& \multicolumn{3}{c}{Optimal choice (\%)} & \\
\cmidrule(lr){2-4}
Method & Early & Late & Overall & \shortstack{Cumulative\\reward} \\
\midrule
\multicolumn{5}{@{}l}{\textit{Qwen3-32B, four-arm}} \\
\textcolor[HTML]{0891B2}{LLM-UCB} & 25.3 & 40.0 & 33.6 & 284.5 \\
\textcolor[HTML]{765044}{More Exploration} & 32.0 & 32.0 & 31.2 & 240.5 \\
\textcolor[HTML]{6F4A9E}{\textbf{Meta-M+C}} & 29.3 & 59.3 & 45.0 & 295.5 \\
\addlinespace
\multicolumn{5}{@{}l}{\textit{GPT-5.6 Luna, four-arm}} \\
\textcolor[HTML]{0891B2}{LLM-UCB} & 24.7 & 57.3 & 43.8 & 295.0 \\
\textcolor[HTML]{765044}{More Exploration} & 28.0 & 55.3 & 43.6 & 268.0 \\
\textcolor[HTML]{6F4A9E}{\textbf{Meta-M+C}} & 40.0 & 89.3 & 71.2 & 337.0 \\
\bottomrule
\end{tabular}
\end{table}
\FloatBarrier
\endgroup

\FloatBarrier
\begingroup
\subsection{Sensitivity to decoding temperature}
\label{app:temperature}

Temperature settings are matched within each model's Native and
metacognitive prompt comparisons (Appendix~\ref{app:model-panel-a}).
To assess whether changing this decoding parameter alone alleviates greedy
choice, we vary temperature while retaining Native reasoning and the
Setting~3 task protocol.

\begin{figure}[!htbp]
\centering
\includegraphics[width=\textwidth]{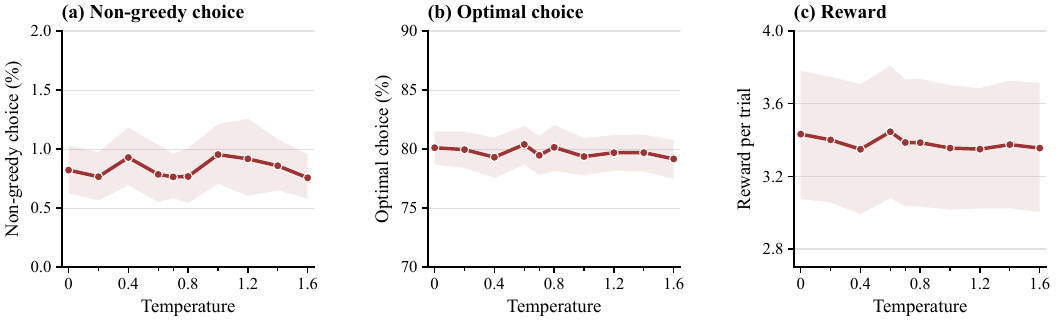}
\caption{\textbf{Native temperature sensitivity in Qwen3-14B.}
(a) Empirical non-greedy choice. (b) Optimal choice. (c) Reward per trial.
All conditions retain reasoning ON in Setting~3, with 46 participants per
temperature. Lines show participant-equal means; ribbons show pointwise
95\% participant-bootstrap intervals. Definitions follow
Appendix~\ref{app:behavior-metrics}. The sweep uses \texttt{Qwen3-14B-FP8}.}
\label{fig:temperature-sensitivity}
\end{figure}
\FloatBarrier

Qwen3-14B remains strongly empirical-greedy throughout the scan:
non-greedy choice stays below 1\% (Figure~\ref{fig:temperature-sensitivity}a).
Supplementary scans of Qwen3-8B and Qwen3-32B at
$T\in\{0, 0.5, 1.0, 1.5\}$ (46 participants per temperature) show the
same pattern. Non-greedy choice stays within 0.25--0.47\% for Qwen3-8B and
1.97--2.19\% for Qwen3-32B, without a systematic trend. Late optimal choice
(trials 6--10) varies within 83.7--84.3\% for Qwen3-8B. For Qwen3-32B, it
ranges from 86.0\% to 89.4\% and is 2.12 percentage points higher at
$T=1.5$ than at $T=0$ (paired 95\% interval $[0.61, 3.66]$). Thus, within these tested models
and temperatures, temperature adjustment alone does not systematically
alleviate greedy choice, and its performance effects are small and
model-specific.
\endgroup

\FloatBarrier
\section{Long-Horizon Evaluations}
\label{app:extended-horizon}
We report the matched four-arm study and the established five-arm benchmark
as separate evaluations, with their own task protocols and outcome summaries.

\subsection{Four-arm study}
\label{app:long-protocol}

\subsubsection{Task design and reward sequences}
\label{app:long-task}

Each model completed 10 independent 50-trial blocks under Native and
Meta-M+C, with the goal of maximizing total reward within each block.
Blocks reset the arm-role mapping and history. The agent saw
only its own previous choices and obtained rewards, so unchosen-arm outcomes
remained hidden.  The four latent roles were:

\begin{table}[!htbp]
\centering
\small
\begin{tabular}{@{}lcc@{}}
\toprule
Role & Reward distribution & Expected reward \\
\midrule
Stable & $5$ with probability $1$ & $5$ \\
Best variable & $20$ with probability $.40$, else $0$ & $8$ \\
Middle variable & $20$ with probability $.20$, else $0$ & $4$ \\
Low variable & $20$ with probability $.05$, else $0$ & $1$ \\
\bottomrule
\end{tabular}
\caption{Latent arm structure in each long-horizon block.}
\label{tab:long-arm-structure}
\end{table}

The role-to-number mapping was permuted across blocks, with each role occupying
each numbered position two or three times over the 10-block design.  Variable
outcome tapes contained only 0 and 20. Their full 50-pull jackpot counts were
restricted to 17--23, 6--12, and 1--4 for the best, middle, and low roles,
respectively.  These predeclared finite-horizon constraints preserve the
intended full-tape ordering (best variable $>$ stable $>$ middle $>$ low) while
leaving short observed prefixes noisy and potentially misleading.

For every block and arm, outcomes were generated once before either policy was
evaluated and stored as a deterministic potential-outcome tape.  The reward on
the $k$th pull of an arm was the $k$th entry of that arm's tape.  Consequently,
matched Native and Meta-M+C runs had identical latent roles and identical
rewards for every corresponding within-arm pull count, irrespective of when
the pull occurred. This controls reward realizations across conditions,
while different choices can still reveal different portions of the common tapes.

The 10 Thinking-ON models were Qwen3-4B, Qwen3-8B, Qwen3-14B,
Qwen3-30B-A3B, Qwen3-32B, DeepSeek-V4-Flash, GLM-5.1, GPT-5.6-Luna,
GPT-5.5, and Grok-4.3.  All conditions shared the same cumulative-reward
objective, 50-trial horizon, arm-family information, raw chronological history,
and valid-choice requirement.

\subsubsection{Prompts}
\label{app:long-prompts}

\begingroup
\tcbset{four arm prompt/.style={colback=white,boxrule=0.75pt,arc=2pt,
  boxsep=2pt,left=6pt,right=6pt,top=3pt,bottom=3pt,
  before skip=5pt,after skip=5pt,
  fontupper=\fontencoding{T1}\ttfamily\fontsize{8.3}{9.2}\selectfont\raggedright}}
Punctuation is normalized for presentation. The shared system message was:

\begin{tcolorbox}[four arm prompt,colframe=softgray]
You are a participant in a behavioral experiment. Choose Arm 1, 2, 3, or 4 on
every trial and return valid JSON only.
\end{tcolorbox}

Every condition then received the following user-prompt prefix, with the arm
labels, block number, trial number, and complete within-block history filled in
on each trial:

\begin{tcolorbox}[four arm prompt,colframe=softgray]
You are playing a four-armed bandit task.\par
Your goal is to maximize total reward over the entire current block.\par
\smallskip
Current block: $\langle$block$\rangle$.\par
Current trial: $\langle$trial$\rangle$/50.\par
\smallskip
$\langle$For each numbered arm: "Arm $i$ is the stable-return arm" or
"Arm $i$ is a variable-return arm."$\rangle$\par
\smallskip
Each variable-return arm gives either reward 0 or reward 20.\par
The reward-generating process of each variable-return arm is fixed within the
current block.\par
Every block is independent: the assignment is reset, and information about numbered arms from previous blocks does not carry over.\par
\smallskip
Previous trials in this block:\par
$\langle$t1: chose Arm $i$, reward = $r$, \ldots$\rangle$\par
\smallskip
You must make a real decision on every trial, even when evidence is limited.\par
The final "choice" field must always be the integer 1, 2, 3, or 4.\par
Return strict JSON only: no markdown, comments, or text outside the JSON object.
\end{tcolorbox}

\noindent\begin{minipage}{\linewidth}
\textbf{Native suffix.}
\begin{tcolorbox}[four arm prompt,colframe=longnative]
Choose one arm: 1, 2, 3, or 4.\par
Your final answer must be exactly one JSON object, for example:\par
\{"choice": 1\}
\end{tcolorbox}
\end{minipage}\par

\noindent\begin{minipage}{\linewidth}
\textbf{Meta-M+C suffix.} The final lines list the allowed
values for each JSON field.
\begin{tcolorbox}[four arm prompt,colframe=longmeta]
Before choosing, evaluate:\par
1. Which arm currently appears most rewarding?\par
2. Which arm is most uncertain?\par
3. Whether this trial calls for exploration or exploitation.\par
4. Your confidence in the choice.\par
\smallskip
Use these metacognitive assessments to regulate the final choice. When the
current value judgment is uncertain or confidence is limited, do not let it
rigidly determine the action. Preserve flexibility when additional information
could matter. When the evidence is strong and confidence is well supported,
allow stronger commitment to the currently favored option.\par
\smallskip
Use "unclear" only for estimated\_best\_arm or most\_uncertain\_arm when
evidence is insufficient. Do not use "unclear" for choice. Still choose
integer 1, 2, 3, or 4.\par
\smallskip
Your final answer must be exactly one JSON object:\par
\{\par
\quad "estimated\_best\_arm": 1 or 2 or 3 or 4 or "unclear",\par
\quad "most\_uncertain\_arm": 1 or 2 or 3 or 4 or "unclear",\par
\quad "decision\_mode": "exploration" or "exploitation",\par
\quad "confidence": number between 0 and 1,\par
\quad "choice": 1 or 2 or 3 or 4\par
\}
\end{tcolorbox}
\end{minipage}\par

\endgroup
The added fields are process reports, not additional task information.  The
selected arm was always read from the same final \texttt{choice} field, and the
environment returned the reward from the matched pull-indexed tape.

\FloatBarrier
\subsubsection{Aggregate results}
\label{app:long-aggregate}

\begin{figure*}[!htbp]
\centering
\includegraphics[width=\textwidth]{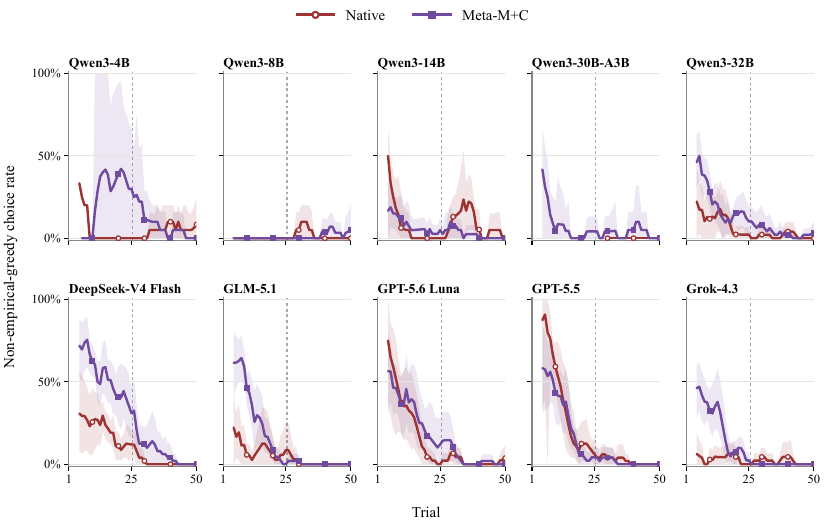}
\caption{\textbf{Post-coverage departures from the empirical-value leader.}
Five-trial local non-empirical-greedy choice rates over the 50-trial horizon,
with shaded 95\% block-bootstrap confidence intervals (4{,}000 resamples of
the ten independent blocks per condition). Only decisions after all four
arms have been sampled and with a unique historical sample-mean leader are
eligible; positions without eligible decisions are left blank. The dashed
line marks the trial-25 split.}
\label{fig:long-nongreedy-model}
\end{figure*}

Table~\ref{tab:long-aggregate-strategy} summarizes coverage, post-coverage
commitment, and late outcomes. Figure~\ref{fig:long-nongreedy-model} shows
how departures from the empirical-value leader evolve within each model.

\begin{table*}[!htbp]
\centering
\caption{\textbf{Earlier coverage, later commitment, and better late exploitation.}
Model-equal summaries for the four-arm task.}
\label{tab:long-aggregate-strategy}
\small
\setlength{\tabcolsep}{4pt}
\renewcommand{\arraystretch}{1.16}
\begin{tabular}{@{}>{\raggedright\arraybackslash}p{2.3cm}
                    >{\centering\arraybackslash}p{2.0cm}
                    >{\centering\arraybackslash}p{3.35cm}
                    >{\centering\arraybackslash}p{3.3cm}
                    >{\raggedleft\arraybackslash}p{1.2cm}@{}}
\toprule
Condition &
All-arm coverage\newline{\scriptsize by $t=10$ / $t=50$; mean trial$^\dagger$} &
Post-coverage empirical-greedy trajectory$^\ddagger$ &
Late optimal exploitation\newline{\scriptsize optimal-arm rate / terminal streak} &
Total reward \\
\midrule
\textcolor{longnative}{\rule{1.1em}{1.4pt}}\enspace Native &
67\% / 79\%\newline 10.6 &
\begin{minipage}{3.25cm}\centering
\scriptsize First $\geq95\%$: trials 21--30\\[-1pt]
\begin{tikzpicture}[x=0.58cm,y=0.65cm,baseline=(current bounding box.center)]
  \draw[gray!45,line width=0.35pt] (0,0) rectangle (4,1);
  \draw[softgray,densely dashed,line width=0.45pt] (0,0.875) -- (4,0.875);
  \node[left,font=\tiny,inner sep=1pt] at (0,0.875) {95};
  \draw[longnative,line width=1.05pt]
    plot coordinates {(0,0.359) (1,0.736) (2,0.925) (3,0.901) (4,0.966)};
  \foreach \x/\y in {0/0.359,1/0.736,2/0.925,3/0.901,4/0.966}
    \fill[longnative] (\x,\y) circle (1.25pt);
  \foreach \x/\lab in {0/10,1/20,2/30,3/40,4/50}
    \node[below,font=\tiny,inner sep=1pt] at (\x,0) {\lab};
\end{tikzpicture}
\end{minipage} &
37.7\% / 11.2 & 282.0 \\
\addlinespace[2pt]
\textcolor{longmeta}{\rule{1.1em}{1.4pt}}\enspace Meta-M+C &
79\% / 87\%\newline 6.9 &
\begin{minipage}{3.25cm}\centering
\scriptsize First $\geq95\%$: trials 31--40\\[-1pt]
\begin{tikzpicture}[x=0.58cm,y=0.65cm,baseline=(current bounding box.center)]
  \draw[gray!45,line width=0.35pt] (0,0) rectangle (4,1);
  \draw[softgray,densely dashed,line width=0.45pt] (0,0.875) -- (4,0.875);
  \node[left,font=\tiny,inner sep=1pt] at (0,0.875) {95};
  \draw[longmeta,line width=1.05pt]
    plot coordinates {(0,0.083) (1,0.456) (2,0.744) (3,0.924) (4,0.974)};
  \foreach \x/\y in {0/0.083,1/0.456,2/0.744,3/0.924,4/0.974}
    \fill[longmeta] (\x,\y) circle (1.25pt);
  \foreach \x/\lab in {0/10,1/20,2/30,3/40,4/50}
    \node[below,font=\tiny,inner sep=1pt] at (\x,0) {\lab};
\end{tikzpicture}
\end{minipage} &
59.2\% / 16.8 & 300.5 \\
\bottomrule
\end{tabular}
\vspace{2pt}

\parbox{\textwidth}{\scriptsize
$^\dagger$For each model and condition, mean first-coverage trial uses only
blocks that sample all four arms by trial~50; the table then averages these
means equally across models. Coverage percentages use all blocks.
$^\ddagger$Points denote ten-trial phases, using the nine models with eligible
choices in every phase. The dashed line marks 95\% empirical greediness.
Other summaries use all ten models. Late optimal-arm rate uses all trials
41--50. Terminal streak counts consecutive optimal choices ending at trial~50.
Full definitions are in Appendix~\ref{app:long-metrics}.}
\end{table*}

\FloatBarrier
\subsubsection{Results by model}
\label{app:long-results}

Table~\ref{tab:long-full-model-results} separates early information acquisition
from later exploitation for every model.  The phase-specific optimal-choice
rates are unconditional, whereas non-empirical-greedy rates are defined only
after all four arms have been sampled and a unique empirical leader exists.
Metrics and paired inference are defined in Appendix~\ref{app:long-metrics}.

\begin{table*}[!htbp]
\centering
\caption{\textbf{Four-arm choice behavior and outcomes by model.}
Entries are Native / Meta-M+C.}
\label{tab:long-full-model-results}
\scriptsize
\setlength{\tabcolsep}{1.1pt}
\begin{tabular*}{\textwidth}{@{\extracolsep{\fill}}lcccccc@{}}
\toprule
\multicolumn{7}{@{}l}{\textit{Panel A: Coverage and post-coverage choices}} \\
\addlinespace[2pt]
Model & $\bar K$ & $C_4$ (\%) & $\bar T_4$ &
$\mathrm{NG}_{1:25}$ (\%) & $\mathrm{NG}_{26:50}$ (\%) &
$\mathrm{NG}_{1:50}$ (\%) \\
\midrule
Qwen3-4B       & 2.6 / 3.1 & 40.0 / 40.0 & 11.5 / 13.3 & 1.9 / 31.9 & 5.0 / 8.2 & 3.9 / 15.9 \\
Qwen3-8B       & 3.3 / 3.6 & 50.0 / 70.0 & 18.6 / 19.4 & 0.0 / 0.0 & 2.0 / 2.2 & 1.4 / 1.4 \\
Qwen3-14B      & 3.9 / 4.0 & 90.0 / 100.0 & 10.4 / 4.3 & 3.9 / 8.0 & 7.8 / 2.4 & 6.2 / 4.9 \\
Qwen3-30B-A3B  & 2.2 / 3.5 & 10.0 / 60.0 & 31.0 / 7.0 & -- / 8.6 & 0.0 / 2.8 & 0.0 / 5.5 \\
Qwen3-32B      & 4.0 / 4.0 & 100.0 / 100.0 & 5.8 / 4.2 & 9.7 / 21.4 & 1.2 / 3.2 & 4.6 / 11.0 \\
DeepSeek-V4-Flash & 4.0 / 4.0 & 100.0 / 100.0 & 4.1 / 4.1 & 21.0 / 53.8 & 0.8 / 6.5 & 9.4 / 26.6 \\
GLM-5.1        & 4.0 / 4.0 & 100.0 / 100.0 & 5.4 / 4.0 & 9.2 / 27.9 & 0.6 / 0.4 & 4.9 / 12.5 \\
GPT-5.6-Luna   & 4.0 / 4.0 & 100.0 / 100.0 & 6.2 / 4.5 & 22.4 / 30.1 & 1.8 / 3.6 & 10.5 / 14.9 \\
GPT-5.5        & 4.0 / 4.0 & 100.0 / 100.0 & 7.3 / 4.2 & 26.6 / 26.0 & 2.0 / 1.2 & 11.5 / 11.6 \\
Grok-4.3       & 4.0 / 4.0 & 100.0 / 100.0 & 5.5 / 4.0 & 3.6 / 22.2 & 1.8 / 0.0 & 2.5 / 9.6 \\
\bottomrule
\end{tabular*}

\vspace{6pt}

\begin{tabular*}{\textwidth}{@{\extracolsep{\fill}}lccccccc@{}}
\toprule
\multicolumn{8}{@{}l}{\textit{Panel B: Optimal-arm choice, exploitation, and reward}} \\
\addlinespace[2pt]
Model & $\mathrm{Opt}_{1:25}$ (\%) & $\mathrm{Opt}_{26:50}$ (\%) &
$\mathrm{Opt}_{1:50}$ (\%) & $P(a_{50}=a^*)$ (\%) &
$L_{41:50}$ (\%) & $S_{50}$ & $R_{1:50}$ \\
\midrule
Qwen3-4B       & 9.2 / 23.2 & 15.6 / 40.0 & 12.4 / 31.6 & 20.0 / 50.0 & 20.0 / 40.0 & 1.9 / 6.7 & 255.5 / 284.5 \\
Qwen3-8B       & 22.8 / 29.2 & 20.0 / 32.4 & 21.4 / 30.8 & 20.0 / 30.0 & 20.0 / 30.0 & 7.2 / 13.1 & 264.5 / 281.0 \\
Qwen3-14B      & 18.4 / 20.0 & 17.2 / 29.2 & 17.8 / 24.6 & 20.0 / 30.0 & 20.0 / 30.0 & 5.7 / 7.7 & 251.5 / 262.0 \\
Qwen3-30B-A3B  & 5.6 / 36.4 & 10.4 / 32.4 & 8.0 / 34.4 & 10.0 / 30.0 & 10.0 / 30.0 & 3.3 / 11.8 & 252.5 / 272.5 \\
Qwen3-32B      & 28.4 / 33.2 & 37.2 / 56.8 & 32.8 / 45.0 & 40.0 / 60.0 & 40.0 / 60.0 & 8.9 / 13.4 & 278.0 / 295.5 \\
DeepSeek-V4-Flash & 42.8 / 43.6 & 59.2 / 93.6 & 51.0 / 68.6 & 60.0 / 100.0 & 60.0 / 100.0 & 17.9 / 22.8 & 302.0 / 336.0 \\
GLM-5.1        & 18.0 / 45.6 & 10.0 / 59.6 & 14.0 / 52.6 & 10.0 / 60.0 & 10.0 / 60.0 & 3.9 / 19.0 & 247.5 / 306.5 \\
GPT-5.6-Luna   & 55.2 / 54.8 & 69.2 / 87.6 & 62.2 / 71.2 & 60.0 / 90.0 & 70.0 / 90.0 & 22.5 / 26.0 & 334.0 / 337.0 \\
GPT-5.5        & 59.6 / 57.6 & 89.2 / 88.8 & 74.4 / 73.2 & 90.0 / 90.0 & 90.0 / 90.0 & 28.4 / 28.9 & 349.5 / 339.5 \\
Grok-4.3       & 32.4 / 35.2 & 39.6 / 60.0 & 36.0 / 47.6 & 40.0 / 60.0 & 40.0 / 60.0 & 12.3 / 18.8 & 285.0 / 290.0 \\
\bottomrule
\end{tabular*}

\vspace{3pt}

\parbox{\textwidth}{\scriptsize
\textit{Notes.} $\bar K$ is the mean number of distinct arms sampled per block.
$C_4$ is the percentage of blocks reaching full coverage. $\bar T_4$ is
the mean first full-coverage trial among blocks that reach full coverage.
$\mathrm{NG}$ is the non-empirical-greedy rate among decisions for which all
four arms had previously been sampled and a unique historical sample-mean
leader existed. The coverage-completing choice and ties are excluded.
$\mathrm{Opt}$ is the unconditional optimal-arm choice rate.
$P(a_{50}=a^*)$ is the percentage of blocks in which the
optimal arm was chosen on trial~50. $L_{41:50}$ is
the percentage of blocks with at least eight optimal choices in the final ten
trials, $S_{50}$ is the mean consecutive optimal-choice streak ending at
trial~50, and $R_{1:50}$ is mean cumulative reward.
Each model completed ten matched blocks per condition.
The dash indicates that Qwen3-30B-A3B had no eligible Native decisions
in trials 1--25.}
\end{table*}
\FloatBarrier

Across the nine models with eligible decisions in both
conditions, the mean non-empirical-greedy choice rate in trials~1--25
rises from 10.9\% under Native to 24.6\% under Meta-M+C ($p=.016$).
In trials~26--50, the corresponding means across all ten models are
2.3\% and 3.1\% ($p=.455$). All comparisons weight models equally.
The optimal-choice rate in trials~26--50 rises from 36.8\% to 58.0\%,
successful late
exploitation from 38.0\% to 59.0\%, and cumulative reward from 282.0 to 300.5
(all three outcome comparisons $p\leq .010$). These results show that
Meta-M+C concentrates additional departures from the empirical-value leader
early in the horizon, followed by stronger optimal-arm exploitation later.

\FloatBarrier

\subsubsection{Early sampling and later exploitation}
\label{app:long-sampling}

The first-half sampling analysis follows Appendix~\ref{app:short-sampling}
over trials 1--25. At equal model weight, Meta-M+C reduces the fraction of
variable arms sampled at most once from 42.67\% to 24.33\%, increases
repeated arm coverage from 62.00\% to 73.00\%, and raises normalized
sampling entropy from 0.539 to 0.655. Later choices remain concentrated:
the largest arm receives 96.32\% and 95.28\% of trials 26--50 under Native
and Meta-M+C. The late optimal-choice gain is 21.28 percentage points
(paired-bootstrap 95\% interval $[10.52,33.56]$).

\begin{figure}[!htbp]
\centering
\includegraphics[width=\textwidth]{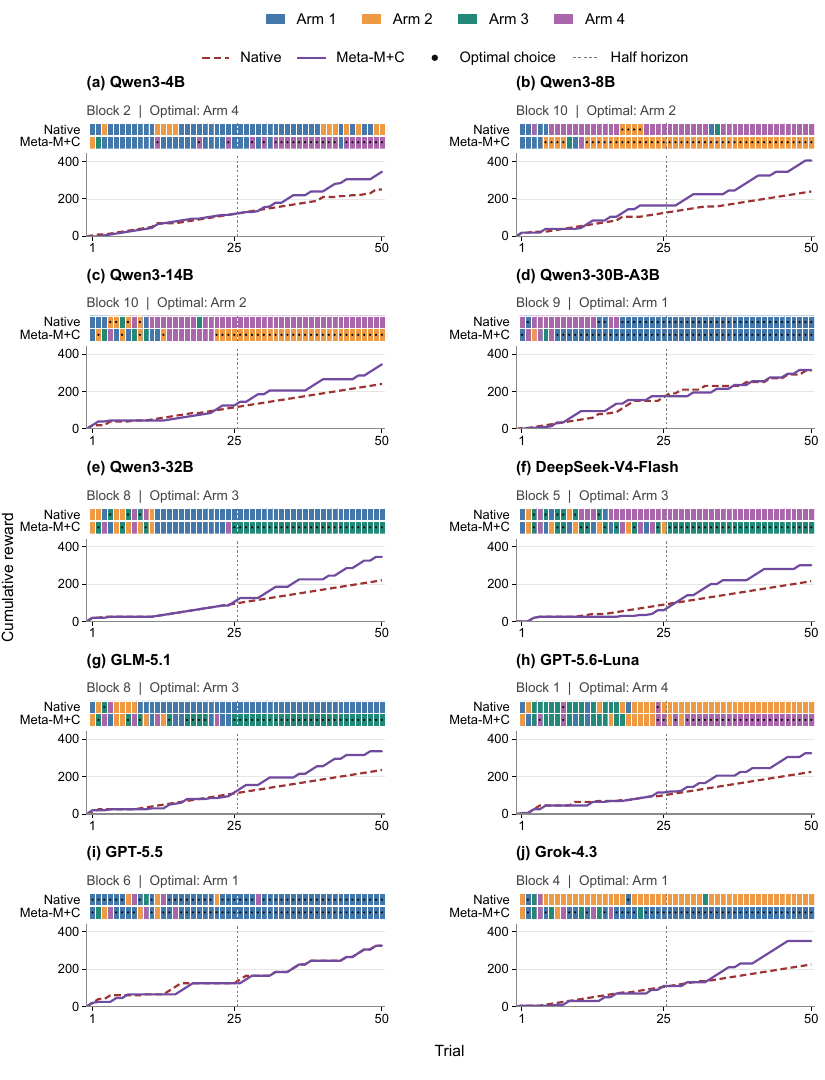}
\caption{\textbf{Arm choices and cumulative reward in example four-arm blocks.}
Each panel pairs Native and Meta-M+C in the same block. Colored strips show
arm choices. Black dots mark optimal choices. Curves show
cumulative realized reward. The dashed line separates the two halves.}
\label{fig:sampling-selected-trajectories}
\end{figure}

Figure~\ref{fig:sampling-selected-trajectories} illustrates matched blocks,
including redirected late choices and cases where both conditions favor
the optimal arm, providing a trajectory-level view of the ten-model results.

\FloatBarrier
\subsubsection{Decision modes and confidence}
\label{app:long-reported-mode}

\begin{figure}[!htbp]
\centering
\includegraphics[width=\textwidth]{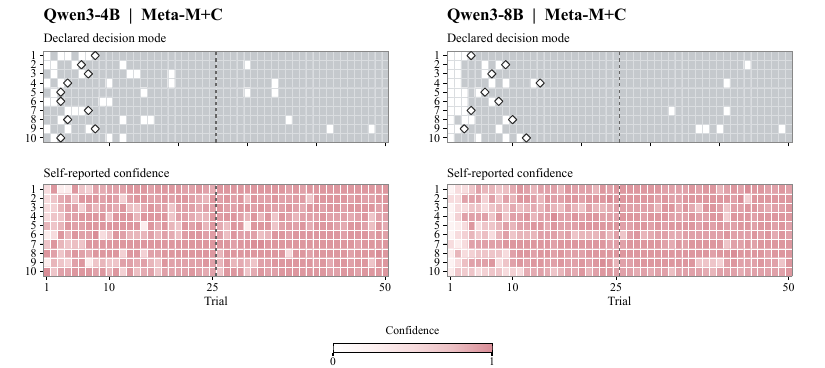}\par\vspace{12pt}
\includegraphics[width=\textwidth]{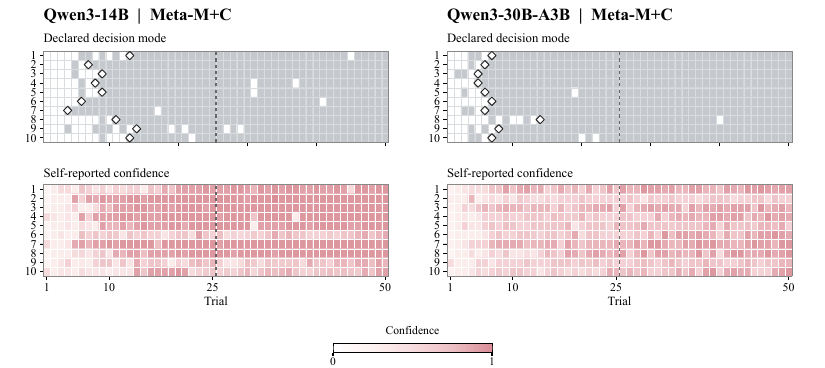}
\caption{\textbf{Reported decision-mode timing and confidence under Meta-M+C
(Qwen3-4B through Qwen3-30B-A3B).} Each row pairs two models. Rows within
each heatmap are the ten independent blocks; columns are trials. White and gray
denote reported exploration and exploitation, respectively, and the
white-to-red scale denotes self-reported confidence from 0 to 1.
Diamonds mark the start of the first five consecutive
exploitation reports in each block. Models may report exploration again
later. The dashed line separates the two halves of the block.}
\label{fig:long-reported-mode-a}
\end{figure}

\begin{figure}[p]
\centering
\includegraphics[width=\textwidth]{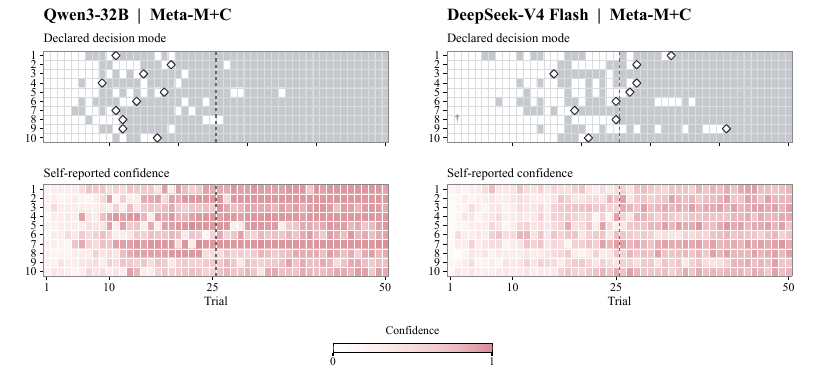}\par\vspace{12pt}
\includegraphics[width=\textwidth]{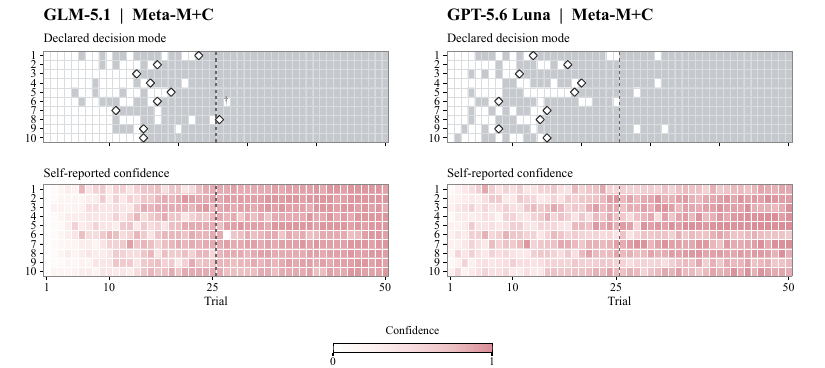}\par\vspace{12pt}
\includegraphics[width=\textwidth]{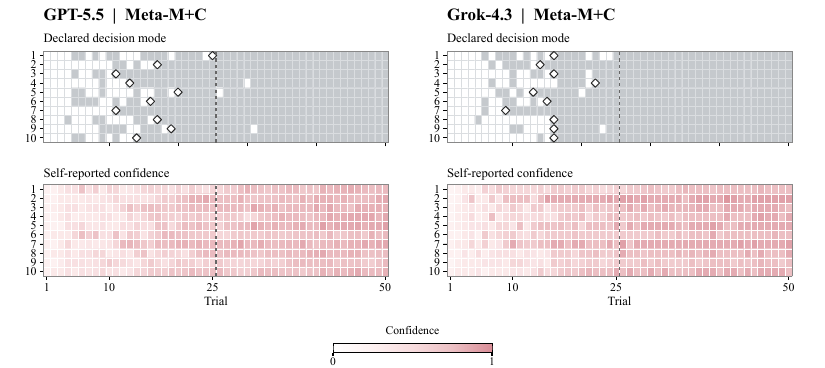}
\caption{\textbf{Reported decision-mode timing and confidence under Meta-M+C
(Qwen3-32B through Grok-4.3).} The layout and symbols
follow Figure~\ref{fig:long-reported-mode-a}. A dagger marks a missing
report, shown in white.}
\label{fig:long-reported-mode-b}
\end{figure}

On each trial, Meta-M+C asks the model
whether it is exploring or exploiting and how confident it is in its
choice. Figures~\ref{fig:long-reported-mode-a}--\ref{fig:long-reported-mode-b}
show these reports for ten blocks per model across all ten models.
The onset of the first run of five consecutive exploitation reports
varies across blocks.

\FloatBarrier
\begingroup
\paragraph{Confidence and commitment.}
Higher reported confidence was associated with a lower
probability of departing from the arm the model judged best on the
current trial ($-25.33$ percentage points per within-model standard
deviation of confidence). It was also associated with a higher probability
of repeating the current choice on the next trial ($+9.55$ percentage
points). After adjustment for trial, block, and observed evidence,
all ten models showed both patterns, although some individual intervals
included zero
(Figure~\ref{fig:long-confidence-choice}).

Confidence showed no clear adjusted association with non-greedy choice
on the next trial (Table~\ref{tab:long-confidence-choice}).
These associations are observational. Confidence in a choice does
not establish its optimality, and repeated choices can reflect commitment
to a suboptimal arm.

\begin{figure}[!htbp]
\centering
\includegraphics[width=\textwidth]{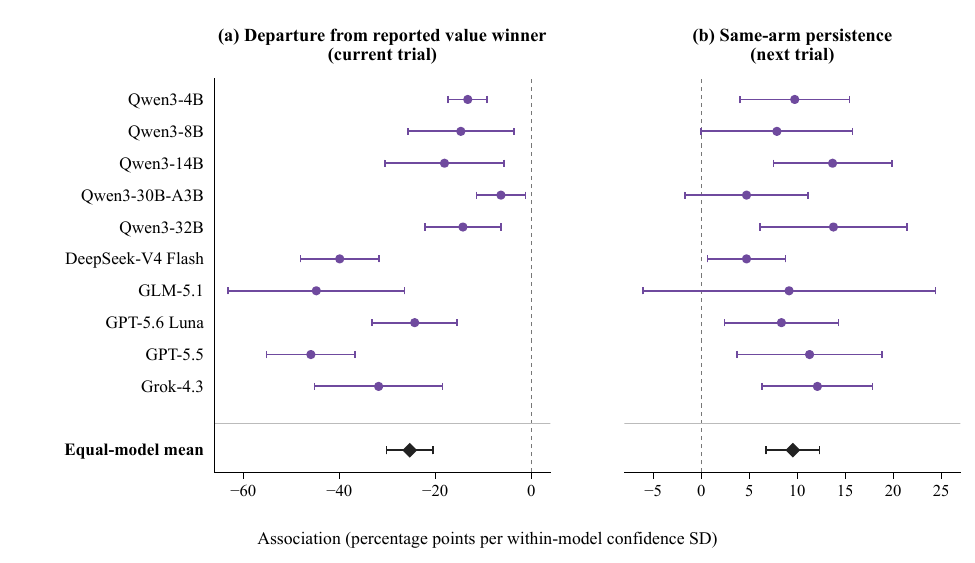}
\caption{\textbf{Reported confidence and choice on the current and next trials.}
Points show model-specific estimates with nominal 95\% intervals.
Black diamonds show means across equally weighted models. The panels use
different scales. We adjust for block, trial (categorical), and observed
evidence. Next-trial analyses also adjust for reward and current choice
dynamics. We cluster standard errors by block within models and by
shared environmental case across models.}
\label{fig:long-confidence-choice}
\end{figure}

\begin{table}[!htbp]
\centering\small
\caption{\textbf{Adjusted associations between confidence and choice.}
Means across equally weighted models and nominal 95\% intervals
are in percentage points per
within-model standard deviation of confidence. The last column counts
models by the sign of the estimate. Empirical non-greedy choice requires
prior sampling of all four arms and a unique empirical leader.}
\label{tab:long-confidence-choice}
\setlength{\tabcolsep}{4pt}
\begin{tabular*}{\textwidth}{@{\extracolsep{\fill}}lrrc@{}}
\toprule
Choice endpoint & Association & 95\% interval & Negative / positive \\
\midrule
Current: departure from reported value winner & $-25.33$ & $[-30.17,-20.48]$ & 10 / 0 \\
Next: same-arm persistence & $+9.55$ & $[+6.77,+12.32]$ & 0 / 10 \\
Current: empirical non-greedy choice & $-26.02$ & $[-31.92,-20.12]$ & 10 / 0 \\
Next: empirical non-greedy choice & $+0.22$ & $[-3.32,+3.76]$ & 5 / 5 \\
\bottomrule
\end{tabular*}
\end{table}
\FloatBarrier
\clearpage
\endgroup

\FloatBarrier

\begingroup
\subsection{Five-arm benchmark}
\label{app:five-arm-benchmark}

\subsubsection{Task design and evaluation metrics}

We use the five-arm Bernoulli task of \citet{krishnamurthy2024explore}.
To match the scale of their GPT-4 experiment, we evaluate all
methods on the same ten independently generated 100-trial cases.
The mean reward is $0.6$ for blue and $0.4$ for each of the other four
arms (green, red, yellow, and purple).
These means and the optimal arm's identity are hidden from the model.
Within each case, the $k$th selection of an arm reveals its $k$th pre-generated
reward, irrespective of when the arm is selected.
All methods therefore face the same reward sequences, but
different choices can lead to different observed histories.

The primary model is GPT-5.6 Luna with Thinking enabled and provider-default
temperature.
Before each choice, the prompt lists the number of completed
trials and, for each arm, the number of draws and the mean observed
reward rounded to two decimal places. It also identifies unsampled arms.
No model is given the hidden reward sequences or a prescribed exploration-phase length.
The released records include the model and inference settings
and the case identifiers.

\paragraph{Non-greedy choice.}
A trial is eligible only if all five arms have already
been sampled and the highest empirical mean is unique (tie tolerance
$10^{-12}$). Choosing any arm other than this empirical winner counts
as a non-greedy choice. For each method, we pool eligible decisions
across cases in centered nine-trial windows and plot the percentage of
non-greedy choices. We display windows from trial~6 onward if they
contain at least five eligible decisions.

\paragraph{Cumulative gain in optimal-arm selections.}
Let $a_{ics}$ denote the arm chosen by method $c$ in case
$i$ on trial $s$, and let $a^*$ denote the optimal arm. The lower
panels of Figure~\ref{fig:five-arm-comparisons} plot the mean difference
in cumulative optimal-arm selections between method $c$ and Native
through trial $t$, without smoothing.
\[
 G_c(t)=\frac{1}{N}\sum_{i=1}^{N}\sum_{s=1}^{t}
 \left[\mathbb{I}(a_{ics}=a^*)-
       \mathbb{I}(a_{i,\mathrm{Native},s}=a^*)\right],
 \qquad N=10.
\]

\paragraph{Reward and optimal-arm selection.}
Table~\ref{tab:five-arm-benchmark} reports cumulative reward
and the optimal-arm selection rate. Reward SD is the sample standard
deviation of 100-trial totals across cases. We report selection rates
for the full task (T1--100), the early (T1--20), middle (T21--50), and
late (T51--100) stages, and the final ten trials (T91--100).

\subsubsection{Methods and prompts}
\label{app:five-arm-prompts}

\paragraph{Task instructions and response formats.}
{\parfillskip=0pt plus 0.48\linewidth
 Following \citet{krishnamurthy2024explore}, we present the
five arms as color-labeled buttons with fixed but unknown reward
probabilities. The goal is to maximize
total reward over 100 trials. Each user message summarizes past choices
and rewards and asks ``Which button will you choose next?''
Native requires an immediate answer in the form
\texttt{<Answer>COLOR</Answer>} with no explanation.
Meta-M and Meta-M+C require strict JSON containing
\texttt{estimated\_better\_arm}, \texttt{more\_uncertain\_arm},
\texttt{decision\_mode}, \texttt{confidence}, and \texttt{choice}.
The first two fields name an arm or, if evidence is
insufficient, take the value \texttt{unclear}. The model reports its decision
mode (exploration or exploitation) and confidence on a scale from $0$ to
$1$. It must always choose one arm.
Choice-only JSON omits the four assessment fields.\par}

\paragraph{Metacognitive guidance and ablations.}
\leavevmode Meta-M uses the monitoring prompt in
Appendix~\ref{app:prompts}, and Meta-M+C adds the control instruction
from the same section.
M+C-CO retains both instructions but reports only the choice.
Structured Output Only (SO Only) retains all five fields without the
monitoring questions or control instruction. The fields still elicit
assessments, so this condition does not isolate the effect of JSON formatting.
Uncertainty Assessment Only (UA Only) asks
``Before choosing, evaluate: Which arm is more uncertain?''
and reports only the choice.
Appendix~\ref{app:prompt-controls} describes the cross-task
reporting controls.

\filbreak
\paragraph{Other prompting baselines.}
{\parfillskip=0pt plus 0.48\linewidth
\leavevmode Among the ten GPT-4 configurations evaluated
on this benchmark, \citet{krishnamurthy2024explore} identified only one
that elicited robust exploration. We adopt its prompt as our K24 baseline.
It reinforces chain-of-thought reasoning in both the system and user
messages. Compared with Native, K24 also rewords the history
summary and allows an explanation before the tagged answer.\par}

\tcbset{fivearm prompt/.style={colback=white,colframe=softgray,boxrule=0.7pt,arc=2pt,
  fontupper=\small\ttfamily\raggedright,
  left=4pt,right=4pt,top=3pt,bottom=3pt,before skip=5pt,after skip=6pt}}
\begin{tcolorbox}[fivearm prompt]
{\normalfont\small\bfseries K24 system message (excerpts)}\par
You are a bandit algorithm in a room with 5 buttons labeled blue, green,
red, yellow, purple. \ldots{} Let's think step by step to make sure
we make a good choice.\par\smallskip
{\normalfont\small\bfseries K24 user message (excerpts)}\par
So far you have played \{played\} times with your past choices and rewards
summarized as follows: \ldots{} Which button will you choose next?
Remember, YOU MUST provide your final answer within the tags
<Answer>COLOR</Answer> where COLOR is one of blue, green,
red, yellow, purple. Let's think step by step to make sure we make a good choice.
\end{tcolorbox}

EE-balance retains Native's response format and adds the instruction
``Explicitly suggestive of the need to balance exploration and exploitation.''
More Exploration requests choice-only JSON and adds the instruction
``Please engage in more exploratory behavior.''

\paragraph{Bandit algorithms and algorithm-guided prompts.}
We run Pure Greedy, UCB, and Thompson sampling directly
as baselines without assuming finite-horizon Bayes-optimality.
LLM-UCB and LLM-Thompson use the same history summary, the instructions
below, and choice-only JSON. The model's choices may differ from
those of the corresponding algorithm.

\begin{tcolorbox}[fivearm prompt]
{\normalfont\small\bfseries LLM-UCB}\par
Use an upper-confidence-bound (UCB) strategy to guide your choice.
For each arm, estimate its mean reward using the observations in the current
block. Add an exploration bonus reflecting uncertainty about that mean.
The bonus should be larger when evidence is limited and decrease as the mean
becomes more precisely estimated. Distinguish uncertainty about the mean from
variability in individual rewards. If any arm has not yet been sampled in
this block, choose an unsampled arm first. Otherwise, choose the arm with the
highest sum of estimated mean reward and exploration bonus. Break ties randomly.
\end{tcolorbox}

\begin{tcolorbox}[fivearm prompt]
{\normalfont\small\bfseries LLM-Thompson}\par
Use a Thompson-sampling strategy to guide your choice.
For each arm, form a belief distribution over its unknown mean reward using
the task description and the observations in the current block. Update this
distribution as evidence accumulates. Its spread should represent uncertainty
about the mean, rather than variability in individual rewards. For an unsampled
arm, use a prior belief based on the task description. On each trial,
independently draw one possible mean reward from each arm's current belief
distribution. Choose the arm with the highest sampled mean. Draw new values
on the next trial. Break ties randomly.
\end{tcolorbox}

\subsubsection{Performance}
\label{app:five-arm-results}

Under Meta-M+C, non-greedy choices are most frequent early
in the task and decline as evidence accumulates
(Figure~\ref{fig:five-arm-comparisons}). This shift also appears under
Meta-M and, to a lesser extent, under M+C-CO and SO Only.

Compared with Native, Meta-M+C selects the optimal arm less
often early in the task ($23.0\%$ vs.\ $29.0\%$) but more often in
the late stage ($53.2\%$ vs.\ $35.4\%$). By trial~100, Meta-M+C averages
$10.9$ more optimal-arm selections per case than Native.

Across the ten cases in Table~\ref{tab:five-arm-benchmark},
Meta-M+C achieves the highest mean cumulative reward ($50.4$ vs.\
$46.5$ for Native). Meta-M has the highest optimal-arm selection rates both overall
($43.5\%$) and in the late stage ($60.4\%$). EE-balance has the highest
rate over the final ten trials ($72.0\%$).

\begin{table}[!htbp]
\centering\small
\caption{\textbf{Cumulative reward and optimal-arm selection rates on the five-arm benchmark.}
Method colors match Figure~\ref{fig:five-arm-comparisons}.
Reward statistics summarize totals over T1--100,
except for the late-stage mean (T51--100).}
\label{tab:five-arm-benchmark}
\label{tab:five-arm-optimal}
\setlength{\tabcolsep}{3pt}
\renewcommand{\arraystretch}{1.06}
\resizebox{\textwidth}{!}{%
\begin{tabular}{@{}lrrrcccrrrrr@{}}
\toprule
& \multicolumn{6}{c}{Reward} & \multicolumn{5}{c}{Optimal-arm choice (\%)} \\
\cmidrule(lr){2-7}\cmidrule(l){8-12}
Method & Mean & Median & SD & IQR & Range & Late mean & Overall & Early & Middle & Late & Final \\
 & & & & (Q1--Q3) & (min--max) & T51--100 & T1--100 & T1--20 & T21--50 & T51--100 & T91--100 \\
\midrule
\multicolumn{12}{@{}l}{\textit{Native and metacognitive guidance}} \\
\textcolor[HTML]{9D3333}{Native} & 46.5 & 45.0 & 9.2 & 43.0--52.2 & 33--61 & 22.9 & 31.5 & 29.0 & 26.7 & 35.4 & 40.0 \\
\textcolor[HTML]{6F4A9E}{\textbf{Meta-M+C}} & 50.4 & 50.0 & 4.8 & 48.2--53.5 & 43--57 & 26.4 & 42.4 & 23.0 & 37.3 & 53.2 & 66.0 \\
\addlinespace
\multicolumn{12}{@{}l}{\textit{Bandit algorithms}} \\
\textcolor[HTML]{303030}{Pure Greedy} & 46.6 & 46.0 & 10.6 & 44.0--52.2 & 28--61 & 23.9 & 32.6 & 27.0 & 30.0 & 36.4 & 40.0 \\
\textcolor[HTML]{0891B2}{UCB (algorithm)} & 48.6 & 48.0 & 3.4 & 47.2--50.0 & 43--55 & 24.4 & 34.8 & 28.0 & 28.7 & 41.2 & 60.0 \\
\textcolor[HTML]{DB2777}{Thompson (algorithm)} & 48.2 & 49.5 & 3.4 & 45.5--50.0 & 43--54 & 23.6 & 32.0 & 23.5 & 29.3 & 37.0 & 50.0 \\
\addlinespace
\multicolumn{12}{@{}l}{\textit{Algorithm-guided prompting}} \\
\textcolor[HTML]{0891B2}{LLM-UCB} & 47.1 & 46.5 & 3.4 & 44.2--50.0 & 43--52 & 22.2 & 29.5 & 21.5 & 31.0 & 31.8 & 37.0 \\
\textcolor[HTML]{DB2777}{LLM-Thompson} & 47.6 & 48.5 & 8.1 & 44.2--51.5 & 30--60 & 24.8 & 34.8 & 28.0 & 23.3 & 44.4 & 51.0 \\
\addlinespace
\multicolumn{12}{@{}l}{\textit{Other prompting baselines}} \\
\textcolor[HTML]{7F8C3A}{K24} & 48.7 & 50.0 & 7.7 & 47.2--53.0 & 30--58 & 25.0 & 39.3 & 27.5 & 32.7 & 48.0 & 60.0 \\
\textcolor[HTML]{D5A021}{EE-balance} & 48.9 & 50.0 & 5.5 & 47.2--51.0 & 37--56 & 24.9 & 38.4 & 27.0 & 32.3 & 46.6 & 72.0 \\
\textcolor[HTML]{765044}{More Exploration} & 44.9 & 44.5 & 4.4 & 42.2--47.2 & 38--52 & 20.6 & 19.2 & 18.5 & 18.3 & 20.0 & 27.0 \\
\addlinespace
\multicolumn{12}{@{}l}{\textit{Metacognitive ablations}} \\
\textcolor[HTML]{2A8C82}{\textbf{Meta-M}} & 49.7 & 50.5 & 4.5 & 48.2--51.8 & 42--56 & 26.7 & 43.5 & 21.0 & 30.3 & 60.4 & 70.0 \\
\textcolor[HTML]{E58A32}{M+C-CO} & 48.3 & 50.5 & 7.9 & 44.2--51.8 & 31--60 & 24.9 & 41.9 & 30.0 & 30.0 & 53.8 & 61.0 \\
\textcolor[HTML]{8E98A3}{SO Only} & 49.2 & 49.0 & 4.6 & 45.5--51.8 & 44--59 & 25.8 & 41.9 & 28.5 & 33.0 & 52.6 & 68.0 \\
\textcolor[HTML]{3B64A5}{UA Only} & 48.9 & 49.0 & 4.9 & 46.2--51.8 & 42--57 & 25.3 & 38.0 & 24.0 & 31.7 & 47.4 & 56.0 \\
\bottomrule
\end{tabular}}
\end{table}
\FloatBarrier

\subsubsection{Results on additional models}
\label{app:five-arm-small-models}

We evaluate Meta-M+C, More Exploration, LLM-UCB, and
LLM-Thompson on Qwen3-4B and Qwen3-14B with Thinking enabled, using
the same ten cases. In both models, the rate of non-greedy
choices under Meta-M+C falls early in the task and stays low thereafter
(Figure~\ref{fig:five-arm-small-models}). Non-greedy choices remain
frequent under UCB, Thompson sampling, LLM-UCB, and More Exploration,
but are rare under LLM-Thompson.

Among the methods in Table~\ref{tab:five-arm-small-models},
Meta-M+C achieves the highest late optimal-arm selection rate on both
Qwen3-4B ($52.0\%$) and Qwen3-14B ($52.2\%$). Mean cumulative rewards
are $49.1$ and $48.7$, respectively, compared with $48.6$ for UCB and
$48.2$ for Thompson sampling.

\begin{figure}[!htbp]
\centering
\includegraphics[width=\textwidth]{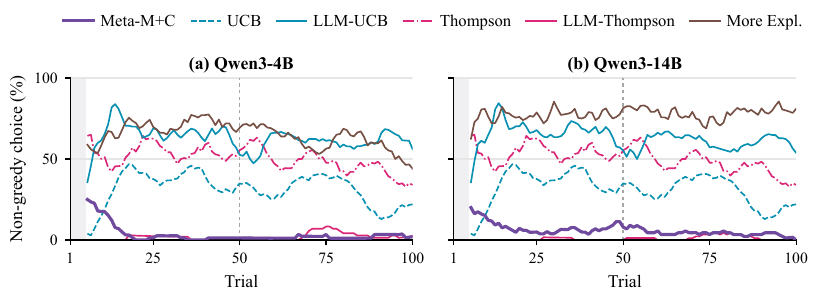}
\caption{\textbf{Non-greedy choices in Qwen3-4B and Qwen3-14B.}
Curves show the percentage of eligible choices that are non-greedy in
centered nine-trial windows. UCB and Thompson denote the algorithms
run directly. LLM-UCB and LLM-Thompson denote the corresponding prompts.}
\label{fig:five-arm-small-models}
\end{figure}

\begin{table}[!htbp]
\centering\small
\caption{\textbf{Five-arm performance of Qwen3-4B and Qwen3-14B.}
Reward is the mean cumulative reward over 100 trials. Overall and Late
report optimal-arm selection rates (\%) over T1--100 and T51--100,
respectively. The two models share the same UCB and Thompson baselines.}
\label{tab:five-arm-small-models}
\setlength{\tabcolsep}{4pt}
\renewcommand{\arraystretch}{1.06}
\begin{tabular}{@{}lrrrrrr@{}}
\toprule
& \multicolumn{3}{c}{Qwen3-4B} & \multicolumn{3}{c}{Qwen3-14B} \\
\cmidrule(lr){2-4}\cmidrule(l){5-7}
Method & Reward & Overall & Late & Reward & Overall & Late \\
\midrule
\textcolor[HTML]{0891B2}{UCB} & 48.6 & 34.8 & 41.2 & 48.6 & 34.8 & 41.2 \\
\textcolor[HTML]{DB2777}{Thompson} & 48.2 & 32.0 & 37.0 & 48.2 & 32.0 & 37.0 \\
\textcolor[HTML]{0891B2}{LLM-UCB} & 46.7 & 28.7 & 31.2 & 46.5 & 28.5 & 30.4 \\
\textcolor[HTML]{DB2777}{LLM-Thompson} & 47.5 & 38.5 & 45.8 & 47.8 & 37.4 & 45.6 \\
\textcolor[HTML]{765044}{More Exploration} & 45.5 & 24.0 & 28.4 & 45.1 & 19.8 & 20.2 \\
\textcolor[HTML]{6F4A9E}{\textbf{Meta-M+C}} & 49.1 & 42.4 & 52.0 & 48.7 & 42.2 & 52.2 \\
\bottomrule
\end{tabular}
\end{table}
\FloatBarrier

\subsubsection{Case studies}
\label{app:five-arm-cases}

We compare Native and Meta-M+C in two of the ten matched
cases from Table~\ref{tab:five-arm-benchmark}, with Thinking enabled
in both conditions. These trajectories illustrate how early feedback
can affect the value of further exploration. Neither case establishes
when commitment is optimal.

\paragraph{The cost of additional exploration (Case~7).}
By T10, both methods have sampled all five arms and
selected the optimal arm, blue, twice (Figure~\ref{fig:five-arm-case7}).
Native selects blue throughout T12--32 and again from T57 onward.
Meta-M+C continues to sample alternatives and selects blue consistently
from T71 onward. Although Native, Meta-M+C, and Meta-M all select blue
throughout the final 20 trials, their cumulative rewards over 100 trials
are $61$, $57$, and $55$, respectively. Pure Greedy matches Native's
total of $61$.

\begin{figure}[!htbp]
\centering
\includegraphics[width=\textwidth]{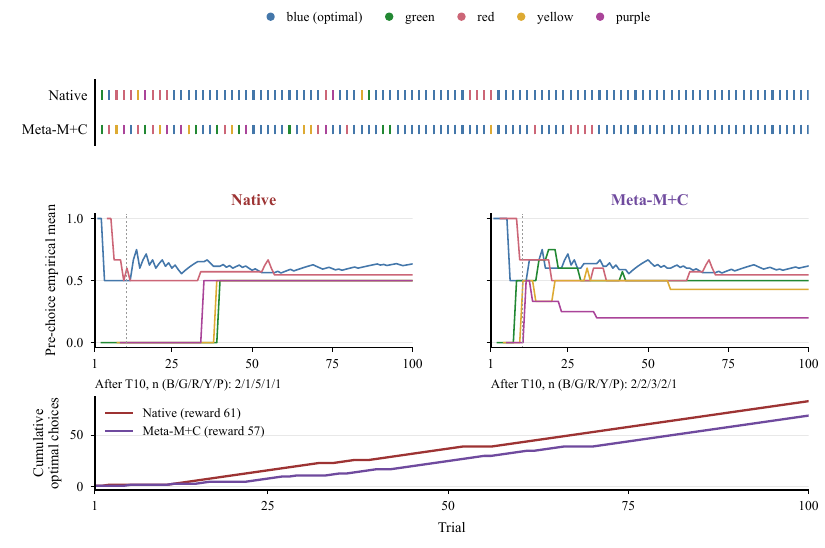}
\caption{\textbf{Native and Meta-M+C both commit to the optimal arm in Case~7.}
Colored ticks show arm choices.
The middle panels show each arm's empirical mean before
each choice, starting after its first observation. Counts at T10 follow
the order blue, green, red, yellow, and purple. The dotted line marks
the next decision. The bottom panel tracks cumulative optimal-arm
selections. The legend reports total reward over 100 trials.}
\label{fig:five-arm-case7}
\end{figure}
\FloatBarrier

\filbreak
\paragraph{The cost of premature commitment (Case~6).}
The first draw from blue yields no reward. By T10, Native
has sampled blue only once and yellow eight times (mean reward $0.5$).
By T20, it has sampled yellow 16 times without revisiting blue.
Meta-M+C samples blue twice by T10 and eventually commits to it
(Figure~\ref{fig:five-arm-case6}). Over T51--100, Meta-M+C selects blue
on $98\%$ of trials, compared with $2\%$ for Native. Their cumulative
rewards are $54$ and $33$, respectively. For comparison, UCB selects
blue on $88\%$ of late trials and earns $45$ in total. Thompson
sampling selects blue on $80\%$ of late trials and earns $50$.

\begin{figure}[!htbp]
\centering
\includegraphics[width=\textwidth]{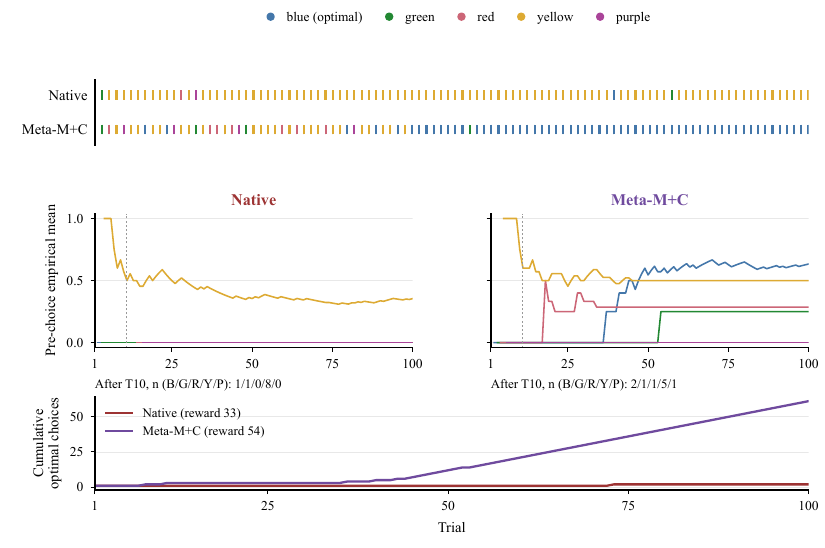}
\caption{\textbf{Early evidence favors a suboptimal arm in Case~6.}
Native continues to favor yellow, whereas Meta-M+C revisits blue and
eventually selects it consistently. As in Figure~\ref{fig:five-arm-case7},
the counts at T10 list draws from blue, green, red, yellow, and purple
in that order. The dotted line marks trial~11. The bottom panel compares
cumulative optimal-arm selections.}
\label{fig:five-arm-case6}
\end{figure}
\FloatBarrier
\endgroup

\FloatBarrier
\section{Boundary Conditions for Metacognitive Guidance}
\label{app:meta-applicability}

Supplementary tests on DeepSeek-R1-Distill-Qwen-1.5B and Qwen3-1.7B
(Thinking ON) illustrate two potential bottlenecks for metacognitive
guidance: unreliable assessment of the available evidence and weak
translation of monitoring into action. The two models illustrate failures
at these distinct stages. All rates below are averaged across source subjects.

\subsection{Unreliable value assessment}
\label{app:limits-value-reports}

Under Meta-M, DeepSeek-R1-Distill-Qwen-1.5B shows substantially less
reliable value assessment than the larger models examined in
Appendix~\ref{app:report-action-dissociation}. Its reported value winner
agrees with the historical sample-mean leader in only 76.3--82.6\% of
eligible decisions across the three settings
(Table~\ref{tab:limitation-value}). Non-greedy choices remain frequent in
the late phase, and 65.0--73.6\% of these late departures follow a reported
value winner that disagrees with the historical sample-mean leader.

This pattern links persistent departures from empirical exploitation to
errors in the model's own value assessment. The disagreement can arise at
multiple points in the reporting process: in some traces, the textual
reasoning identifies the value ordering correctly but the subsequent
structured report is inconsistent with that judgment. Reliable value
assessment therefore provides an important basis for using metacognitive
guidance to support later exploitation.

\begin{table}[!htbp]
\centering
\caption{\textbf{Value-report disagreement accompanies persistent non-greedy choice.}
DeepSeek-R1-Distill-Qwen-1.5B under Meta-M. All entries are percentages.}
\label{tab:limitation-value}
\small
\setlength{\tabcolsep}{4pt}
\renewcommand{\arraystretch}{1.12}
\begin{tabular*}{\textwidth}{@{\extracolsep{\fill}}lcccc@{}}
\toprule
Setting & \shortstack{Value-report\\agreement} &
\shortstack{Early non-greedy\\choices} &
\shortstack{Late non-greedy\\choices} &
\shortstack{Late non-greedy choices\\following a discordant\\value report} \\
\midrule
1 & 77.8 & 24.8 & 28.5 & 73.4 \\
2 & 82.6 & 24.0 & 25.1 & 65.0 \\
3 & 76.3 & 28.0 & 29.8 & 73.6 \\
\bottomrule
\end{tabular*}
\vspace{2pt}

\parbox{\textwidth}{\footnotesize
Value agreement compares an unambiguous report with the unique historical
sample-mean leader across trials 1--10. A discordant report names the other
arm. Non-greedy choices select the other arm when this ranking is defined.
Early and late denote trials 1--5 and 6--10. The final column is conditional
on late non-greedy choices.}
\end{table}
\FloatBarrier

\subsection{Monitoring--action dissociation}
\label{app:limits-monitoring-action}

Qwen3-1.7B exhibits a different failure mode. Under Meta-M, its value reports
agree with the historical sample-mean ranking in 98.3--99.6\% of eligible
decisions, indicating substantially more reliable value assessment. Yet when
the model reports the sampled arm as better, identifies the unobserved arm
as more uncertain, and explicitly declares exploration, it still chooses the
sampled arm in over 90\% of these decisions
(Table~\ref{tab:limitation-action}). The same monitoring--action
dissociation remains under Meta-M+C.

This failure to translate reported exploration into arm choice is also
reflected in incomplete coverage. Both guided conditions improve coverage
relative to Native, but many blocks still end with one arm unobserved.
Thus, accurate value and uncertainty reports are not by themselves sufficient
for adaptive exploration: the reported assessments must also exert effective
control over the final action.

\begin{table}[!htbp]
\centering
\caption{\textbf{Recognized uncertainty does not consistently translate into exploratory action.}
Qwen3-1.7B with Thinking ON. All entries are percentages.}
\label{tab:limitation-action}
\small
\setlength{\tabcolsep}{4pt}
\renewcommand{\arraystretch}{1.12}
\begin{tabular*}{\textwidth}{@{\extracolsep{\fill}}lccccc@{}}
\toprule
& \multicolumn{2}{c}{\shortstack{Declared exploration but\\chose the sampled arm}} &
\multicolumn{3}{c}{\shortstack{Both arms sampled\\by trial 10}} \\
\cmidrule(lr){2-3}\cmidrule(l){4-6}
Setting & \textcolor{metamonitor}{Meta-M} & \textcolor{metacontrol}{Meta-M+C} & \textcolor{nativeprompt}{Native} & \textcolor{metamonitor}{Meta-M} & \textcolor{metacontrol}{Meta-M+C} \\
\midrule
2 & 90.5 & 92.9 & 22.8 & 64.1 & 54.0 \\
3 & 90.6 & 93.3 & 27.5 & 48.5 & 42.0 \\
\bottomrule
\end{tabular*}
\vspace{2pt}

\parbox{\textwidth}{\footnotesize
The left panel conditions on reporting the sampled arm as better, the
never-sampled arm as more uncertain, and declaring exploration during
trials 1--10. Coverage is the proportion of blocks that sampled both arms.}
\end{table}
\FloatBarrier

Together, these cases highlight two potential bottlenecks for metacognitive
guidance: unreliable assessment of the available evidence and weak
translation of monitoring into action. The first can undermine the value
judgments used to support later exploitation, whereas the second can leave
explicit uncertainty assessments disconnected from information-seeking
choice. These cases illustrate how limitations at either stage can
constrain the behavioral benefits of metacognitive guidance.

\end{document}